\pdfoutput=1
\documentclass[10.5pt,a4paper]{article}

\usepackage[margin=2.1cm,top=2.1cm,bottom=2.1cm,headheight=14pt,headsep=10pt]{geometry}
\usepackage[T1]{fontenc}
\usepackage[utf8]{inputenc}
\usepackage{newtxtext,newtxmath}
\usepackage[scaled=0.92]{helvet}
\usepackage[scaled=0.88]{inconsolata}
\usepackage{amsmath}
\usepackage{graphicx}
\usepackage{booktabs}
\usepackage{array}
\usepackage{xcolor}
\usepackage{xurl}
\usepackage{hyperref}
\usepackage{caption}
\usepackage{titlesec}
\usepackage{enumitem}
\usepackage{microtype}
\usepackage{setspace}
\usepackage{placeins}
\usepackage{fancyhdr}

\definecolor{natureblue}{HTML}{1B4F72}
\definecolor{textgrey}{HTML}{4A4A4A}
\definecolor{rulecol}{HTML}{D0D7DE}
\definecolor{summarybg}{HTML}{F4F7FA}

\hypersetup{
  colorlinks=true,
  linkcolor=natureblue,
  citecolor=natureblue,
  urlcolor=natureblue,
  pdftitle={The additive illusion of artificial intelligence in scientific discovery},
  pdfauthor={Chuling Wen, Weijie Liang, Annan Xiong, Jian Lu}
}

\DeclareCaptionLabelSeparator{bar}{\;\textbar\;}
\renewcommand{\headrulewidth}{0.4pt}
\renewcommand{\headrule}{\hbox to\headwidth{\color{rulecol}\leaders\hrule height \headrulewidth\hfill}}

\fancypagestyle{plain}{%
  \fancyhf{}
  \fancyfoot[C]{\sffamily\footnotesize\color{textgrey}\thepage}
  \renewcommand{\headrulewidth}{0pt}
}

\titleformat{\section}{\sffamily\large\bfseries\color{black}}{}{0pt}{}
\titlespacing*{\section}{0pt}{13pt}{4pt}
\titleformat{\subsection}{\sffamily\normalsize\bfseries\color{natureblue}}{}{0pt}{}
\titlespacing*{\subsection}{0pt}{9pt}{3pt}

\newcommand{\edfig}[3]{%
  \begin{figure}[!htbp]
    \centering
    \includegraphics[width=0.96\linewidth]{#1}
    \caption*{\textbf{Extended Data Fig.~#2 $|$} #3}
  \end{figure}
}

\begin{document}

\thispagestyle{plain}

{\sffamily\footnotesize\bfseries\color{natureblue} ARTICLE}

\vspace{4pt}
{\sffamily\LARGE\bfseries\raggedright The additive illusion of artificial intelligence in scientific discovery\par}

\vspace{8pt}
{\sffamily\normalsize\bfseries Chuling Wen\textsuperscript{1}, Weijie Liang\textsuperscript{1}, Annan Xiong \& Jian Lu\textsuperscript{1,2,*}\par}

\vspace{3pt}
{\sffamily\footnotesize\color{textgrey}
\textsuperscript{1}School of Mathematical Sciences, Shenzhen University, Shenzhen 518060, China.\\
\textsuperscript{2}National Center for Applied Mathematics Shenzhen, Shenzhen 518055, China.\\
E-mail: \href{mailto:chulwen@163.com}{chulwen@163.com} (C.W.); \href{mailto:liangweijie2022@email.szu.edu.cn}{liangweijie2022@email.szu.edu.cn} (W.L.); \href{mailto:axiong@connect.ust.hk}{axiong@connect.ust.hk} (A.X.); \href{mailto:jianlu@szu.edu.cn}{jianlu@szu.edu.cn} (J.L., \textsuperscript{*}corresponding author).\par}

\vspace{8pt}
{\setlength{\fboxsep}{9pt}%
\noindent\colorbox{summarybg}{%
  \parbox{\dimexpr\textwidth-2\fboxsep\relax}{%
    {\sffamily\small\bfseries\color{natureblue} Summary}\par\vspace{3pt}%
    {\sffamily\small
Artificial intelligence now predicts experimental outcomes with high overall accuracy across many fields\textsuperscript{1--4}. However, high overall scores do not mean a model understands how factors interact; they can arise from predicting each factor alone. Here we audit five experimental domains spanning behavioural, catalytic, oncology, protein and single-cell benchmarks. We find an \emph{additive illusion}: models predict single-factor effects accurately, yet setting their predicted interactions to zero lowers overall error beyond local training neighbourhoods or canonical priors. Neither scaling nor test-time reasoning closes this gap. Two factors obscure this limit: bounded scales such as $0$--$100\%$ yields, and rival models sharing correlated errors where independent humans do not. In closed-loop experiments, selecting high-scoring combinations raises short-term output but focuses tests on strong single factors and misses top synergies. Effective discovery therefore requires separating single-factor optimisation from combinatorial exploration by retaining independent human judgment, complete controls and cross-model disagreement.
    \par}%
  }%
}}

\vspace{4pt}

\section*{Introduction}

Artificial intelligence models now forecast experimental outcomes with high overall accuracy across many fields, from protein structures and inorganic crystals\textsuperscript{4--8} to behavioural surveys\textsuperscript{1,9}, catalytic yields\textsuperscript{2} and anticancer drug combinations\textsuperscript{3}. These aggregate scores invite the assumption that models are learning mechanisms well enough to guide autonomous laboratories\textsuperscript{10,11}. Science-of-science audits point in the opposite direction: Hao et al.\textsuperscript{12} and Messeri and Crockett\textsuperscript{13}, alongside evidence of narrower collective diversity\textsuperscript{14} and declining disruptiveness\textsuperscript{15}, show that while AI raises individual publication output, the collective breadth of scientific inquiry contracts.

Existing explanations are mostly sociological, noting that researchers crowd into data-rich topics. Here we test a direct possibility inside the predictions themselves: high overall scores need not mean that a model understands an experimental system as a whole, but may reflect accurate predictions on each factor separately. Any multi-factor experiment contains two distinct parts. An \emph{additive} part captures how factors act on their own, such as a drug's average potency or a catalyst's typical activity, which recurs often and is easy to learn. A \emph{non-additive interaction} part captures effects that go beyond summing individual factors, such as two-drug synergy\textsuperscript{17} or catalyst--substrate specificity, which is sparse in past records but marks where competing theories diverge and unexpected discoveries occur\textsuperscript{16,18}.

We use orthogonal analysis of variance because it splits both experimental outcomes and model predictions into two non-overlapping parts with additive squared errors: summed single-factor effects and residual interactions. In this framework, whenever single-factor effects account for most of the variance, overall scores allow a model to perform well by summing individual trends even when its interaction predictions fail. Because the two error terms are independent, whenever predicted interactions carry more error than the interaction signal itself, setting all predicted interactions to zero strictly lowers overall error---a pattern we call the \emph{additive illusion}, unifying earlier clues from single-cell perturbations\textsuperscript{19} and survey simulations\textsuperscript{20}.

We tested this pattern across five experimental benchmarks---behavioural studies\textsuperscript{1}, catalytic reactions\textsuperscript{2,51}, anticancer drug combinations\textsuperscript{3}, protein double mutants\textsuperscript{4,21} and single-cell gene perturbations\textsuperscript{56}---evaluating language models, chemical and protein foundation models, molecular graph networks\textsuperscript{53,54} and human forecasters. Controlling for measurement noise\textsuperscript{55}, scale effects and additive baselines, we find that models transfer single-factor trends accurately yet fail on interactions beyond similar training examples or published cases; even when models partly capture direction, oversized predictions raise total error. The field's main scaling strategies do not overcome this limit: newer, larger models sharpen single-factor accuracy leaving interactions flat, test-time reasoning inflates interaction error, and averaging across labs fails because---unlike independent humans---competing models make the same mistakes. Together with measurement ceilings, these shared errors mask the gap and carry into peer review and human--AI teams\textsuperscript{22,23}. In closed-loop experiments, chasing high scores boosts short-term output while focusing on strong factors and missing peak synergies; separating single-factor optimisation from combinatorial exploration improves discovery.

\section*{Results}

\subsection*{Single-factor accuracy masks interaction limits across benchmarks}

To separate single-factor transfer from combinatorial interaction learning, we built a four-stage within-fold audit framework (Fig.~1a, top; Methods). Orthogonal ANOVA splits any multi-factor table or combination graph into summed single-factor effects ($P_{\mathrm{add}}$) and residual interactions ($I - P_{\mathrm{add}}$). On cross-validated models, we decompose each fold's frozen predictor before extracting held-out entries, removing main-effect drift so strictly additive nulls hit exact $1.00\times$ error ratio and $0.0\%$ zeroing change, while stitched predictions obey an exact uncentred cross-term identity verified to machine precision (Supplementary Note~1). Each natural-science benchmark pairs replicate noise ceilings $r_{\mathrm{ceil}}$, additive nulls, raw and monotone scales (rank-normal, plus yield logit) and cluster 95\% CIs. Correlation $r$ tracks direction (Fig.~1b), the error ratio divides interaction MSE by observed variance ($1.0$ denotes predicting zero; Fig.~1c), and zeroing measures full-table MSE change (Fig.~1d).

Fig.~1a (bottom) illustrates this test on a $2 \times 2$ contrast: switching condition A to B raises observed outcomes by $30$ and $50$ units across contexts, whereas a model predicts $50$ and $30$. The average main effect is exact ($+40$), but the interaction flips from $+20$ observed to $-20$ predicted; zeroing only the interaction halves every cell's error ($10 \to 5$).

We began with Ashokkumar et al.'s \textit{Nature} behavioural archive\textsuperscript{1} and 2026 release, combining 12 complete and five embedded factorials into 17 studies and 258 cells (Extended Data Fig.~1; Extended Data Table~2; Supplementary Note~2). Additive effects explain a median $93.7\%$ of variance ($6.3\%$ in interactions). Across four commercial models from three labs, accuracy splits sharply (Fig.~1b): GPT-4, GPT-6 Astra, Claude Fable 5 and Gemini 4 Argon track additive trends ($r_{\mathrm{add}} = 0.85$--$0.88$; the 2026 ensemble cuts additive error $36\%$), yet sit near zero on interactions ($-0.09$ to $+0.02$; ensemble $-0.03$, all cluster CIs spanning zero; Extended Data Table~3). With error ratios of $1.23$--$2.22\times$ (Fig.~1c), zeroing interactions cuts full-table MSE by $4.1\%$--$12.3\%$ (Fig.~1d).

\begin{figure}[!htbp]
  \centering
  \includegraphics[width=0.96\textwidth]{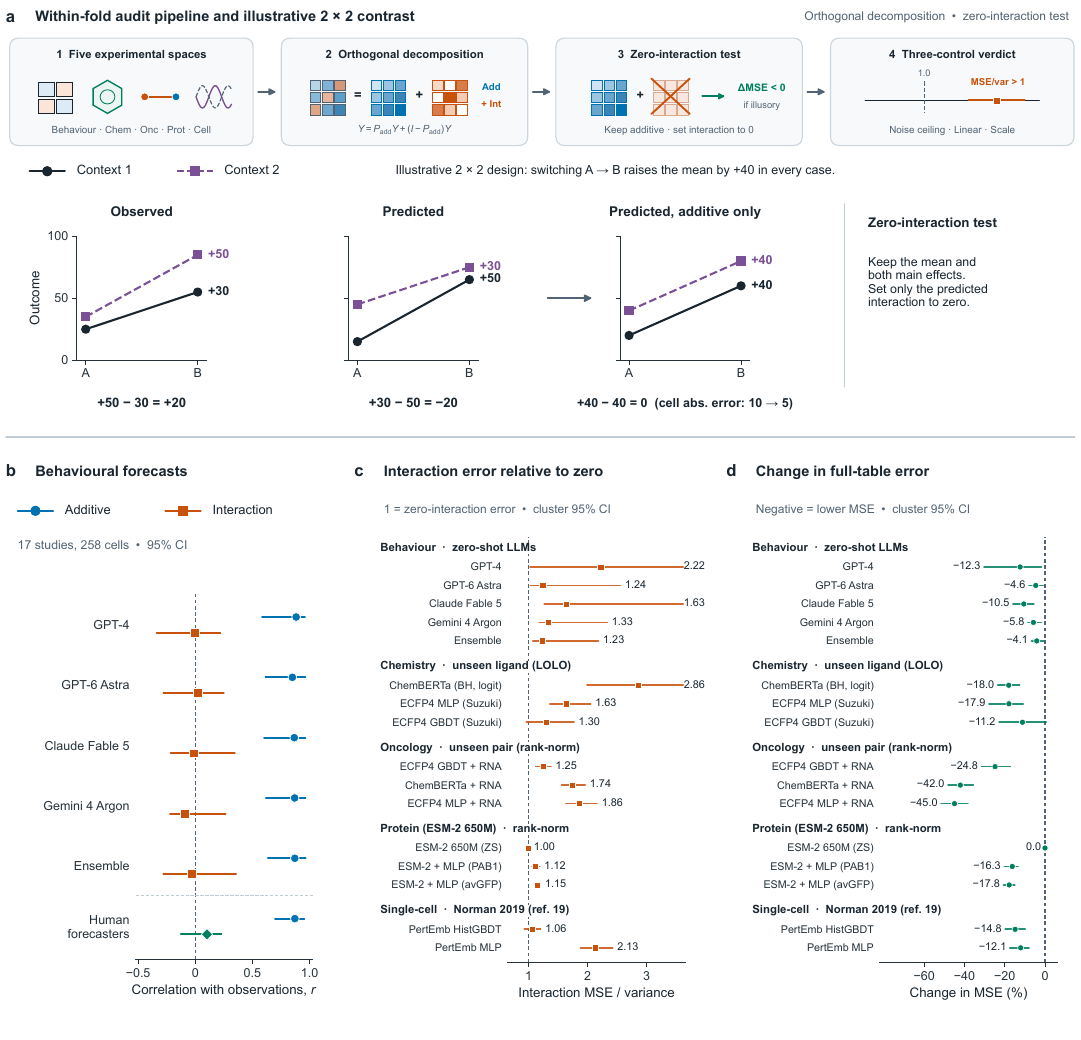}
  \caption{\textbf{Additive transfer versus interaction limits across experimental benchmarks.} \textbf{a}, Four-stage within-fold audit pipeline (top) and illustrative $2 \times 2$ contrast (bottom) in which identical main effects ($+40$) mask opposite interactions ($+20$ observed vs $-20$ predicted); zeroing only the predicted interaction halves cell error ($10 \to 5$). \textbf{b}, Behavioural forecasts across 17 factorial studies ($n = 258$ cells; 95\% study-cluster bootstrap CIs)\textsuperscript{1}, comparing additive ($r_{\mathrm{add}}$, blue) and interaction ($r_{\mathrm{int}}$, orange; human forecasters, teal diamond) correlations. \textbf{c}, Unbiased within-fold interaction error ratio ($\mathrm{MSE}_{\mathrm{int}}/\mathrm{Var}_{\mathrm{obs}}$, 2,000$\times$ cluster-level 95\% CIs; dashed line at $1.0$ marks zero-interaction prediction and exact additive nulls) across behaviour, leave-one-ligand-out chemistry\textsuperscript{2,51,53}, unseen drug-pair oncology\textsuperscript{3}, protein epistasis\textsuperscript{4,21} and Norman 2019 single-cell perturbations\textsuperscript{19,56}. \textbf{d}, Corresponding full-table MSE change when predicted interactions are set to zero (complete scale, human-control and 10-model commercial LLM tables in Extended Data Tables~1--5 and Supplementary Notes~2--4).}
  \label{fig:cliff}
\end{figure}

Respondent-level outcomes from the official archive\textsuperscript{1} directly measure repeatability: $\sigma_{\mathrm{indiv}}$ averages $0.273$, giving split-half ceilings of $r_{\mathrm{ceil}} = 0.98$ additive and $0.64$ interaction ($0.84$ median across six studies with $F \ge 2.0$, $n = 100$; Fig.~4a; Supplementary Note~2). On those six studies, all five commercial LLM configurations stay negative ($-0.02$ to $-0.24$; Claude Fable 5 CI $[-0.63, -0.10]$), with zeroing lowering error $4.3\%$--$24.3\%$. Temporally, GPT-4 and GPT-6 Astra show faint positive interaction on six pre-2021 studies ($+0.12$--$+0.16$), whereas on 11 post-2021 or unpublished studies additive correlation hits $+0.88$--$+0.91$ while error ratios rise to $1.86$--$7.37\times$ (zeroing $-5.1\%$ to $-22.5\%$). Pooled human forecasters across the 17 studies ($8,063$ forecasts, $1,046$ participants; Fig.~1b) beat the LLM ensemble on interaction direction ($+0.10$ vs $-0.03$) and sign accuracy ($57.8\%$ vs $44.6\%$, $+13.2$ pp, CI $[4.0, 22.8]$), mirrored in Archive 2 megastudies, though oversized amplitudes keep their error ratio above unity ($r_{\mathrm{add}} = +0.88$, $2.09\times$, $-15.2\%$; Supplementary Note~2).

We next audited four natural-science benchmarks---catalytic chemistry, oncology, protein epistasis and single-cell perturbations---covering domain models, foundation models\textsuperscript{4,53,54}, DeepSeek-R1-32B and ten 2026 commercial LLMs (six GPT-6 and four Claude versions; Extended Data Table~1; Supplementary Notes~3 and~4).

In chemistry ($9,715$ reactions across Buchwald--Hartwig and Suzuki--Miyaura\textsuperscript{2,24,25,51,52}; $r_{\mathrm{ceil}} = 0.98$--$0.99$), models interpolate seen-factor interactions reliably ($0.36$--$0.87\times$), but under leave-one-ligand-out extrapolation every nonlinear domain model exceeds $1.0\times$ across all scales ($1.07$--$2.97\times$ Buchwald--Hartwig; $1.13$--$1.63\times$ Suzuki--Miyaura; Fig.~1c,d). On logit yields, zeroing cuts error $18.0\%$ for Buchwald--Hartwig ChemBERTa ($2.86\times$), $17.9\%$ for Suzuki ECFP4 MLP ($1.63\times$) and $11.2\%$ for HistGBDT ($1.30\times$). Under conservative cluster resampling, zeroing stays below zero in 2/9 Buchwald--Hartwig cells (4-ligand MLP sits near $1.0\times$) and 5/9 Suzuki cells, while the additive null beats all nonlinear models overall on raw and logit Buchwald--Hartwig yields.

In oncology (O'Neil's $22,737$ assays, 38 drugs, 39 cell lines, 561 matched pairs; $r_{\mathrm{ceil}} = 0.96$ raw, $0.97$ rank-normal\textsuperscript{3,26--28}), $62.4\%$ of Loewe variance remains additive across single-drug propensities\textsuperscript{17}. Under unseen-pair holdout, the additive null beats every nonlinear model overall ($0.72$ raw, $0.74$ rank-normal). Nonlinear models track additive propensity near ceiling ($0.97$--$0.99$) yet fail on pure interactions ($0.07$--$0.15$; $1.22$--$2.07\times$), so zeroing cuts rank-normal error by $24.8\%$ (HistGBDT, $1.25\times$), $42.0\%$ (ChemBERTa, $1.74\times$) and $45.0\%$ (MLP, $1.86\times$), with all 37-drug CIs below zero (Fig.~1c,d; Supplementary Data~1A).

Blinded tests of ten 2026 commercial LLMs (80 runs, 5,700 predictions; search and code disabled) on 180 Suzuki reactions and 105 O'Neil pairs sharpen where priors help and separate direction from amplitude (Supplementary Note~4). Scoring anchored prompts within three disjoint folds avoids stitching bias ($1.91\times$ oncology, $1.20\times$ chemistry if stitched vs exact $1.00\times$ within-fold; exploratory leave-one-out anchored 32B rows are excluded). On these 8--10-year-old screens, 10/10 models beat zero raw ($+0.26$--$+0.41$, $0.84$--$1.00\times$ oncology; $+0.26$--$+0.51$, $0.76$--$0.93\times$ chemistry), yet five well-known pairs drive $68.7\%$ of net oncology covariance ($36.9\%$ absolute; re-projected ensemble drops $+0.36 \to +0.13$). Still, 9/10 trail pure-additive anchors in oncology RMSE ($10.26$--$13.68$ vs $9.95$; Claude Fable 5.2 reaches $9.34$) as additive error outweighs interaction gain (GPT-6-Sol: $+7.82$ vs $-1.61$ MSE), whereas 7/10 beat anchors in chemistry. With relative amplitude $k = \|\hat{Y}_{\mathrm{int}}\|/\|Y_{\mathrm{int}}\|$, exact $\mathrm{MSE}_{\mathrm{int}}/\mathrm{Var} = 1 + k^2 - 2rk$ shows interactions help only when $k < 2r$ (Supplementary Fig.~S1), explaining why oncology zero-shot beats zero raw ($r = 0.32$, $k = 0.36$, $0.93\times$) yet fails rank-normal across 10/10 models ($r = 0.33$, $k = 1.37$, $1.99\times$), and why out-of-fold shrinkage restores $0.93\times$ on 9/10 models (Supplementary Notes~1 and~4).

In protein biology ($17,500$ double mutants across five DMS landscapes\textsuperscript{21,29,30}; GB1 $r_{\mathrm{ceil}} \ge 0.99$; Extended Data Fig.~3; Extended Data Table~4), zero-shot ESM-2 ($8\mathrm{M}$--$650\mathrm{M}$) lifts additive correlation from $0.17$ to $0.31$ ($0.62$ on PAB1) while epistasis stays at zero ($1.00\times$). Under supervised unseen-pair holdout on ESM-2 650M embeddings, rank-normal scaling cuts avGFP HistGBDT interaction correlation from $0.68$ to $0.31$ ($0.91\times$, zeroing $-1.7\%$ via the out-of-fold cross-term). Across all five landscapes on rank-normal, MLPs exceed $1.0\times$ ($1.01$--$1.15\times$, zeroing $-6.6\%$ to $-17.8\%$), while HistGBDT learns epistasis in compact GB1 ($0.58\times$) and PAB1 ($0.80\times$) and approaches unity in longer UBE4B, avGFP and Bgl3 ($0.91$--$0.97\times$).

Finally, connecting directly to Ahlmann-Eltze et al.\textsuperscript{19}, we audited Norman et al.'s K562 Perturb-seq screen\textsuperscript{56} ($111,445$ cells, 105 singles, 131 doubles, top 100 genes; $93.7\%$ additive variance; $r_{\mathrm{ceil}} = 0.93$ raw, $0.86$ rank-normal; Supplementary Note~3). On raw data, the additive single-gene sum ($r = 0.92$) beats default per-gene HistGBDT ($0.90$, $1.06\times$, zeroing $-14.8\%$) and multi-output MLP ($0.61$, $2.13\times$, $-12.1\%$), both 131-double CIs below zero (Fig.~1c,d). Although overall rankings are specification-sensitive (on rank-normal HistGBDT reaches $0.83$ overall, $0.99\times$, yet still lowers MSE $12.1\%$ via the cross-term; Supplementary Note~8), interaction accuracy remains far below ceiling ($0.34$--$0.36$) and zeroing lowers error $11.5\%$--$14.8\%$ across both scales.

\subsection*{Model generations and test-time reasoning do not close the gap}

We next asked whether newer model generations or explicit step-by-step reasoning close the interaction gap. Because our open-weight runs ($0.5\mathrm{B}$--$32\mathrm{B}$ using a structured mean-estimation prompt) and archived 2024--2026 commercial forecasts use different interfaces, we report them separately rather than attributing the gap between groups to parameter count (Fig.~2a; Extended Data Table~3). Within matched protocols, added capacity raises additive accuracy without improving interactions: zero-shot ESM-2 scales additive correlation steadily across an 80-fold parameter sweep while epistasis stays flat, and moving from 2024 GPT-4 to the 2026 commercial ensemble cuts additive squared error by $36\%$ while leaving interaction correlation near zero. Across all 17 open-weight and commercial LLM configurations, zeroing predicted interactions lowered full-table error by $4.1\%$--$38.4\%$.

\begin{figure}[!htbp]
  \centering
  \includegraphics[width=0.98\textwidth]{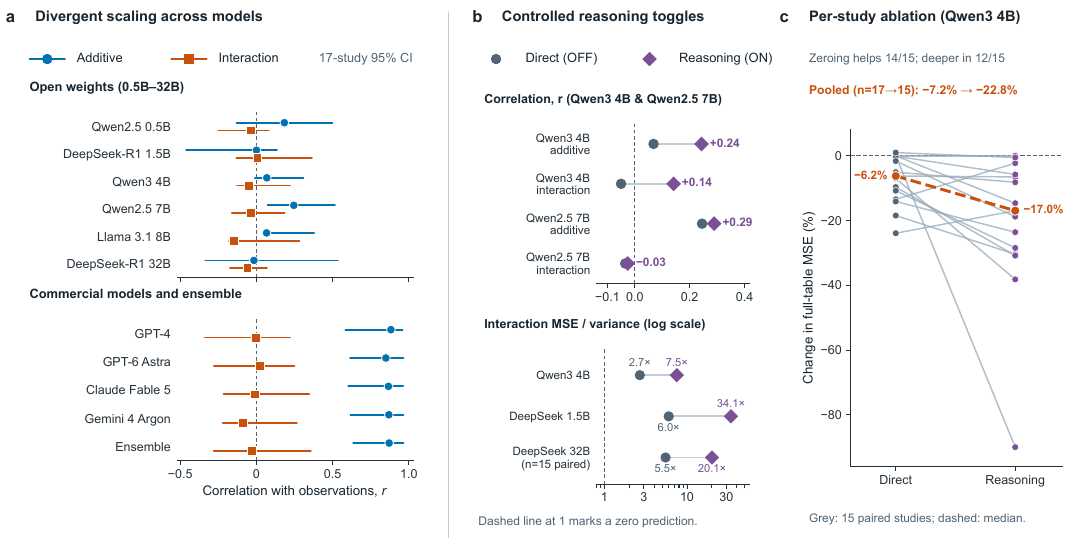}
  \caption{\textbf{Model generations and controlled test-time reasoning toggles on 17 behavioural factorials.} \textbf{a}, Additive ($r_{\mathrm{add}}$, blue) and interaction ($r_{\mathrm{int}}$, orange) correlations with 95\% study-cluster CIs, shown separately for open-weight models (0.5B--32B, structured mean prompt) and 2024--2026 commercial archive forecasts. \textbf{b}, Same-weight reasoning toggles comparing direct output (grey) against explicit reasoning (violet): correlation shifts in Qwen3-4B ($n = 15$ paired studies) and Qwen2.5-7B ($n = 17$, top), and log-scale interaction $\mathrm{MSE}/\mathrm{Var}$ inflation across Qwen3-4B, DeepSeek-R1-1.5B and DeepSeek-R1-32B ($n = 15$ paired studies, bottom). \textbf{c}, Per-study zeroing MSE change on Qwen3-4B ($n = 15$ complete paired studies; grey lines, individual studies; dashed red line, median).}
  \label{fig:scaling}
\end{figure}

To test test-time deliberation on identical weights, we toggled explicit reasoning on and off across four checkpoints from $1.5\mathrm{B}$ to $32\mathrm{B}$: Qwen3-4B\textsuperscript{57}, DeepSeek-R1-1.5B, Qwen2.5-7B\textsuperscript{31} and DeepSeek-R1-32B (Fig.~2b,c). Across 15 paired studies in Qwen3-4B, reasoning lifts $r_{\mathrm{add}}$ ($0.07 \to 0.24$) and shifts $r_{\mathrm{int}}$ ($-0.05 \to +0.14$, CI spanning zero), but inflates the interaction MSE-to-variance ratio $2.8$-fold from $2.68\times$ to $7.52\times$. With reasoning enabled, zeroing lowers error in 14 of 15 studies---more than direct mode in 12 studies, less in two and unchanged in one---deepening median change from $-6.2\%$ to $-17.0\%$ and pooled change from $-7.2\%$ to $-22.8\%$. Similar inflation appears in DeepSeek-R1-1.5B ($6.01\times \to 34.08\times$) and Qwen2.5-7B ($-34.8\%$). Across 15 paired studies in DeepSeek-R1-32B (210 cells under a 2,048-token budget with clean continuation), \texttt{<think>} leaves additive ($+0.04 \to +0.06$) and interaction ($-0.03 \to -0.05$) correlations near zero while inflating the interaction error ratio $3.7$-fold from $5.50\times$ to $20.10\times$ (95\% CIs $[3.34, 10.77]$ vs $[8.87, 41.66]$; Extended Data Table~3) and deepening pooled zeroing gain from $-6.6\%$ to $-16.5\%$ (15/15 studies improved, deeper in 8/15). Without empirical grounding, longer reasoning pushes interaction amplitude $k$ well past $2r$, inflating error rather than recovering conditional structure.

\subsection*{Why the illusion stays hidden and resists ensembling}

Two empirical effects explain why raw models appear interactive while failing to benefit from cross-laboratory averaging (Fig.~3).

\begin{figure}[!htbp]
  \centering
  \includegraphics[width=0.98\textwidth]{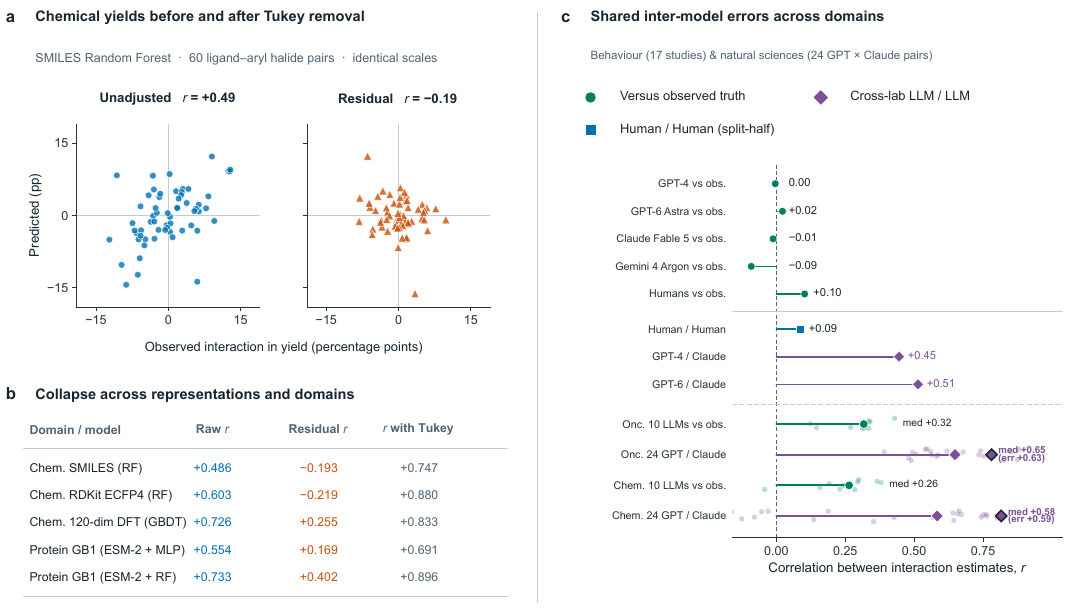}
  \caption{\textbf{Two empirical effects that conceal and sustain interaction error.} \textbf{a}, Observed versus SMILES Random Forest yield interactions across the 60 ligand $\times$ aryl halide cells in Buchwald--Hartwig catalysis\textsuperscript{2}, before (blue) and after (orange) orthogonal removal of Tukey's 1-df ceiling mode on identical axes. \textbf{b}, Raw interaction correlation, non-Tukey residual correlation and correlation with the Tukey mode across chemistry representations and GB1 protein epistasis. \textbf{c}, Interaction correlations across domains: versus observed outcomes (teal circles), independent human split-half agreement (blue square) and cross-laboratory LLM agreement (violet diamonds; bottom shows all 24 GPT $\times$ Claude pairs with median, dark-rimmed flagship pair and partial error correlation after removing observed truth).}
  \label{fig:mechanisms}
\end{figure}

First, in chemistry and protein biology, bounded measurement scales such as $0$--$100\%$ yields and biophysical folding floors compress two strong positive additive trends near the boundary, creating apparent non-additivity from an additive mechanism\textsuperscript{32--37}. Tukey's one-degree-of-freedom bilinear mode\textsuperscript{32} is a statistical pattern that can reflect either measurement ceilings or global multiplicative chemistry, so pairing it with monotone logit and rank-normal transforms separates removable scale saturation from partner-specific interactions. In Buchwald--Hartwig yields, this single Tukey mode accounts for $58.0\%$ of interaction variance and is tracked at $r = 0.58$--$0.90$ by every representation (Fig.~3a,b; Extended Data Fig.~2); projecting it out leaves non-Tukey error ratios of $0.93$--$2.36$, matching the logit-scale audit. In GB1 epistasis, Tukey saturation similarly accounts for $45.0\%$ of apparent interaction variance ($r = 0.69$--$0.90$), and rank-normal scaling cuts avGFP HistGBDT interaction correlation by more than half, from $+0.68$ to $+0.31$.

Second, competing commercial models share correlated interaction errors across both social and natural sciences (Fig.~3c), in line with correlated LLM failures\textsuperscript{38} and algorithmic monoculture\textsuperscript{39,40}. In behaviour, GPT-6 Astra correlates with Claude Fable 5 at $0.51$ and GPT-4 with both at $0.41$--$0.45$, five times higher than independent human forecaster halves ($+0.09$), leaving the three-lab ensemble at $44.6\%$ sign accuracy versus $57.8\%$ for pooled humans. Across all 24 GPT $\times$ Claude cross-family pairs in natural science, models agree with rival labs at median $+0.65$ in oncology (exceeding both models' correlation with truth in $24/24$ pairs; flagship $+0.78$) and $+0.58$ in chemistry ($16/24$ pairs; flagship $+0.82$). Regressing out observed interactions leaves residual-error correlations of $+0.63$ (oncology) and $+0.59$ (chemistry), confirming shared cross-laboratory error rather than shared accuracy (Supplementary Note~4).

Archival peer review\textsuperscript{22,41} and human--AI problem solving\textsuperscript{23,42} show how shared priors carry over into collective workflows (Extended Data Fig.~5; Supplementary Note~5). Neither uses factorial ANOVA, but both test downstream homogenisation directly. Across 30 papers and 337 planted errors\textsuperscript{22}, tightening prompts (L1 $\to$ L25 $\to$ L2) raises Cohen's $\kappa$ from $0.26$ to $0.43$ beyond hit-rate expectations, lifts Jaccard overlap ($0.32 \to 0.62$) and halves unique catches ($45.0\% \to 20.4\%$). Moving L25 $\to$ L2 adds 47 individual hits but expands the three-model union by just one error ($268 \to 269$ vs $318$ independent); on unmodified papers, L1 finds $400$ confirmed flaws vs $266$ for L2 at lower false positives ($8.0\%$ vs $12.5\%$). Across 191 ChatBench STEM questions\textsuperscript{23,43,44}, a third AI-assisted contributor yields no gain over GPT-4o ($-0.43$ pp, CI spanning zero), whereas a pre-AI human answer retains $+1.58$ pp under Llama 3.1 8B and $+1.16$ pp under GPT-4o.

\subsection*{Repeatability ceilings and the molecular similarity boundary}

Two checks define the scope of the additive illusion: whether interaction targets are too noisy to learn, and how far from training data interaction learning breaks down (Fig.~4). Comparing empirical measurement noise ceilings $r_{\mathrm{ceil}}$ against within-fold AI interaction accuracy across all five benchmarks rules out experimental noise as the bottleneck (Fig.~4a; Extended Data Table~5). Interaction surfaces are directly repeatable, reaching $r_{\mathrm{ceil}} = 0.98$--$0.99$ in catalysis, $0.96$--$0.97$ in oncology, $\ge 0.99$ in GB1 protein DMS, $0.93$ in Norman single-cell perturbations and $0.64$ overall ($0.84$ median on six high-SNR studies) measured directly from individual behavioural participants, whereas out-of-sample AI predictions sit far below these ceilings.

\begin{figure}[!htbp]
  \centering
  \includegraphics[width=0.98\textwidth]{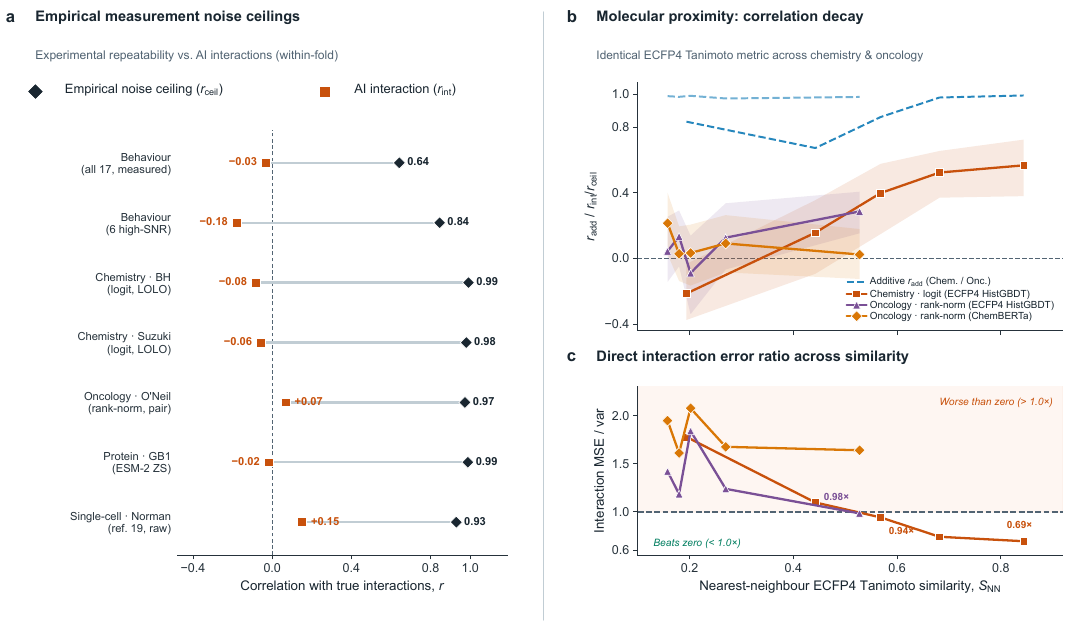}
  \caption{\textbf{Empirical measurement noise ceilings and molecular proximity across chemistry and oncology.} \textbf{a}, Directly measured experimental interaction repeatability ($r_{\mathrm{ceil}}$, black diamonds; participant split-half in behaviour, 200-split Spearman--Brown in catalysis and oncology, Poisson read counts in protein DMS and cell-level split-half in Norman 2019) versus within-fold AI interaction correlation ($r_{\mathrm{int}}$, orange squares). \textbf{b}, Ceiling-normalised interaction correlation ($r_{\mathrm{int}}/r_{\mathrm{ceil}}$, solid lines with 95\% CIs) and additive transfer ($r_{\mathrm{add}}$, dashed blue) versus nearest-neighbour ECFP4 Tanimoto similarity ($S_{\mathrm{NN}}$) in catalysis (logit) and oncology (rank-normal). \textbf{c}, Interaction error ratio ($\mathrm{MSE}_{\mathrm{int}}/\mathrm{Var}_{\mathrm{obs}}$) across the same similarity bins relative to the $1.0\times$ zero-interaction reference (dashed line).}
  \label{fig:boundary}
\end{figure}

Placing catalysis and oncology on the same nearest-neighbour ECFP4 Tanimoto axis $S_{\mathrm{NN}}$ shows how structural proximity governs interaction learning (Fig.~4b,c; Supplementary Data~1B). Additive transfer remains high throughout at $r_{\mathrm{add}} = 0.67$--$0.99$, whereas scale-controlled ECFP4 HistGBDT interaction accuracy varies smoothly across bins: error ratios exceed $1.0\times$ at lower similarity ($1.10$--$1.84\times$), cross $1.0\times$ across an empirical transition zone around bin means $S_{\mathrm{NN}} \approx 0.53$--$0.57$, and fall below constant zero only in dense catalytic neighbourhoods at $0.69$--$0.74\times$. In oncology, ChemBERTa with RNA features stays above $1.6\times$ across every bin. Because bin means reflect sampling density rather than a universal cutoff, and global sequence cosine across proteins of differing lengths confounds similarity with protein size, proximity is best audited within each domain's own geometry.

\subsection*{Causal mechanisms of discovery failure in closed-loop experiments}

We next examined how additive-dominated surrogates allocate sequential laboratory budgets\textsuperscript{45,46} via a five-way causal ablation under identical candidate pools, budgets and objectives (Fig.~5; Extended Data Fig.~4; Supplementary Note~6). Comparing full AI ($f$), zeroed additive AI ($P_{\mathrm{add}}f$), exact ground-truth main effects ($P_{\mathrm{add}}Y$), full ground truth ($Y$) and uniform random sampling separates objective misalignment, additive prediction error and missing interaction signal.

\begin{figure}[!htbp]
  \centering
  \includegraphics[width=0.96\textwidth]{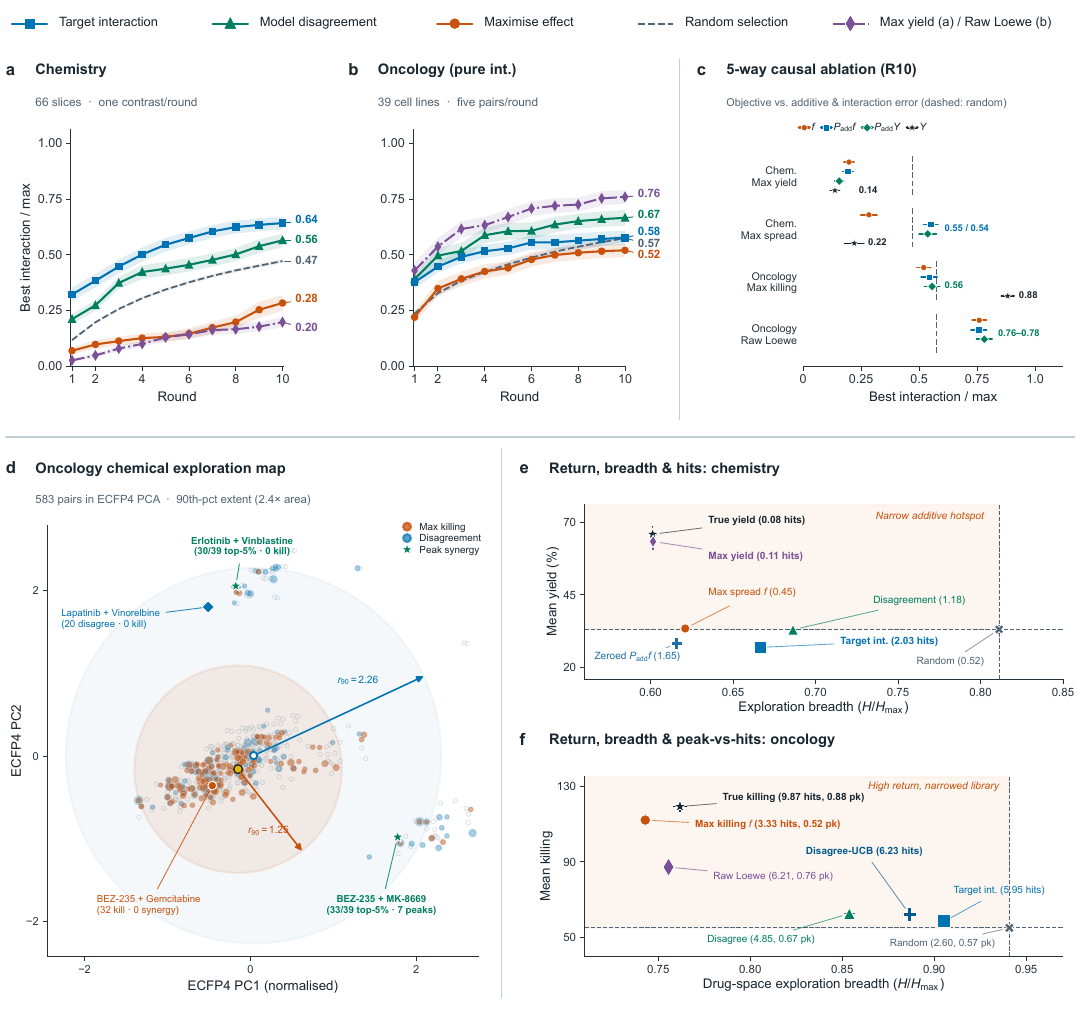}
  \caption{\textbf{Closed-loop interaction discovery, five-way causal ablation and exploration-space contraction.} \textbf{a},\textbf{b}, Cumulative fraction of the post-hoc maximum true orthogonal interaction found per round (means $\pm$ s.e.m.\ shaded bands) in chemistry (\textbf{a}, 66 Buchwald--Hartwig slices, 10 rounds) and oncology scored on pure pairwise synergy $Y_{\mathrm{int}}$ (\textbf{b}, 39 cell lines, 10 rounds of 5 pairs; behaviour in Extended Data Fig.~4a). \textbf{c}, Round-10 five-way causal ablation comparing full AI ($f$), zeroed additive AI ($P_{\mathrm{add}}f$), exact ground-truth main effects ($P_{\mathrm{add}}Y$), full ground truth ($Y$) and random selection (dashed lines) under four objectives. \textbf{d}, Outcome-independent 2D RDKit ECFP4 PCA map of all 583 oncology drug pairs showing 90th-percentile chemical extent ($r_{90}$) of pairs queried across $\ge 5$ cell lines under total-killing maximisation (red, $r_{90} = 1.25$) versus model disagreement (blue, $r_{90} = 2.26$, $2.4\times$ area), with named core additive and outer synergy landmarks. \textbf{e},\textbf{f}, Round-10 trade-off between immediate return, exploration entropy ($H/H_{\max}$) and top-5\% interaction hits (marker size) in chemistry (\textbf{e}) and oncology (\textbf{f}).}
  \label{fig:closedloop}
\end{figure}

Across 66 chemistry slices over 10 rounds (Fig.~5a,c,e), maximising predicted mean yield nearly doubles immediate yield ($63.4\%$ vs $33.2\%$ random), but cuts exploration entropy ($0.811 \to 0.601$) and drops peak interaction recovery to $19.8\%$ vs $47.2\%$ random ($0.11$ vs $0.52$ top-5\% hits). Five-way ablation explains why (Fig.~5c): under mean-yield maximisation, exact main effects ($15.6\%$) and full ground truth ($13.7\%$) also trail random, showing objective misalignment dominates near yield ceilings. Raw yield-spread maximisation is likewise misaligned ($Y = 22.0\%$, $f = 28.3\%$) because saturated-versus-dead corners inflate variance without strong interactions. Projecting onto the additive surface first removes boundary distortion and lifts $P_{\mathrm{add}}f$ to $55.0\%$ ($+26.7$ pp over $f$) and $P_{\mathrm{add}}Y$ to $53.7\%$ ($+31.7$ pp over $Y$, 22-additive CI excluding zero), redirecting $65\%$ of selected contrasts at nearly unchanged entropy ($0.616$--$0.621$). Directing complete $2 \times 2$ contrasts towards predicted interactions reaches $64.2\%$ peak and $2.03$ hits, while cross-architecture disagreement reaches $56.4\%$ and $1.18$ hits (Supplementary Note~6).

Across 39 oncology cell lines (10 rounds of five pairs; Fig.~5b,c,d,f), scoring on pure pairwise synergy $Y_{\mathrm{int}}$ separates return, hits and peak discovery. Maximising predicted total killing doubles return ($112.1$ vs $55.3$ random) and modestly raises top-5\% hits ($3.33$ vs $2.60$), yet narrows library breadth ($0.941 \to 0.743$) and lowers peak synergy from $57.4\%$ to $52.0\%$ (95\% CIs excluding zero). In outcome-independent ECFP4 space across 583 pairs, killing maximisation contracts into a central additive hub ($r_{90} = 1.25$), whereas model disagreement spans $2.4\times$ larger area ($r_{90} = 2.26$) and reaches outer synergy landmarks (Fig.~5d). Five-way ablation isolates missing interaction signal rather than objective misalignment (Fig.~5c): under total killing, full AI ($52.0\%$), zeroed AI ($54.3\%$) and exact main effects ($55.6\%$) all stall at or below random, whereas full ground truth $Y$ reaches $88.2\%$ peak and $9.87$ hits. Component swaps confirm this: substituting ground-truth main effects shifts peak discovery by $+4.8$ pp ($56.8\%$), whereas substituting ground-truth interactions lifts it $+38.2$ pp to $90.2\%$ and $10.13$ hits. Inside predicted raw Loewe, full AI ($75.9\%$), zeroed $P_{\mathrm{add}}f$ ($75.7\%$) and exact $P_{\mathrm{add}}Y$ ($78.1\%$) align via single-drug hubs ($72.0\%$ coverage). Pure-interaction policies expose this trade-off: disagreement reaches $66.5\%$ peak, targeted interaction gets $5.95$ hits across $88.0\%$ of drugs ($57.4\%$ peak), and disagreement-UCB matches raw Loewe's hits ($6.23$ vs $6.21$) at $84.6\%$ coverage and $62.4\%$ peak (Supplementary Note~6).

In behaviour across 8 multi-$2\times 2$ studies over 5 rounds (Extended Data Fig.~4a), effect maximisation neither narrows entropy ($0.956$ vs $0.953$ random) nor trails random ($86.3\%$ vs $82.1\%$), though interaction targeting ($94.3\%$) and disagreement ($89.0\%$) lead both discovery and breadth; in single-shot selection across all 17 studies, GPT-4 effect maximisation trails random ($0.31$ vs $0.43$). Because any greedy rule concentrates sampling relative to random selection, these results do not establish a sole cause of macro-level narrowing, but offer a concrete micro-level mechanism compatible with Hao et al.\textsuperscript{12} and Messeri and Crockett\textsuperscript{13}: optimising additive return lifts immediate output and sometimes hits while concentrating effort in additive hotspots and overlooking peak non-additive discoveries.

\section*{Discussion}

High overall accuracy in scientific AI hides a basic divide: predicting individual factors well and summing them does not mean a model understands how factors interact in unfamiliar combinations. Across behavioural, chemical, pharmacological, protein and single-cell benchmarks\textsuperscript{19,56}, models sustain strong aggregate scores by transferring single-factor trends, yet fail on genuine interactions once they step outside densely sampled local neighbourhoods. Neither larger scale, longer test-time reasoning nor averaging across competing laboratories closes this gap. In closed-loop discovery, the consequence depends on the experimental landscape: optimising predicted output can trap even an accurate model in familiar high-scoring corners, or leave it blind to rare non-additive peaks while inflating short-term return, offering a concrete micro-level parallel to the broader contraction of scientific focus\textsuperscript{12,13}.

This divide suggests practical shifts in how scientific AI is evaluated and used. Benchmarks should look past aggregate accuracy\textsuperscript{49} and test directly whether models beat simple additive baselines on genuinely new combinations, separated from measurement ceilings and experimental noise. Automated laboratories should distinguish routine optimisation, where additive surrogates already work well, from exploratory discovery, where balanced controls and experiments directed at unexpected interactions or cross-model disagreement remain necessary\textsuperscript{18,47,50}. In peer review and human--AI teams, mixing review protocols and recording independent human judgment before AI exposure can keep shared model priors from narrowing collective scrutiny\textsuperscript{43,44}.

Our analyses draw on public cross-domain experimental archives and retrospective simulations. Extending this framework to prospective automated laboratories, alongside physics-informed models, mechanistic constraints or active-learning loops that steadily expand local coverage, may gradually widen where interaction prediction succeeds. Separating single-factor transfer from combinatorial discovery gives the community a simple yardstick for tracking that progress, and for judging where AI can reliably accelerate science versus where deliberate experimental exploration remains indispensable.

\FloatBarrier
\clearpage
\section*{Methods}

\subsection*{Orthogonal ANOVA decomposition and zero-interaction test}
For any experimental table $Y$ defined over discrete factors (a complete or balanced multi-way factorial design, or an undirected pairwise combination graph as in oncology drug pairs and protein double mutants), let $X_{\mathrm{add}}$ denote the main-effects design matrix containing an intercept and level indicators for all single factors. The orthogonal projection onto the first-order additive subspace is $P_{\mathrm{add}} = X_{\mathrm{add}} X_{\mathrm{add}}^+$, yielding
\[
Y - \bar{Y} = Y_{\mathrm{add}} + Y_{\mathrm{int}}, \qquad Y_{\mathrm{add}} = (P_{\mathrm{add}} - P_0)Y, \qquad Y_{\mathrm{int}} = (I - P_{\mathrm{add}})Y,
\]
where $P_0$ projects onto the grand mean $\bar{Y}$ and $Y_{\mathrm{add}} \perp Y_{\mathrm{int}}$. Applying the identical linear operator to model predictions $\hat{Y}$ produces $\hat{Y}_{\mathrm{add}}$ and $\hat{Y}_{\mathrm{int}}$. By orthogonality, full-table mean squared error separates exactly as
\[
\mathrm{MSE}(\hat{Y}, Y) = (\bar{\hat{Y}} - \bar{Y})^2 + \mathrm{MSE}(\hat{Y}_{\mathrm{add}}, Y_{\mathrm{add}}) + \mathrm{MSE}(\hat{Y}_{\mathrm{int}}, Y_{\mathrm{int}}).
\]
Consequently, on any complete table, setting all predicted interactions to zero ($\hat{Y}^{(0)} = P_{\mathrm{add}}\hat{Y}$) strictly reduces full-table MSE if and only if $\mathrm{MSE}(\hat{Y}_{\mathrm{int}}, Y_{\mathrm{int}}) > \mathrm{Var}(Y_{\mathrm{int}})$, i.e.\ whenever $\mathrm{MSE}_{\mathrm{int}}/\mathrm{Var}_{\mathrm{obs}} > 1$. Writing relative predicted interaction amplitude as $k = \|\hat{Y}_{\mathrm{int}}\|/\|Y_{\mathrm{int}}\|$ gives the exact identity $\mathrm{MSE}_{\mathrm{int}}/\mathrm{Var}_{\mathrm{obs}} = 1 + k^2 - 2rk$, so predicted interactions reduce error if and only if $k < 2r$ (Supplementary Note~1; Supplementary Fig.~S1). For cross-validated supervised models, stitching out-of-fold predictions $f^{(-k)}$ across folds $k$ before applying $(I - P_{\mathrm{add}})$ mixes fold-specific main-effect estimates and mechanically injects $-\frac{1}{L-1}Y_{\mathrm{int}}$ even into a strictly additive predictor (yielding spurious $r_{\mathrm{int}} \approx -1$ and $\mathrm{MSE}_{\mathrm{int}}/\mathrm{Var} \approx (1 + \frac{1}{L-1})^2$ in leave-one-ligand-out CV, and analogous anchor-stitching bias on out-of-fold LLM anchors; Supplementary Note~1). To eliminate this artefact completely, we perform \emph{within-fold functional ANOVA decomposition}: inside each fold $k$, the frozen predictor $f^{(-k)}$ is evaluated across the full experimental table and projected into $P_{\mathrm{add}}f^{(-k)}$ and $(I - P_{\mathrm{add}})f^{(-k)}$ before extracting held-out test entries $(a,b)\in\mathrm{Test}_k$. Under this unbiased estimator, every strictly additive null model satisfies $(I - P_{\mathrm{add}})f^{(-k)} \equiv 0$, $\mathrm{MSE}_{\mathrm{int}}/\mathrm{Var}_{\mathrm{obs}} = 1.00$ and $\Delta\mathrm{MSE}_0 = 0.0\%$. Because stitched out-of-fold components $\hat{Y}_{\mathrm{add}}^{\mathrm{WF}} - P_{\mathrm{add}}Y$ and $\hat{Y}_{\mathrm{int}}^{\mathrm{WF}}$ are neither strictly orthogonal nor zero-mean across folds, full-table MSE change satisfies the exact uncentred inner-product identity $\mathrm{MSE}(\hat{Y}^{\mathrm{WF}}, Y) - \mathrm{MSE}(\hat{Y}_{\mathrm{add}}^{\mathrm{WF}}, Y) = [\mathrm{MSE}(\hat{Y}_{\mathrm{int}}^{\mathrm{WF}}, Y_{\mathrm{int}}) - \mathrm{Var}(Y_{\mathrm{int}})] + \frac{2}{n}\langle \hat{Y}_{\mathrm{add}}^{\mathrm{WF}} - P_{\mathrm{add}}Y,\, \hat{Y}_{\mathrm{int}}^{\mathrm{WF}}\rangle$, verified to machine precision ($< 10^{-15}$) across all benchmarks (Supplementary Notes~1 and~8). We therefore keep the complete-table theorem distinct from the out-of-fold zeroing gain and report both raw and monotone scale-transformed (free-energy logit and Blom rank-normal) controls with cluster-level bootstrap 95\% confidence intervals (15 halides in Buchwald--Hartwig, 12 ligands in Suzuki--Miyaura, 37 drugs in O'Neil, primary mutation sites in protein DMS, 131 double perturbations in Norman 2019 and 17 studies in behaviour; Supplementary Note~8).

\subsection*{Tukey one-degree-of-freedom non-additivity projection}
For a two-way matrix $M_{ij}$ (the 60-cell ligand $\times$ aryl halide mean yield matrix in Buchwald--Hartwig C--N cross-coupling), let $r_i = \bar{M}_{i\cdot} - \bar{M}$ and $c_j = \bar{M}_{\cdot j} - \bar{M}$ denote the row and column main effects. Following Tukey\textsuperscript{32}, the one-degree-of-freedom monotone saturation basis is $T_{ij} = (I - P_{\mathrm{add}})(r_i c_j)$ (and analogously $T(m_1, m_2) = (I - P_{\mathrm{add}})(e_{m_1} e_{m_2})$ for pairwise protein double-mutant main effects). Projecting both observed interactions $Y_{\mathrm{int}}$ and predicted interactions $\hat{Y}_{\mathrm{int}}$ orthogonally onto $T$ yields the Tukey ceiling component $\alpha T$ and the genuine non-Tukey residual $Y_{\mathrm{int}}^{\mathrm{gen}} = Y_{\mathrm{int}} - \frac{\langle T, Y_{\mathrm{int}}\rangle}{\|T\|^2} T$ (and analogously $\hat{Y}_{\mathrm{int}}^{\mathrm{gen}}$).

\subsection*{Datasets, representations and model evaluations}
\textbf{Social science (17 factorial studies, human forecasters and exact ceilings).} From the Ashokkumar et al.\textsuperscript{1} official Code Ocean archive (capsule 9843791) and accompanying 2026 frontier forecasting release (\texttt{expectedparrot/llm-experiment-forecasting}), we assembled 17 crossed factorial studies (258 cell-level outcomes) by combining 12 complete factorials with five embedded factorials recovered from multi-arm designs (Extended Data Table~2; Supplementary Note~2). Respondent-level outcomes (\texttt{rct\_responses.RDS}) provided directly measured within-cell dispersion ($\bar{\sigma}_{\mathrm{indiv}} = 0.273$) and 200-split participant repeatability ceilings ($r_{\mathrm{ceil}} = 0.978$ additive, $0.642$ interaction; $0.845$ median on six high-SNR studies with $F \ge 2.0$), alongside pre-2021 versus post-2021/unpublished publication metadata. Pooled human forecasters ($8,063$ forecasts from $1,046$ participants in \texttt{forecasting\_responses.RDS}) and Archive 2 PhD megastudy experts (\texttt{megastudies.RDS}) were evaluated without post-hoc sign flipping alongside 2,000$\times$ study-cluster bootstrap 95\% CIs. Open-weight models (Qwen2.5-0.5B-Instruct, DeepSeek-R1-Distill-Qwen-1.5B, Qwen3-4B, Qwen2.5-7B-Instruct and Llama-3.1-8B-Instruct via vLLM BF16; DeepSeek-R1-Distill-Qwen-32B via 4-bit NF4) were evaluated locally on exact verbatim scenarios using a structured JSON two-means prompt, toggling explicit \texttt{<think>} or step-by-step reasoning on identical checkpoints (2,048-token budget with clean JSON continuation for DeepSeek-R1-32B across 15 paired studies, 210 cells; Supplementary Note~2).

\textbf{Synthetic chemistry, oncology pharmacology and commercial LLM natural-science benchmark.} In chemistry, we analysed all 3,955 Buchwald--Hartwig C--N\textsuperscript{2} and 5,760 Suzuki--Miyaura C--C\textsuperscript{51,52} reactions across 120-dim DFT\textsuperscript{2}, 2,048-bit RDKit ECFP4, SMILES, categorical controls, ChemBERTa-77M-MTR\textsuperscript{53} with a residual MLP head and 3-layer PyTorch Edge-GIN\textsuperscript{54} (Supplementary Note~3). In oncology, we analysed all 22,737 O'Neil assays\textsuperscript{3} (37/38 drugs matched to structures, 37/39 cell lines to transcriptomics; 20,757 matched assays, 561 unique pairs; 583 in categorical controls) across SMILES, ECFP4, ChemBERTa-77M-MTR DeepSynergy ResNet and PyTorch Edge-GIN under pre-defined drug-pair folds. To audit frontier LLMs directly in natural science without leakage, we evaluated ten 2026 commercial versions across two families (GPT-5.6-Luna, GPT-6-Luna, GPT-6.1-Terra, GPT-6-Sol, GPT-6.1-Sol, GPT-6.2-Sol; Claude Fable 5.2, Opus, Sonnet, Haiku) across 80 blinded sessions (5,700 predictions; web search and code disabled) on 180 Suzuki--Miyaura reactions and 105 complete clinical drug pairs among 15 degree-37 O'Neil drugs, in both zero-shot mode and unbiased three-fold disjoint anchored holdouts (35 drug pairs or 4 unseen ligands per fold; Supplementary Note~4). Cross-laboratory residual-error correlations were computed across all 24 GPT $\times$ Claude pairs after regressing out observed true interactions. Split-half noise ceilings used 200 random context/cell-line splits with Spearman--Brown correction\textsuperscript{55} (Supplementary Note~7).

\textbf{Protein double-mutant epistasis.} From five deep mutational scanning benchmarks curated in Gelman et al.\textsuperscript{21} (GB1\textsuperscript{29}, PAB1, UBE4B, avGFP\textsuperscript{30} and Bgl3), we sampled 3,500 connected double mutants per protein (17,500 total) stratified across positions such that both constituent single mutants were observed and each single mutation appeared in at least three pairs. Zero-shot scaling across ESM-2\textsuperscript{4} (8M, 35M, 150M and 650M parameters) used exact symmetric masked-conditional scoring, masking the target site in the presence of the partner mutation to eliminate target-site leakage, with 5-fold out-of-fold affine calibration to experimental fitness scale. Supervised controls extracted final-layer ESM-2 650M mutated-site and global-mean delta embeddings (24-component PCA) combined symmetrically with single-mutant fitness and sequence separation under strict 5-fold unseen-pair holdout.

\textbf{Single-cell double-gene perturbations (replication of Ahlmann-Eltze et al.\textsuperscript{19}).} To connect our within-fold three-control framework directly to single-cell perturbation benchmarks\textsuperscript{19}, we analysed the Norman et al.\textsuperscript{56} K562 CRISPRa Perturb-seq dataset ($111,445$ cells, $105$ single-gene and $131$ connected double-gene perturbations with $\ge 20$ cells per condition). Raw UMI counts were normalised to $\log(1 + \mathrm{CP10K})$, pseudobulked per condition and randomly split cell-by-cell into two equal halves per condition to compute the empirical split-half noise ceiling ($r_{\mathrm{ceil}}$) across the $100$ most responsive readout genes. Gene-perturbation embeddings (24-dim PCA fit solely on single-gene shifts across the top 1,000 highest-variance genes) plus single-gene shift sums and absolute differences fed symmetric pair models under strict five-fold unseen-pair holdout: a per-gene HistGBDT (100 boosting iterations, maximum depth 4, learning rate 0.05) and a multi-output MLP (two hidden layers of 128 and 64 units with early stopping; Supplementary Notes~3 and~8), benchmarked against the strictly additive single-gene sum null control (exact single-gene sum on raw; per-gene linearly calibrated single-gene sum on rank-normal). For molecular similarity analysis across chemistry and oncology, nearest-neighbour ECFP4 Tanimoto similarity was defined identically in both domains as $S_{\mathrm{NN}}(a,b) = \max_{(a',b')\in\mathcal{D}_{\mathrm{train}}} \min(T(a,a'), T(b,b'))$, symmetrised over unordered drug pairs.

\textbf{Peer review, human--AI teams and five-way closed-loop causal ablation.} From the pinned Zubeldia et al.\textsuperscript{22} archive covering 337 matched planted errors across 15 astrophysics and 15 machine-learning papers plus unmodified-paper audits, we computed observed inter-model Jaccard overlap, exact independence-expected Jaccard $p_a p_b / (p_a + p_b - p_a p_b)$, chance-corrected Cohen's $\kappa$, unique catch shares, unmodified-paper confirmed issues and permutation-averaged mixed-panel gains ($2 \times \text{L2} + 1 \times \text{L25}$). From ChatBench\textsuperscript{23} (191 STEM questions), we computed paired coverage gains and 95\% bootstrap CIs for third-source augmentation under Llama 3.1 8B and GPT-4o. For closed-loop discovery and causal mechanism identification, we simulated multi-round sequential acquisition without replacement using strict out-of-fold surrogates in chemistry (66 slices $\times$ 10 rounds), oncology pure pairwise synergy $Y_{\mathrm{int}}$ (39 cell lines $\times$ 10 rounds $\times$ 5 pairs) and behaviour (8 multi-$2 \times 2$ studies $\times$ 5 rounds), executing a five-way causal ablation comparing full AI predictions ($f$), zeroed additive-only predictions ($P_{\mathrm{add}}f$), exact ground-truth main effects ($P_{\mathrm{add}}Y$), full ground truth ($Y$) and uniform random sampling under identical candidate pools, budgets and objectives. Every round tracked mean observed additive return, normalised Shannon entropy $H/H_{\max} = -\sum_k p_k \log p_k / \log K$, unique factor coverage, top-5\% interaction hits and cumulative peak interaction discovery with 2,000-resample paired 95\% bootstrap CIs against random selection, supplemented by an outcome-independent 2D RDKit ECFP4 PCA map of all 583 oncology drug pairs (90th-percentile radial extent $r_{90}$ of repeatedly queried pairs) and multi-horizon (5--20 rounds) plus noisy-feedback ($\sigma = 5.0$) robustness checks (Supplementary Note~6).

\subsection*{Data and code availability}
All analysed datasets are drawn from publicly released scientific archives\textsuperscript{1--3,21--23}. Custom analysis, orthogonal decomposition, open-weight and ESM-2 inference, closed-loop simulation and figure-generation scripts, together with source summary tables, are publicly available at \url{https://github.com/code-space-experiment/additive-illusion-science}.

\section*{References}
\footnotesize
\begin{enumerate}[leftmargin=1.8em,itemsep=1.5pt,topsep=2pt]
\item Ashokkumar, A., Hewitt, L., Ghezae, I. \& Willer, R. Large language models can predict the results of social science experiments. \textit{Nature} \textbf{656}, 115--122 (2026).
\item Ahneman, D. T., Estrada, J. G., Lin, S., Dreher, S. D. \& Doyle, A. G. Predicting reaction performance in C--N cross-coupling using machine learning. \textit{Science} \textbf{360}, 186--190 (2018).
\item O'Neil, J. \textit{et al.} An unbiased oncology compound screen to identify novel combination strategies. \textit{Mol. Cancer Ther.} \textbf{15}, 1155--1162 (2016).
\item Lin, Z. \textit{et al.} Evolutionary-scale prediction of atomic-level protein structure with a language model. \textit{Science} \textbf{379}, 1123--1130 (2023).
\item Jumper, J. \textit{et al.} Highly accurate protein structure prediction with AlphaFold. \textit{Nature} \textbf{596}, 583--589 (2021).
\item Abramson, J. \textit{et al.} Accurate structure prediction of biomolecular interactions with AlphaFold 3. \textit{Nature} \textbf{630}, 493--500 (2024).
\item Merchant, A. \textit{et al.} Scaling deep learning for materials discovery. \textit{Nature} \textbf{624}, 80--85 (2023).
\item Wang, H. \textit{et al.} Scientific discovery in the age of artificial intelligence. \textit{Nature} \textbf{620}, 47--60 (2023).
\item Binz, M. \textit{et al.} A foundation model to predict and capture human cognition. \textit{Nature} \textbf{644}, 1002--1009 (2025).
\item Szymanski, N. J. \textit{et al.} An autonomous laboratory for the accelerated synthesis of inorganic materials. \textit{Nature} \textbf{624}, 86--91 (2023).
\item Boiko, D. A., MacKnight, R., Kline, B. \& Gomes, G. Autonomous chemical research with large language models. \textit{Nature} \textbf{624}, 570--578 (2023).
\item Hao, Q., Xu, F., Li, Y. \& Evans, J. Artificial intelligence tools expand scientists' impact but contract science's focus. \textit{Nature} \textbf{649}, 1237--1243 (2026).
\item Messeri, L. \& Crockett, M. J. Artificial intelligence and illusions of understanding in scientific research. \textit{Nature} \textbf{627}, 49--58 (2024).
\item Doshi, A. R. \& Hauser, O. P. Generative AI enhances individual creativity but reduces the collective diversity of novel content. \textit{Sci. Adv.} \textbf{10}, eadn5290 (2024).
\item Park, M., Leahey, E. \& Funk, R. J. Papers and patents are becoming less disruptive over time. \textit{Nature} \textbf{613}, 138--144 (2023).
\item Phillips, P. C. Epistasis --- the essential role of gene interactions in the structure and evolution of genetic systems. \textit{Nat. Rev. Genet.} \textbf{9}, 855--867 (2008).
\item Loewe, S. The problem of synergism and antagonism of combined drugs. \textit{Arzneimittelforschung} \textbf{3}, 285--290 (1953).
\item Platt, J. R. Strong inference. \textit{Science} \textbf{146}, 347--353 (1964).
\item Ahlmann-Eltze, C., Huber, W. \& Anders, S. Deep-learning-based gene perturbation effect prediction does not yet outperform simple linear baselines. \textit{Nat. Methods} \textbf{22}, 1657--1661 (2025).
\item Bisbee, J., Clinton, J. D., Dorff, C., Kenkel, B. \& Larson, J. M. Synthetic replacements for human survey data? The perils of large language models. \textit{Polit. Anal.} \textbf{32}, 401--416 (2024).
\item Gelman, S., Fahlberg, S. A., Heinzelman, P., Romero, P. A. \& Gitter, A. Neural networks to learn protein sequence--function relationships from deep mutational scanning data. \textit{Proc. Natl Acad. Sci. USA} \textbf{118}, e2104878118 (2021).
\item Zubeldia, \'{I}. \textit{et al.} Auditing AI peer reviewers. Preprint at \url{https://arxiv.org/abs/2611.17052} (2026).
\item Chang, S., Anderson, A. \& Hofman, J. M. ChatBench: from static benchmarks to human--AI evaluation. In \textit{Proc. 63rd Annual Meeting of the Association for Computational Linguistics (ACL)}, 26009--26038 (2025).
\item Chuang, K. V. \& Keiser, M. J. Comment on ``Predicting reaction performance in C--N cross-coupling using machine learning''. \textit{Science} \textbf{362}, eaat8603 (2018).
\item Estrada, J. G., Ahneman, D. T., Sheridan, R. P., Dreher, S. D. \& Doyle, A. G. Response to Comment on ``Predicting reaction performance in C--N cross-coupling using machine learning''. \textit{Science} \textbf{362}, eaat8763 (2018).
\item Preuer, K. \textit{et al.} DeepSynergy: predicting anti-cancer drug synergy with deep learning. \textit{Bioinformatics} \textbf{34}, 1538--1546 (2018).
\item Menden, M. P. \textit{et al.} Community assessment to advance computational prediction of cancer drug combinations in a pharmacogenomic screen. \textit{Nat. Commun.} \textbf{10}, 2674 (2019).
\item Zagidullin, B. \textit{et al.} DrugComb: an integrative cancer drug combination data portal. \textit{Nucleic Acids Res.} \textbf{47}, W43--W51 (2019).
\item Olson, C. A., Wu, N. C. \& Sun, R. A comprehensive biophysical description of pairwise epistasis throughout an entire protein domain. \textit{Curr. Biol.} \textbf{24}, 2643--2651 (2014).
\item Sarkisyan, K. S. \textit{et al.} Local fitness landscape of the green fluorescent protein. \textit{Nature} \textbf{533}, 397--401 (2016).
\item Wei, J. \textit{et al.} Chain-of-thought prompting elicits reasoning in large language models. In \textit{Adv. Neural Inf. Process. Syst.} \textbf{35}, 24824--24837 (2022).
\item Tukey, J. W. One degree of freedom for non-additivity. \textit{Biometrics} \textbf{5}, 232--242 (1949).
\item Box, G. E. P. \& Cox, D. R. An analysis of transformations. \textit{J. R. Stat. Soc. B} \textbf{26}, 211--243 (1964).
\item Loftus, G. R. On interpretation of interactions. \textit{Mem. Cogn.} \textbf{6}, 312--319 (1978).
\item Wagenmakers, E.-J., Krypotos, A.-M., Criss, A. H. \& Iverson, G. On the interpretation of removable interactions: a survey of the field 33 years after Loftus. \textit{Mem. Cogn.} \textbf{40}, 145--160 (2012).
\item Sailer, Z. R. \& Harms, M. J. Detecting high-order epistasis in nonlinear genotype--phenotype maps. \textit{Genetics} \textbf{205}, 1079--1088 (2017).
\item Otwinowski, J., McCandlish, D. M. \& Plotkin, J. B. Inferring the shape of global epistasis. \textit{Proc. Natl Acad. Sci. USA} \textbf{115}, E7550--E7558 (2018).
\item Kim, J. \textit{et al.} Correlated errors in large language models. In \textit{Proc. 42nd International Conference on Machine Learning (ICML)}, PMLR \textbf{267} (2025).
\item Kleinberg, J. \& Raghavan, M. Algorithmic monoculture and social welfare. \textit{Proc. Natl Acad. Sci. USA} \textbf{118}, e2018340118 (2021).
\item Bommasani, R., Creel, K. A., Kumar, A., Jurafsky, D. \& Liang, P. Picking on the same person: does algorithmic monoculture lead to outcome homogenization? In \textit{Adv. Neural Inf. Process. Syst.} \textbf{35}, 3663--3678 (2022).
\item Liang, W. \textit{et al.} Can large language models provide useful feedback on research papers? A large-scale empirical analysis. \textit{NEJM AI} \textbf{1}, AIoa2400196 (2024).
\item Vaccaro, M., Almaatouq, A. \& Malone, T. When combinations of humans and AI are useful: a systematic review and meta-analysis. \textit{Nat. Hum. Behav.} \textbf{8}, 2293--2303 (2024).
\item Lorenz, J., Rauhut, H., Schweitzer, F. \& Helbing, D. How social influence can undermine the wisdom of crowd effect. \textit{Proc. Natl Acad. Sci. USA} \textbf{108}, 9020--9025 (2011).
\item Hong, L. \& Page, S. E. Groups of diverse problem solvers can outperform groups of high-ability problem solvers. \textit{Proc. Natl Acad. Sci. USA} \textbf{101}, 16385--16389 (2004).
\item Shahriari, B., Swersky, K., Wang, Z., Adams, R. P. \& de Freitas, N. Taking the human out of the loop: a review of Bayesian optimization. \textit{Proc. IEEE} \textbf{104}, 148--175 (2016).
\item Shields, B. J. \textit{et al.} Bayesian reaction optimization as a tool for chemical synthesis. \textit{Nature} \textbf{590}, 89--96 (2021).
\item Seung, H. S., Opper, M. \& Sompolinsky, H. Query by committee. In \textit{Proc. 5th Annual Workshop on Computational Learning Theory}, 287--294 (1992).
\item Geirhos, R. \textit{et al.} Shortcut learning in deep neural networks. \textit{Nat. Mach. Intell.} \textbf{2}, 665--673 (2020).
\item Kapoor, S. \& Narayanan, A. Leakage and the reproducibility crisis in machine-learning-based science. \textit{Patterns} \textbf{4}, 100804 (2023).
\item Atkinson, A. C. \& Fedorov, V. V. The design of experiments for discriminating between two rival models. \textit{Biometrika} \textbf{62}, 57--70 (1975).
\item Perera, D. \textit{et al.} A platform for automated nanomole-scale reaction screening and micromole-scale synthesis in flow. \textit{Science} \textbf{359}, 429--434 (2018).
\item Schwaller, P., Vaucher, A. C., Laino, T. \& Reymond, J.-L. Prediction of chemical reaction yields using deep learning. \textit{Mach. Learn.: Sci. Technol.} \textbf{2}, 015016 (2021).
\item Ahmad, W., Simon, E., Chithrananda, S., Grand, G. \& Ramsundar, B. ChemBERTa-2: towards chemical foundation models. Preprint at \url{https://arxiv.org/abs/2209.01712} (2022).
\item Xu, K., Hu, W., Leskovec, J. \& Jegelka, S. How powerful are graph neural networks? In \textit{Proc. 7th International Conference on Learning Representations (ICLR)} (2019).
\item Spearman, C. The proof and measurement of association between two things. \textit{Am. J. Psychol.} \textbf{15}, 72--101 (1904).
\item Norman, T. M. \textit{et al.} Exploring genetic interaction manifolds constructed from rich single-cell phenotypes. \textit{Science} \textbf{365}, 786--793 (2019).
\item Yang, A. \textit{et al.} Qwen3 technical report. Preprint at \url{https://arxiv.org/abs/2505.09388} (2025).
\end{enumerate}

\section*{Acknowledgements}
We thank the authors and maintainers of the public experimental archives and open-weight models analysed in this study (Ashokkumar et al., the Doyle group, O'Neil et al., Gelman et al., Norman et al., Zubeldia et al.\ and ChatBench) for making their datasets and checkpoints publicly available. The authors used AI tools (GPT, Gemini and Claude) to assist with language polishing, manuscript typesetting and experimental code implementation, and evaluated open-weight language, chemical and protein models as experimental subjects in the benchmark tests. The authors take full responsibility for the analysis, interpretation and content of the manuscript.

\FloatBarrier
\clearpage
\fancyhead[R]{\sffamily\footnotesize\color{textgrey} Extended Data and Supplementary Information}
{\sffamily\footnotesize\bfseries\color{natureblue} EXTENDED DATA \& SUPPLEMENTARY INFORMATION}
\vspace{3pt}
{\Large\bfseries Extended Data and Supplementary Information}
\vspace{4pt}
\hrule
\vspace{8pt}

{\setlength{\fboxsep}{8pt}%
\noindent\colorbox{summarybg}{%
  \parbox{\dimexpr\linewidth-2\fboxsep\relax}{%
    {\sffamily\small\bfseries\color{natureblue} Contents}\par\vspace{3pt}%
    {\sffamily\footnotesize
    \begin{itemize}[leftmargin=1.3em,itemsep=2pt,topsep=1pt]
      \item \textbf{Part A. Extended Data Figures (Figs.~1--5):} per-study behavioural audit across all 17 studies; 60-cell Buchwald--Hartwig Tukey decomposition across three architectures; ESM-2 protein double-mutant epistasis across five landscapes; dual-metric pure-interaction closed-loop discovery curves; and downstream homogenisation in AI peer review and ChatBench human--AI STEM teams.
      \item \textbf{Part B. Extended Data Tables (Tables~1--5; 10 Extended Data items total):} master cross-domain summary, 17 behavioural factorial studies, 17 LLM configurations with 95\% bootstrap CIs, five-protein epistasis benchmark, and empirical noise ceilings with the high-SNR behavioural audit.
      \item \textbf{Part C. Supplementary Information (Notes~1--10 \& Supplementary Data~1):} orthogonal ANOVA, CV-stitching bias theorem, exact uncentred cross-term identity and Tukey derivations; 17-study archive construction; open-weight LLM prompts and parsing rules; feature engineering and hyperparameters; peer-review independence baseline and ChatBench inference; five-way closed-loop causal ablation, component swaps, cluster-bootstrap coverage and Source Data index; empirical noise ceilings and Suzuki--Miyaura diagnostics; unbiased within-fold three-control matrix and Supplementary Data~1; cross-implementation sensitivity audit (Note~9); and directly measured behavioural ceilings, human forecasters, temporal stratification, 10-model 2026 commercial frontier natural-science audit and multi-horizon closed-loop robustness (Note~10).
    \end{itemize}}%
  }%
}}

\vspace{6pt}
\section*{Part A. Extended Data Figures}

\edfig{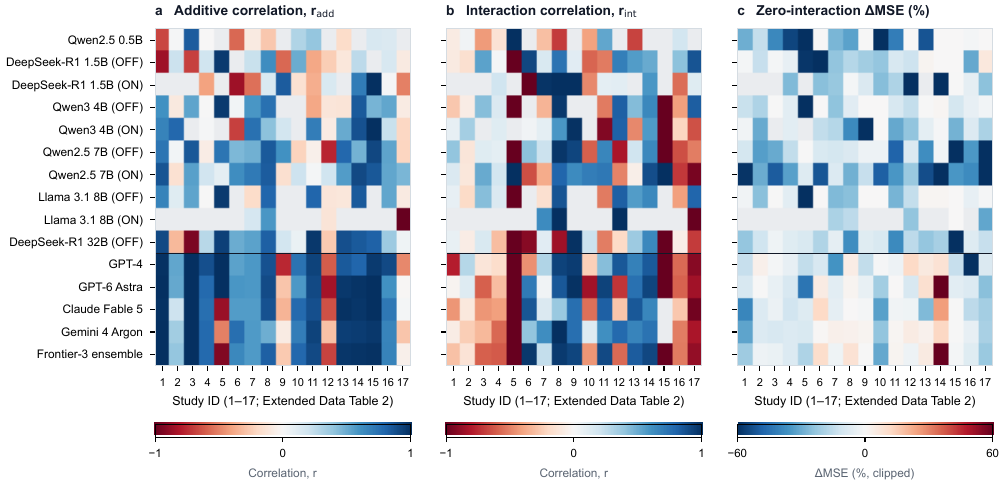}{1}{\textbf{Study-level audit across all 17 behavioural factorials and 15 model configurations.} Columns correspond to studies 1--17 in Extended Data Table~2 (including five embedded multi-arm factorials) and rows correspond to open-weight checkpoints (top, 0.5B--32B) and 2024--2026 commercial frontier models (bottom). \textbf{a}, Additive correlation ($r_{\mathrm{add}}$). \textbf{b}, Interaction correlation ($r_{\mathrm{int}}$). \textbf{c}, Full-table percentage MSE change ($\Delta\mathrm{MSE}$, clipped to $\pm 60\%$) after zeroing predicted interactions; blue indicates lower error and light grey indicates missing or zero-variance completions.}

\edfig{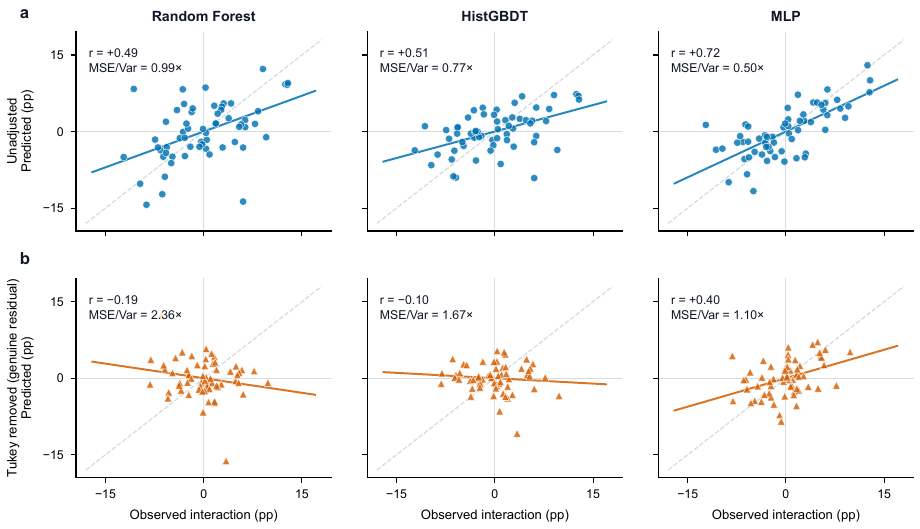}{2}{\textbf{Unadjusted versus non-Tukey interaction accuracy across three model families in Buchwald--Hartwig catalysis.} \textbf{a}, Predicted versus observed yield interactions across the 60 ligand $\times$ aryl halide cells under unseen-pair holdout using SMILES fingerprints for Random Forest, HistGBDT and MLP. \textbf{b}, Identical axes after orthogonal removal of Tukey's one-degree-of-freedom yield-ceiling component from both observations and predictions. Solid lines show ordinary least-squares fits; dashed lines mark identity.}

\edfig{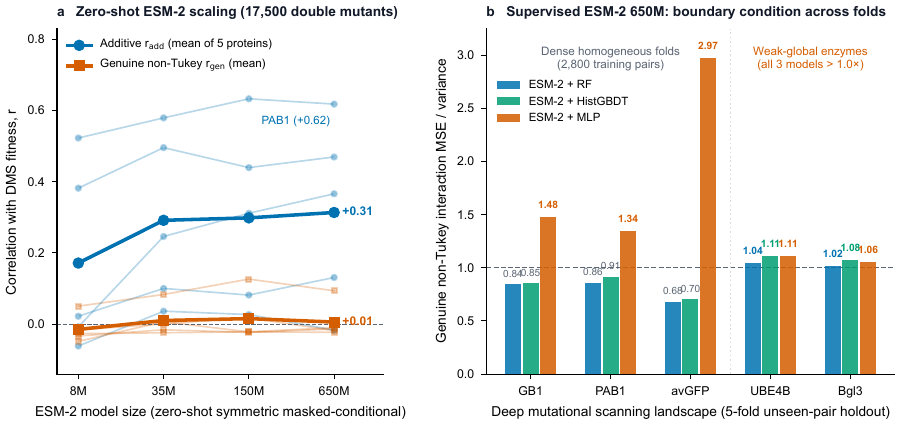}{3}{\textbf{Protein double-mutant epistasis across five deep mutational scanning landscapes (17,500 double mutants).} \textbf{a}, Zero-shot ESM-2 scaling (8M--650M parameters) using symmetric masked-conditional scoring without target-site leakage. Faint curves show individual proteins (GB1, PAB1, avGFP, UBE4B, Bgl3) and bold lines show the five-protein mean for additive correlation ($r_{\mathrm{add}}$, blue) and non-Tukey epistasis ($r_{\mathrm{gen}}$, orange). \textbf{b}, Supervised ESM-2 650M models under 5-fold unseen-pair holdout, comparing genuine non-Tukey interaction error ratios across architectures and protein folds.}

\edfig{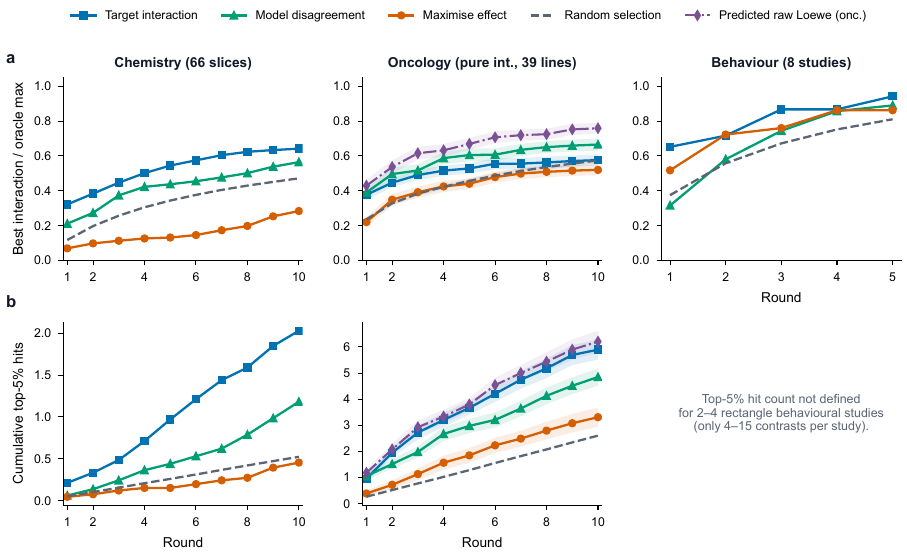}{4}{\textbf{Closed-loop interaction discovery under peak-fraction and top-5\% hit metrics across three domains.} \textbf{a}, Cumulative maximum true orthogonal interaction found by round $t$, expressed as a fraction of the observed post-hoc maximum in each slice, cell line or study. \textbf{b}, Cumulative top-5\% strongest true orthogonal interactions found per slice or cell line. Columns show chemistry (66 Buchwald--Hartwig slices, 10 rounds), oncology scored on pure orthogonal pairwise synergy $Y_{\mathrm{int}}$ (39 cell lines, 10 rounds of 5 pairs; means $\pm$ s.e.m.\ shaded bands; full 95\% CIs in Supplementary Note~6), and behavioural science (8 multi-$2\times 2$ studies, 5 rounds; top-5\% hits omitted because studies contain 4--15 candidate contrasts).}

\edfig{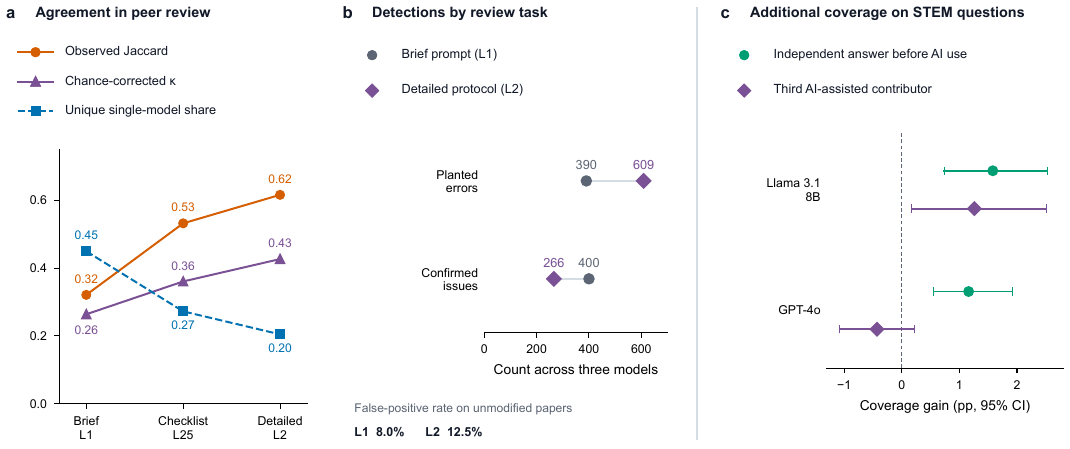}{5}{\textbf{Downstream homogenisation in AI peer review and human--AI STEM problem solving.} \textbf{a}, Across 337 planted errors in astrophysics and machine learning\textsuperscript{22}, tightening prompt standardisation (L1 $\to$ L25 $\to$ L2) raises observed Jaccard overlap and chance-corrected Cohen's $\kappa$ while lowering the single-model unique catch share. \textbf{b}, Three-model summed detections on planted errors versus confirmed flaws on unmodified manuscripts. \textbf{c}, Human--AI coverage gains on 191 STEM questions in ChatBench\textsuperscript{23} (means and 95\% question-level paired bootstrap CIs) under Llama 3.1 8B and GPT-4o.}

\FloatBarrier
\clearpage
\section*{Part B. Extended Data Tables}

\noindent\begin{minipage}{\linewidth}
{\sffamily\footnotesize\textbf{Extended Data Table 1 $|$ Master summary of additive transfer versus interaction limits across experimental benchmarks (unbiased within-fold decomposition).} All supervised chemistry, oncology, protein and single-cell models use within-fold functional ANOVA so additive null models sit at exact $\mathrm{MSE}_{\mathrm{int}}/\mathrm{Var} = 1.00\times$ and $\Delta\mathrm{MSE}_0 = 0.0\%$. Full raw, logit and rank-normal controls plus seen-factor local interpolation are listed in Supplementary Data~1.}

\vspace{3pt}
\noindent\resizebox{\linewidth}{!}{%
\sffamily\begin{tabular}{@{}lllrrrr@{}}\toprule
Domain \& evaluation split & Model / representation & $N$ units & $r_{\mathrm{add}}$ & $r_{\mathrm{int}}$ & $\mathrm{MSE}_{\mathrm{int}}/\mathrm{Var}$ & $\Delta\mathrm{MSE}_{0}$ (\%)\\\midrule
\textbf{Behavioural science} (17 factorials) & GPT-4 (2024) & 258 cells & $+0.883$ & $-0.004$ & $2.22\times$ & $-12.3$ \\
 & GPT-6 Astra (2026) & 258 cells & $+0.850$ & $+0.022$ & $1.24\times$ & $-4.6$ \\
 & Claude Fable 5 (2026) & 258 cells & $+0.866$ & $-0.012$ & $1.63\times$ & $-10.5$ \\
 & Gemini 4 Argon (2026) & 258 cells & $+0.869$ & $-0.091$ & $1.33\times$ & $-5.8$ \\
 & Frontier-3 ensemble & 258 cells & $+0.871$ & $-0.032$ & $1.23\times$ & $-4.1$ \\\midrule
\textbf{Chemistry (BH)} (unseen ligand, logit) & Additive Null Ridge & 60 L$\times$H & $+0.860$ & $+0.202$ & $1.00\times$ & $+0.1$ \\
 & ECFP4 HistGBDT / MLP & 60 L$\times$H & $+0.850\text{--}0.851$ & $+0.122\text{--}+0.129$ & $1.07\text{--}1.20\times$ & $-2.5$ to $-5.4$ \\
 & ChemBERTa-77M ResNet & 60 L$\times$H & $+0.684$ & $-0.083$ & $2.86\times$ & $-18.0$ \\
\textbf{Suzuki--Miyaura} (unseen ligand, logit) & Additive Null Ridge & 180 S$\times$L & $+0.596$ & $0.000$ & $1.00\times$ & $0.0$ \\
 & ECFP4 HistGBDT / MLP & 180 S$\times$L & $+0.663\text{--}0.726$ & $-0.057\text{--}+0.016$ & $1.30\text{--}1.63\times$ & $-11.2$ to $-17.9$ \\
 & ChemBERTa-77M ResNet & 180 S$\times$L & $+0.670$ & $+0.297$ & $1.13\times$ & $-5.4$ \\\midrule
\textbf{Oncology} (pair holdout, rank-norm) & Additive Null Ridge ($r_{\mathrm{ov}} = +0.742$) & 561 pairs & $+0.938$ & $+0.011$ & $1.00\times$ & $0.0$ \\
 & ECFP4+RNA HistGBDT / MLP & 561 pairs & $+0.972\text{--}0.986$ & $+0.093\text{--}+0.116$ & $1.25\text{--}1.86\times$ & $-24.8$ to $-45.0$ \\
 & ChemBERTa-77M + RNA ResNet & 561 pairs & $+0.990$ & $+0.068$ & $1.74\times$ & $-42.0$ \\\midrule
\textbf{Protein epistasis} (5 DMS landscapes) & ESM-2 zero-shot (8M $\to$ 650M) & 17,500 pairs & $+0.172 \to +0.314$ & $-0.015\text{--}+0.016$ & $1.00\times$ & $-0.04$ to $+0.05$ \\
 & Supervised ESM-2 + MLP (5 proteins, rn) & 17,500 pairs & $+0.787\text{--}0.995$ & $+0.119\text{--}+0.437$ & $1.01\text{--}1.15\times$ & $-6.6$ to $-17.8$ \\
 & Supervised HistGBDT (UBE4B/avGFP/Bgl3, rn) & 10,500 pairs & $+0.851\text{--}0.975$ & $+0.213\text{--}+0.313$ & $0.91\text{--}0.97\times$ & $-3.6$ to $+0.9$ \\
 & Supervised HistGBDT (GB1/PAB1, rn) & 7,000 pairs & $+0.967\text{--}0.998$ & $+0.455\text{--}+0.648$ & $0.58\text{--}0.80\times$ & $+8.4$ to $+61.7$ \\\midrule
\textbf{Single-cell Norman 2019} (ref.~19, raw) & Additive Null (single-gene sum) & 13,100 entries & $+0.925$ & $0.000$ & $1.00\times$ & $0.0$ \\
 & PertEmb HistGBDT / MLP (raw) & 13,100 entries & $+0.505\text{--}0.917$ & $+0.151\text{--}+0.343$ & $1.06\text{--}2.13\times$ & $-12.1$ to $-14.8$ \\
\textbf{Single-cell Norman 2019} (rank-normal) & PertEmb HistGBDT / MLP (rank-norm) & 13,100 entries & $+0.836\text{--}0.914$ & $+0.337\text{--}+0.361$ & $0.99\text{--}1.13\times$ & $-11.5$ to $-12.1$ \\
\bottomrule\end{tabular}}
\end{minipage}

\bigskip
\noindent\begin{minipage}{\linewidth}
{\sffamily\footnotesize\textbf{Extended Data Table 2 $|$ The 17 behavioural factorial studies.} Interaction share is the fraction of observed between-cell variance lying in the orthogonal interaction subspace (median $6.3\%$, interquartile range $4.7\text{--}30.9\%$). The last three columns report archive GPT-4 performance.}

\vspace{3pt}
\noindent\resizebox{\linewidth}{!}{%
\sffamily\begin{tabular}{@{}rlllrrrrrr@{}}\toprule
ID & Study & Status & Design tier & Arms & Outcomes & Int.\ share (\%) & $r_{\mathrm{add}}$ & $r_{\mathrm{int}}$ & $\Delta\mathrm{MSE}_{0}$ (\%)\\\midrule
1 & Blair1131 & published & complete factorial & 12 & 1 & 5.5 & $+0.99$ & $-0.78$ & $-14.0$ \\
2 & Braman751 & published & complete factorial & 12 & 3 & 65.2 & $+0.52$ & $+0.28$ & $+3.3$ \\
3 & CalarcoS38 & unpublished & complete factorial & 12 & 1 & 0.1 & $+1.00$ & $-0.12$ & $-1.0$ \\
4 & Cohen1099 & unpublished & complete factorial & 12 & 3 & 6.7 & $+0.88$ & $-0.18$ & $-4.9$ \\
5 & FaheyS78 & unpublished & complete factorial & 4 & 1 & 58.0 & $+0.99$ & $-1.00$ & $-14.6$ \\
6 & Harbridge-Yong1032 & published & embedded multi-arm & 4 & 3 & 55.2 & $+0.53$ & $-0.46$ & $-9.5$ \\
7 & Iles1294 & unpublished & embedded multi-arm & 8 & 3 & 16.1 & $+0.57$ & $+0.30$ & $-35.6$ \\
8 & Kennedy1017 & published & complete factorial & 4 & 3 & 5.0 & $+0.87$ & $+0.93$ & $+4.6$ \\
9 & McCabeS19 & unpublished & embedded multi-arm & 4 & 2 & 4.7 & $-0.76$ & $+0.95$ & $-14.8$ \\
10 & McGinty730 & published & embedded multi-arm & 6 & 3 & 14.0 & $+0.73$ & $-0.24$ & $-0.8$ \\
11 & Melin1066 & unpublished & complete factorial & 6 & 2 & 2.5 & $+0.93$ & $+0.42$ & $-2.9$ \\
12 & Mezzapelle1439 & unpublished & complete factorial & 4 & 3 & 30.9 & $-0.61$ & $+0.85$ & $+12.1$ \\
13 & MunschS68 & unpublished & complete factorial & 12 & 1 & 6.3 & $+0.84$ & $+0.68$ & $+6.1$ \\
14 & SchaadS62 & unpublished & complete factorial & 8 & 1 & 5.3 & $+0.79$ & $+0.84$ & $+8.5$ \\
15 & ShannonS2 & published & embedded multi-arm & 4 & 1 & 2.2 & $+0.96$ & $-1.00$ & $-13.9$ \\
16 & Stoker1063 & unpublished & complete factorial & 8 & 3 & 2.5 & $+0.90$ & $-0.57$ & $-63.5$ \\
17 & bolsenM6 & unpublished & complete factorial & 4 & 3 & 36.3 & $-0.48$ & $-0.91$ & $-8.9$ \\
\bottomrule\end{tabular}}
\end{minipage}

\bigskip
\noindent\begin{minipage}{\linewidth}
{\sffamily\footnotesize\textbf{Extended Data Table 3 $|$ All 17 LLM configurations evaluated on the verbatim behavioural factorial archive.} Intervals in brackets denote 95\% study-cluster bootstrap CIs ($2{,}000$ resamples across all parsed studies). Wins reports studies where setting predicted interactions to zero reduced (or tied at zero predicted interaction) full-table MSE; where exact zero-interaction ties occur, strict improvements are noted in parentheses.}

\vspace{3pt}
\noindent\resizebox{\linewidth}{!}{%
\sffamily\begin{tabular}{@{}lrrrrrrrr@{}}\toprule
Model configuration & Studies & Cells & $r_{\mathrm{add}}$ [95\% CI] & $r_{\mathrm{int}}$ [95\% CI] & $\mathrm{MSE}_{\mathrm{int}}/\mathrm{Var}$ & Wins & $\Delta\mathrm{MSE}_{0}$ (\%)\\\midrule
\multicolumn{8}{@{}l}{\textbf{\color{natureblue}Open-weight checkpoints: effect-only prompt (baseline comparison)}}\\
Qwen3 4B (effect-only) & 17 & 258 & $-0.073$ [$-0.29,+0.06$] & $+0.029$ [$-0.28,+0.10$] & $3.52\times$ & 15/17 & $-9.8$ \\
Qwen2.5 7B (effect-only) & 17 & 258 & $-0.147$ & $+0.001$ & $4.64\times$ & 17/17 & $-10.3$ \\
Llama 3.1 8B (effect-only) & 17 & 258 & $-0.130$ & $+0.015$ & $4.36\times$ & 14/17 & $-8.0$ \\\midrule
\multicolumn{8}{@{}l}{\textbf{\color{natureblue}Open-weight checkpoints: structured two-means prompt (direct vs controlled reasoning)}}\\
Qwen2.5 0.5B (direct) & 17 & 242 & $+0.183$ [$-0.13,+0.50$] & $-0.035$ [$-0.25,+0.08$] & $17.85\times$ & 13/17 (11 strict) & $-37.2$ \\
DeepSeek-R1 1.5B (direct OFF) & 17 & 258 & $+0.000$ [$-0.46,+0.14$] & $+0.007$ [$-0.13,+0.36$] & $6.01\times$ & 14/17 (13 strict) & $-11.2$ \\
DeepSeek-R1 1.5B (reasoning ON) & 12 & 98 & $-0.061$ [$-0.24,+0.14$] & $+0.127$ [$-0.16,+0.43$] & $34.08\times$ & 12/12 (11 strict) & $-17.7$ \\
Qwen3 4B (direct OFF) & 17 & 258 & $+0.068$ [$-0.01,+0.31$] & $-0.050$ [$-0.13,+0.22$] & $2.68\times$ & 13/17 & $-7.2$ \\
Qwen3 4B (reasoning ON) & 15 & 202 & $+0.243$ [$+0.17,+0.43$] & $+0.141$ [$-0.10,+0.27$] & $7.52\times$ & 14/15 & $-22.8$ \\
Qwen2.5 7B (direct OFF) & 17 & 252 & $+0.245$ [$+0.07,+0.51$] & $-0.035$ [$-0.16,+0.18$] & $24.01\times$ & 17/17 & $-38.4$ \\
Qwen2.5 7B (CoT ON, 1024 tok) & 17 & 258 & $+0.289$ [$+0.14,+0.44$] & $-0.026$ [$-0.15,+0.21$] & $16.71\times$ & 17/17 & $-34.8$ \\
Llama 3.1 8B (direct OFF) & 17 & 258 & $+0.067$ [$+0.05,+0.38$] & $-0.147$ [$-0.18,+0.28$] & $9.09\times$ & 11/17 & $-15.4$ \\
Llama 3.1 8B (CoT ON, partial) & 5 & 24 & $+0.153$ [$-0.10,+0.41$] & $+0.512$ [$-0.04,+0.78$] & $7.24\times$ & 4/5 & $-18.3$ \\
DeepSeek-R1 32B (4-bit, direct) & 17 & 258 & $-0.017$ [$-0.34,+0.53$] & $-0.059$ [$-0.17,+0.07$] & $3.36\times$ & 17/17 & $-7.9$ \\
DeepSeek-R1 32B (direct, 15 matched) & 15 & 210 & $+0.043$ [$-0.39,+0.64$] & $-0.034$ [$-0.21,+0.11$] & $5.50\times$ & 15/15 & $-6.6$ \\
DeepSeek-R1 32B (reasoning ON, 15 matched) & 15 & 210 & $+0.057$ [$-0.36,+0.53$] & $-0.054$ [$-0.32,+0.35$] & $20.10\times$ & 15/15 & $-16.5$ \\\midrule
\multicolumn{8}{@{}l}{\textbf{\color{natureblue}Commercial frontier models (2024--2026) and equal-weight ensemble}}\\
GPT-4 (2024 archive) & 17 & 258 & $+0.883$ [$+0.58,+0.96$] & $-0.004$ [$-0.34,+0.22$] & $2.22\times$ & 12/17 & $-12.3$ \\
GPT-6 Astra (2026) & 17 & 258 & $+0.850$ [$+0.61,+0.96$] & $+0.022$ [$-0.28,+0.25$] & $1.24\times$ & 12/17 & $-4.6$ \\
Claude Fable 5 (2026) & 17 & 258 & $+0.866$ [$+0.60,+0.96$] & $-0.012$ [$-0.22,+0.35$] & $1.63\times$ & 14/17 (13 strict) & $-10.5$ \\
Gemini 4 Argon (2026) & 17 & 258 & $+0.869$ [$+0.62,+0.97$] & $-0.091$ [$-0.22,+0.27$] & $1.33\times$ & 9/17 (8 strict) & $-5.8$ \\
Frontier-3 ensemble (2026) & 17 & 258 & $+0.871$ [$+0.63,+0.97$] & $-0.032$ [$-0.28,+0.36$] & $1.23\times$ & 12/17 & $-4.1$ \\
\bottomrule\end{tabular}}
\end{minipage}

\bigskip
\noindent\begin{minipage}{\linewidth}
{\sffamily\footnotesize\textbf{Extended Data Table 4 $|$ Protein double-mutant epistasis across five deep mutational scanning landscapes ($3{,}500$ connected double mutants per protein; $17{,}500$ total).} Observed Tukey 1-df $R^2$ is $45.0\%$ on GB1, $15.8\%$ on avGFP, $10.8\%$ on PAB1, $4.0\%$ on UBE4B and $0.0\%$ on Bgl3. Supervised models use 5-fold unseen-pair holdout on ESM-2 650M embeddings; within-fold rank-normal scale controls are listed in Supplementary Data~1.}

\vspace{3pt}
\noindent\resizebox{\linewidth}{!}{%
\sffamily\begin{tabular}{@{}llrrrrrrrr@{}}\toprule
Paradigm \& model & Protein & Add.\ (\%) & $r_{\mathrm{add}}$ & $r_{\mathrm{int}}^{\mathrm{raw}}$ & $r_{\mathrm{Tukey}}$ & $r_{\mathrm{int}}^{\mathrm{gen}}$ & Gen M/V & $\Delta\mathrm{MSE}_{0}$ (\%)\\\midrule
\textbf{Zero-shot ESM-2 8M} & 5-protein mean & 73.5 & $+0.172$ & $-0.012$ & $+0.019$ & $-0.015$ & $1.00\times$ & $-0.04$ \\
\textbf{Zero-shot ESM-2 35M} & 5-protein mean & 73.5 & $+0.292$ & $+0.016$ & $+0.021$ & $+0.010$ & $1.00\times$ & $+0.01$ \\
\textbf{Zero-shot ESM-2 150M} & 5-protein mean & 73.5 & $+0.299$ & $+0.021$ & $+0.032$ & $+0.016$ & $1.00\times$ & $+0.05$ \\
\textbf{Zero-shot ESM-2 650M} & 5-protein mean & 73.5 & $+0.314$ & $+0.018$ & $+0.043$ & $+0.006$ & $1.00\times$ & $+0.02$ \\
\quad Zero-shot ESM-2 650M & GB1 / PAB1 & 88.5 / 87.7 & $+0.131 / +0.618$ & $+0.003 / +0.127$ & $+0.025 / +0.118$ & $-0.018 / +0.094$ & $1.01\times / 0.99\times$ & $-0.04 / +0.30$ \\
\quad Zero-shot ESM-2 650M & UBE4B / avGFP / Bgl3 & 42.0 / 90.3 / 58.9 & $+0.469 / -0.016 / +0.366$ & $-0.006 / -0.011 / -0.023$ & $+0.034 / -0.005 / +0.042$ & $-0.013 / -0.010 / -0.023$ & $1.00\times$ (all 3) & $-0.07 / -0.02 / -0.06$ \\\midrule
\textbf{Supervised ESM-2 650M + RF} & GB1 & 88.5 & $+0.997$ & $+0.733$ & $+0.896$ & $+0.402$ & $0.84\times$ & $+103.4$ \\
 & PAB1 & 87.7 & $+0.978$ & $+0.487$ & $+0.713$ & $+0.381$ & $0.86\times$ & $+20.9$ \\
 & avGFP & 90.3 & $+0.981$ & $+0.658$ & $+0.607$ & $+0.571$ & $0.68\times$ & $+46.5$ \\
 & UBE4B (enzyme) & 42.0 & $+0.951$ & $+0.142$ & $+0.584$ & $+0.032$ & $1.04\times$ & $-0.3$ \\
 & Bgl3 (enzyme) & 58.9 & $+0.801$ & $+0.093$ & $+0.281$ & $+0.098$ & $1.02\times$ & $-1.5$ \\\midrule
\textbf{Supervised ESM-2 650M + HistGBDT} & GB1 & 88.5 & $+0.998$ & $+0.731$ & $+0.863$ & $+0.407$ & $0.85\times$ & $+106.0$ \\
 & PAB1 & 87.7 & $+0.981$ & $+0.455$ & $+0.642$ & $+0.337$ & $0.91\times$ & $+16.4$ \\
 & avGFP & 90.3 & $+0.980$ & $+0.643$ & $+0.579$ & $+0.551$ & $0.70\times$ & $+42.9$ \\
 & UBE4B (enzyme) & 42.0 & $+0.958$ & $+0.087$ & $+0.482$ & $-0.010$ & $1.11\times$ & $-5.8$ \\
 & Bgl3 (enzyme) & 58.9 & $+0.825$ & $+0.075$ & $+0.200$ & $+0.077$ & $1.08\times$ & $-5.4$ \\\midrule
\textbf{Supervised ESM-2 650M + MLP} & GB1 & 88.5 & $+0.996$ & $+0.554$ & $+0.691$ & $+0.169$ & $1.48\times$ & $+20.5$ \\
 & PAB1 & 87.7 & $+0.965$ & $+0.252$ & $+0.413$ & $+0.135$ & $1.34\times$ & $-11.8$ \\
 & avGFP & 90.3 & $+0.920$ & $+0.146$ & $+0.304$ & $+0.029$ & $2.97\times$ & $-37.5$ \\
 & UBE4B (enzyme) & 42.0 & $+0.920$ & $+0.070$ & $+0.278$ & $+0.015$ & $1.11\times$ & $-6.6$ \\
 & Bgl3 (enzyme) & 58.9 & $+0.800$ & $+0.093$ & $+0.160$ & $+0.095$ & $1.06\times$ & $-3.8$ \\
 & \textbf{5-protein mean} & 73.5 & $+0.920$ & $+0.223$ & $+0.369$ & $+0.089$ & $1.59\times$ & $-7.8$ \\
\bottomrule\end{tabular}}
\end{minipage}

\bigskip
\noindent\begin{minipage}{\linewidth}
{\sffamily\footnotesize\textbf{Extended Data Table 5 $|$ Empirical measurement noise ceilings across all five experimental domains and high-SNR behavioural audit.} Top block: directly measured experimental repeatability upper bound ($r_{\mathrm{ceil}} = \sqrt{\rho}$) contrasted with within-fold unbiased AI interaction accuracy ($r_{\mathrm{int}}$). Bottom block: directly measured exact-SNR behavioural subset ($F \ge 2.0$, $n = 6$ studies, 100 cells, median split-half $r_{\mathrm{ceil}} = 0.845$; analytical $\sigma_{\mathrm{indiv}} = 0.30$ sensitivity check reported below).}

\vspace{3pt}
\noindent\resizebox{\linewidth}{!}{%
\sffamily\begin{tabular}{@{}lllrrrr@{}}\toprule
Benchmark / subset & Noise-ceiling estimator & Units & Add.\ $r_{\mathrm{ceil}}$ & Int.\ $r_{\mathrm{ceil}}$ & AI $r_{\mathrm{int}}$ & Ceiling gap \\\midrule
Behavioural science (all 17 studies) & Direct respondent split-half ($\bar{\sigma}_{\mathrm{indiv}} = 0.273$, 200 splits) & 258 cells & $0.978$ & $0.642$ & $-0.032$ & $-0.674$ \\
Behavioural science (exact $F \ge 2.0$, 6 studies) & Direct respondent split-half (median across 6 studies) & 100 cells & $0.980$ & $0.845$ & $-0.179$ & $-1.024$ \\
Buchwald--Hartwig LOLO (ChemBERTa; raw / logit) & Split-half across 66 Additive$\times$Base slices (200 splits) & 60 L$\times$H & $0.999$ & $0.982 / 0.991$ & $-0.039 / -0.083$ & $-1.021 / -1.074$ \\
Suzuki--Miyaura LOLO (ECFP4 MLP; raw / logit) & Split-half across 32 Base$\times$Solvent slices (200 splits) & 180 S$\times$L & $0.996$ & $0.980 / 0.980$ & $+0.163 / -0.057$ & $-0.817 / -1.037$ \\
O'Neil oncology pair (ChemBERTa; raw / rank-norm) & Split-half across 39 cancer cell lines (200 splits) & 583 pairs & $0.981$ & $0.963 / 0.973$ & $+0.127 / +0.068$ & $-0.836 / -0.905$ \\
Protein DMS: GB1 (ESM-2 650M ZS) & Exact Poisson read-count propagation (\texttt{inp}/\texttt{sel}) & 3,500 pairs & $>0.999$ & $\ge 0.988$ & $-0.018$ & $-1.006$ \\
Protein DMS: Bgl3 (ESM-2 650M ZS) & Exact Poisson read-count propagation (\texttt{inp}/\texttt{sel}) & 3,500 pairs & $\ge 0.916$ & $\ge 0.661$ & $-0.023$ & $-0.684$ \\
Single-cell Norman 2019 (ref.~19; MLP raw / rank-norm) & Direct cell-level split-half across 111,445 K562 cells & 13,100 entries & $0.996$ & $0.930 / 0.863$ & $+0.151 / +0.337$ & $-0.779 / -0.526$ \\\midrule
\multicolumn{7}{@{}l}{\textbf{\color{natureblue}Analytical sensitivity check (assumed $\sigma_{\mathrm{indiv}} = 0.30$, $F \ge 2.0$, $n = 4$ studies, 76 cells, $r_{\mathrm{ceil}} = 0.863$; exploratory cell-level 95\% CIs):}}\\
Model & $r_{\mathrm{add}}$ & $r_{\mathrm{int}}$ [95\% CI] & Disatt.\ $r_{\mathrm{int}}/r_{\mathrm{ceil}}$ & Raw M/V & True M/V & $\Delta\mathrm{MSE}_{0}$ (\%) \\\midrule
GPT-4 (2024 archive) & $+0.779$ & $-0.026$ [$-0.24,+0.16$] & $-0.030$ & $1.93\times$ & $2.25\times$ & $-25.0$ \\
GPT-6 Astra (2026) & $+0.750$ & $-0.050$ [$-0.33,+0.16$] & $-0.058$ & $1.19\times$ & $1.25\times$ & $-4.3$ \\
Claude Fable 5 (2026) & $+0.788$ & $-0.123$ [$-0.31,+0.03$] & $-0.142$ & $1.53\times$ & $1.71\times$ & $-11.9$ \\
Gemini 4 Argon (2026) & $+0.787$ & $-0.282$ [$-0.56,+0.05$] & $-0.326$ & $1.26\times$ & $1.35\times$ & $-7.1$ \\
Frontier-3 ensemble (2026) & $+0.793$ & $-0.201$ [$-0.39,-0.05$] & $-0.233$ & $1.21\times$ & $1.28\times$ & $-5.5$ \\\midrule
\multicolumn{7}{@{}l}{\textbf{\color{natureblue}Threshold sensitivity of Frontier-3 ensemble across SNR cutoffs ($\sigma_{\mathrm{indiv}} = 0.30$):}}\\
\multicolumn{7}{@{}l}{All 17 ($r_{\mathrm{ceil}} = 0.703$): $r_{\mathrm{int}} = -0.032$ [$-0.15,+0.09$] \;|\; $F \ge 1.0$ (9 studies, $0.836$): $-0.142$ [$-0.31,-0.01$] \;|\; $F \ge 1.5$ (6 studies, $0.859$): $-0.150$ [$-0.33,0.00$] \;|\; $F \ge 2.0$ (4 studies, $0.863$): $-0.201$ [$-0.39,-0.05$].} \\
\bottomrule\end{tabular}}
\end{minipage}

\clearpage
\section*{Part C. Supplementary Information}

\subsection*{Supplementary Note 1. Mathematical framework: orthogonal ANOVA, within-fold estimator, cross-term identity and direction--amplitude ($r$--$k$) phase law}
Let $Y \in \mathbb{R}^{n}$ collect the equal-weight cell means of an experimental table with $n$ cells (or unordered pairwise combinations on a graph with $n$ edges, as in oncology drug pairs and protein double mutants), and let $X_{\mathrm{add}}$ be the main-effects design matrix containing an intercept column $\mathbf{1}$ and indicator columns for every factor level (for undirected drug pairs or double mutants $\{u, v\}$, row $k$ of $X_{\mathrm{add}}$ contains $1$ in the intercept column and $1$ in columns $u$ and $v$). Write $P_{\mathrm{add}} = X_{\mathrm{add}} X_{\mathrm{add}}^+$ for the Moore--Penrose orthogonal projector onto $\mathrm{col}(X_{\mathrm{add}})$ and $P_0 = \frac{1}{n}\mathbf{1}\mathbf{1}^\top$ for the grand-mean projector. Because $\mathbf{1} \in \mathrm{col}(X_{\mathrm{add}})$ on every design (balanced, incomplete or connected undirected pair graph), $P_0$, $P_{\mathrm{add}} - P_0$ and $I - P_{\mathrm{add}}$ are symmetric, idempotent, mutually orthogonal and sum to $I_n$. Hence
\[
Y - \bar{Y} = Y_{\mathrm{add}} + Y_{\mathrm{int}}, \qquad Y_{\mathrm{add}} = (P_{\mathrm{add}} - P_0)Y, \qquad Y_{\mathrm{int}} = (I - P_{\mathrm{add}})Y, \qquad \langle Y_{\mathrm{add}}, Y_{\mathrm{int}} \rangle = 0.
\]
All cells within a study (or edges within a dataset) receive equal weight, matching standard ANOVA cell-means estimation and avoiding confounding sample-size heterogeneity with design geometry. Applying $P_{\mathrm{add}}$ to predictions $\hat{Y}$ yields $\hat{Y}_{\mathrm{add}}$ and $\hat{Y}_{\mathrm{int}}$, and exact Pythagorean error separation holds on both complete and incomplete tables:
\[
\frac{1}{n}\|\hat{Y} - Y\|^2 = (\bar{\hat{Y}} - \bar{Y})^2 + \frac{1}{n}\|\hat{Y}_{\mathrm{add}} - Y_{\mathrm{add}}\|^2 + \frac{1}{n}\|\hat{Y}_{\mathrm{int}} - Y_{\mathrm{int}}\|^2.
\]

\textbf{Zero-interaction theorem and exact direction--amplitude ($r$--$k$) phase law.} Setting predicted interactions to zero replaces $\hat{Y}$ with $\hat{Y}^{(0)} = P_{\mathrm{add}}\hat{Y}$, leaving the mean and additive terms unchanged while setting $\hat{Y}_{\mathrm{int}}^{(0)} = 0$. Therefore,
\[
\mathrm{MSE}(\hat{Y}, Y) - \mathrm{MSE}(\hat{Y}^{(0)}, Y) = \mathrm{MSE}(\hat{Y}_{\mathrm{int}}, Y_{\mathrm{int}}) - \mathrm{Var}(Y_{\mathrm{int}}),
\]
so erasing interactions lowers full-table MSE if and only if $\mathrm{MSE}_{\mathrm{int}}/\mathrm{Var}(Y_{\mathrm{int}}) > 1$. Writing relative predicted interaction amplitude as $k = \|\hat{Y}_{\mathrm{int}}\|/\|Y_{\mathrm{int}}\|$ and Pearson correlation as $r = \langle \hat{Y}_{\mathrm{int}}, Y_{\mathrm{int}}\rangle / (\|\hat{Y}_{\mathrm{int}}\|\|Y_{\mathrm{int}}\|)$ yields the exact orthogonal identity
\[
\frac{\mathrm{MSE}(\hat{Y}_{\mathrm{int}}, Y_{\mathrm{int}})}{\mathrm{Var}(Y_{\mathrm{int}})} = 1 + k^2 - 2rk.
\]
Consequently, predicted interactions improve accuracy if and only if $k < 2r$ (Supplementary Fig.~S1). Even positive directional accuracy ($r > 0$) degrades overall MSE whenever predicted interaction amplitude exceeds $2r$---unifying why rank-normal transforms inflate error across all 10 commercial LLMs despite unchanged direction ($r \approx 0.33$, $k = 1.37 > 2r$), why human forecasters beat LLMs on direction ($r = +0.10$) yet still exhibit $\mathrm{M/V} = 2.09\times$, and why ungrounded test-time reasoning inflates interaction error ratios. For scale-invariant verification, globally rescaled predictions $\tilde{Y} = \bar{Y} + \hat{\beta}(\hat{Y} - \bar{\hat{Y}})$ (OLS slope on the full table) still improve upon zeroing (e.g.\ $-18.7\%$ on GPT-4 across the 17 behavioural studies).

\begin{figure}[!htbp]
  \centering
  \includegraphics[width=0.80\linewidth]{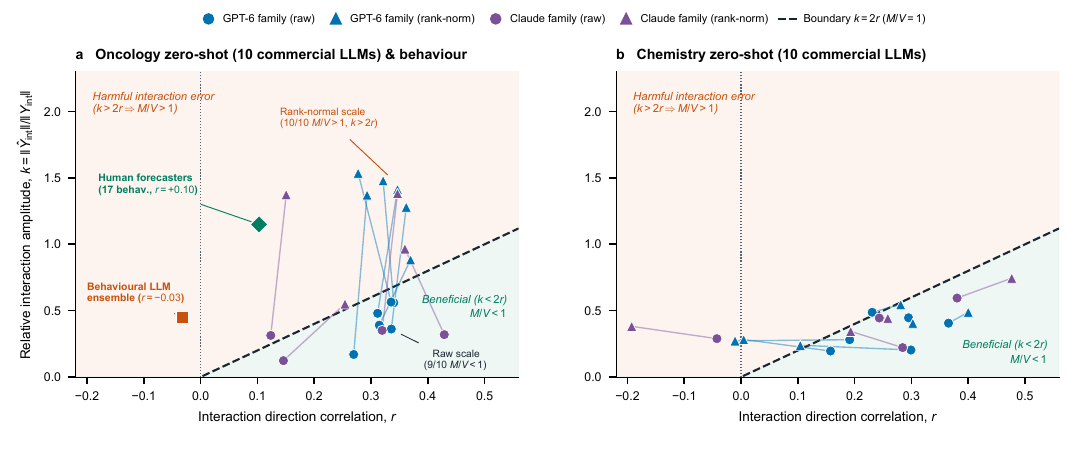}
  \caption*{\textbf{Supplementary Fig.~S1 $|$ Exact direction--amplitude ($r$--$k$) phase diagram of interaction error ($\mathrm{M/V} = 1 + k^2 - 2rk$).} Predicted interactions reduce error only below the dashed phase boundary $k = 2r$ (green region). Thin segments link each of the ten 2026 commercial frontier LLMs between raw (circles) and rank-normal (triangles) zero-shot scales in oncology (\textbf{a}, overlaid with behavioural human forecasters and the 2026 behavioural LLM ensemble) and chemistry (\textbf{b}).}
\end{figure}

\textbf{Worked numerical derivation for Fig.~1a.} Consider the $2 \times 2$ design in Fig.~1a across Conditions $\{A, B\}$ and Contexts $\{1, 2\}$ (grand mean $\bar{Y} = 40$, Condition main effect $\pm 20$, Context main effect $\pm 10$):

\vspace{2pt}
\noindent\resizebox{\linewidth}{!}{%
\sffamily\begin{tabular}{@{}lrrrrrrr@{}}\toprule
Surface & $(A,1)$ & $(B,1)$ & $(A,2)$ & $(B,2)$ & $\Delta_{B-A}$ (Ctx 1 / 2) & Interaction $Y_{\mathrm{int}}$ & Full-table MSE \\\midrule
Observed $Y$ & $15$ & $45$ & $25$ & $75$ & $+30$ / $+50$ & $(+5, -5, -5, +5)$ & --- \\
AI prediction $\hat{Y}$ & $5$ & $55$ & $35$ & $65$ & $+50$ / $+30$ & $(-5, +5, +5, -5)$ & $100.0$ (cell $|\mathrm{err}| = 10$) \\
Zero-interaction $\hat{Y}^{(0)} = P_{\mathrm{add}}\hat{Y}$ & $10$ & $50$ & $30$ & $70$ & $+40$ / $+40$ & $(0, 0, 0, 0)$ & $25.0$ (cell $|\mathrm{err}| = 5$; $-75\%$) \\
\bottomrule\end{tabular}}

\vspace{3pt}
Here the model recovers the grand mean ($40$) and both main effects ($\pm 20$, $\pm 10$) with zero additive error, but flips the sign of the orthogonal interaction ($\hat{Y}_{\mathrm{int}} = -Y_{\mathrm{int}}$, $\mathrm{MSE}_{\mathrm{int}}/\mathrm{Var}(Y_{\mathrm{int}}) = 100/25 = 4.0\times$). Setting $\hat{Y}_{\mathrm{int}} \to 0$ halves the absolute error in every cell ($10 \to 5$) and cuts full-table MSE by $75\%$.

\textbf{Cross-validation and anchor-stitching bias, unbiased within-fold functional ANOVA and exact out-of-fold cross-term identity.} Suppose a purely additive predictor $f^{(-k)}(i, j) = \hat{r}_i^{(-k)} + \hat{c}_j^{(-k)}$ is fit in leave-one-row-out CV across $L$ rows (such as $L = 4$ ligands in Buchwald--Hartwig or $L = 12$ in Suzuki--Miyaura). Because fold $k$ estimates column $j$'s mean using only the other $L-1$ rows, $\hat{c}_j^{(-k)} = \frac{1}{L-1}\sum_{i \neq k} Y_{ij} = \bar{Y}_{\cdot j} - \frac{1}{L-1}(Y_{kj} - \bar{Y}_{\cdot j})$. Stitching $\hat{Y}^{\mathrm{OOF}}_{kj} = f^{(-k)}(k,j)$ across folds before applying $(I - P_{\mathrm{add}})$ therefore yields $[(I - P_{\mathrm{add}})\hat{Y}^{\mathrm{OOF}}]_{kj} = -\frac{1}{L-1}Y_{\mathrm{int}, kj}$ identically, forcing even a strictly additive baseline to show $r_{\mathrm{int}} \approx -1$ and $\mathrm{MSE}_{\mathrm{int}}/\mathrm{Var}(Y_{\mathrm{int}}) = (1 + \frac{1}{L-1})^2$ ($1.78\times$ for $L=4$, $1.19\times$ for $L=12$), with an identical artefact when stitching out-of-fold anchored LLM prompts (Supplementary Note~4). Evaluating the frozen fold predictor $f^{(-k)}$ across the full grid inside fold $k$ and taking $\hat{Y}^{(0)}_{kj} = [P_{\mathrm{add}}f^{(-k)}]_{kj}$ and $\hat{Y}_{\mathrm{int}, kj} = [(I - P_{\mathrm{add}})f^{(-k)}]_{kj}$ eliminates this drift completely: every additive null model yields $(I - P_{\mathrm{add}})f^{(-k)} \equiv 0$, $\mathrm{MSE}_{\mathrm{int}}/\mathrm{Var} = 1.000$ and $\Delta\mathrm{MSE}_0 = 0.0\%$ (Supplementary Data~1A).

While exact Pythagorean separation ($\Delta\mathrm{MSE}_0 < 0 \iff \mathrm{MSE}_{\mathrm{int}}/\mathrm{Var} > 1$) holds on any single complete table, stitching fold-specific components $\hat{Y}_{\mathrm{add}}^{\mathrm{WF}}$ and $\hat{Y}_{\mathrm{int}}^{\mathrm{WF}}$ across cross-validation folds means $\hat{Y}_{\mathrm{int}}^{\mathrm{WF}}$ need not have zero mean on the stitched test set and $\langle \hat{Y}_{\mathrm{add}}^{\mathrm{WF}} - P_{\mathrm{add}}Y,\, \hat{Y}_{\mathrm{int}}^{\mathrm{WF}} \rangle$ is no longer strictly zero. Expanding $(\hat{Y}^{\mathrm{WF}} - Y)^2 - (\hat{Y}_{\mathrm{add}}^{\mathrm{WF}} - Y)^2$ directly yields the exact uncentred inner-product identity:
\[
\mathrm{MSE}(\hat{Y}^{\mathrm{WF}}, Y) - \mathrm{MSE}(\hat{Y}_{\mathrm{add}}^{\mathrm{WF}}, Y) = \Big[\mathrm{MSE}(\hat{Y}_{\mathrm{int}}^{\mathrm{WF}}, Y_{\mathrm{int}}) - \mathrm{Var}(Y_{\mathrm{int}})\Big] + \frac{2}{n}\Big\langle \hat{Y}_{\mathrm{add}}^{\mathrm{WF}} - P_{\mathrm{add}}Y,\; \hat{Y}_{\mathrm{int}}^{\mathrm{WF}}\Big\rangle.
\]
Writing a centred sample covariance instead omits the nonzero mean-product term $2\,\overline{(\hat{Y}_{\mathrm{add}}^{\mathrm{WF}} - P_{\mathrm{add}}Y)}\,\overline{\hat{Y}_{\mathrm{int}}^{\mathrm{WF}}}$ whenever stitched fold residuals have nonzero mean. Verified to machine precision ($\le 5.1\times 10^{-16}$) across all 48 domain--split--scale--model combinations (Supplementary Note~8), this identity explains why a model with $\mathrm{MSE}_{\mathrm{int}}/\mathrm{Var}$ slightly below $1.0$ can still improve full-table MSE upon zeroing whenever its out-of-fold additive error aligns positively with its out-of-fold interaction term (e.g.\ avGFP HistGBDT $0.91\times$, pure $+6.5\%$ $+$ cross $-7.8\% = -1.3\%$ / $-1.7\%$; Bgl3 HistGBDT $0.94\times$, pure $+3.9\%$ $+$ cross $-7.5\% = -3.6\%$; Norman HistGBDT rank-normal $0.99\times$, $\Delta\mathrm{MSE}_0 = -12.1\%$). Across chemistry LOLO, O'Neil oncology and protein MLPs, both the pure excess term ($\mathrm{M/V} > 1$) and the cross-term act in the same direction (e.g.\ O'Neil ChemBERTa rank-normal: $-42.0\% = -36.7\%$ pure $+$ $-5.4\%$ cross; Suzuki ECFP4 MLP logit: $-17.9\% = -15.7\%$ pure $+$ $-2.2\%$ cross; avGFP MLP rank-normal: $-17.9\% = -7.7\%$ pure $+$ $-10.2\%$ cross). We therefore keep the complete-table theorem distinct from the empirical out-of-fold zeroing gain.

\textbf{Tukey one-degree-of-freedom projection.} On the 60-cell ligand $\times$ aryl halide chemistry table ($4 \times 15$) with observed row effects $r_i = \bar{M}_{i\cdot} - \bar{M}$ and column effects $c_j = \bar{M}_{\cdot j} - \bar{M}$, the orthogonalised Tukey basis is $T = (I - P_{\mathrm{add}})(r c^\top) \in \mathbb{R}^{60}$. Analogously, on each protein double-mutant graph with observed single-mutant main effects $e_u$ obtained from $P_{\mathrm{add}}Y$, the symmetric pairwise Tukey basis is $T_{uv} = (I - P_{\mathrm{add}})(e_u e_v)$. Projecting both $Y_{\mathrm{int}}$ and $\hat{Y}_{\mathrm{int}}$ onto $T$ yields the non-Tukey residual $Y_{\mathrm{int}}^{\mathrm{gen}} = Y_{\mathrm{int}} - \frac{\langle T, Y_{\mathrm{int}}\rangle}{\|T\|^2}T$ and $\hat{Y}_{\mathrm{int}}^{\mathrm{gen}} = \hat{Y}_{\mathrm{int}} - \frac{\langle T, \hat{Y}_{\mathrm{int}}\rangle}{\|T\|^2}T$, using the observed main-effect product basis so both surfaces lie in the same orthogonal complement.

\subsection*{Supplementary Note 2. Behavioural factorial archive, directly measured noise ceilings, human forecasters and open-weight reasoning protocols}
\textbf{Construction of the 17-study factorial archive and star-graph bridging.} Starting from the 70-study Ashokkumar et al.\ archive (\texttt{archive\_targets\_and\_twins.csv} and 2026 frontier release \texttt{one\_shot\_forecasts.csv}), every study provides pairwise treatment contrasts $\Delta_{b - a} = \mu_b - \mu_a$ on outcomes normalised to $[0,1]$. Twelve studies are complete crossed factorial grids (\texttt{complete\_12} in Extended Data Table~2). Inspecting every remaining multi-arm study for complete crossed sub-designs whose arm labels form a Cartesian product of at least two factors with $\ge 2$ levels each recovered five embedded factorials (\texttt{embedded\_5}), yielding 17 studies and $\sum_{s} (\text{arms}_s \times \text{outcomes}_s) = 258$ cell--outcome units:
\begin{enumerate}[leftmargin=1.6em,itemsep=1pt,topsep=2pt]
  \item \textbf{Harbridge-Yong1032} ($2 \times 2 = 4$ arms, 3 outcomes: Article\_Fairness, Article\_Support, Confidence\_congress): Coalition $\{$Bipartisan, Minority$\} \times$ Policy $\{$GasTax, GreenEnergy$\}$.
  \item \textbf{Iles1294} ($2 \times 4 = 8$ arms, 3 outcomes: Confusing, Frustrated, collaborative): Stimulus set $\{$SetA, SetB$\} \times$ Conflict framing $\{$conflict\_in\_evidence, conflict\_between\_sources, conflict\_within\_source, no\_conflict$\}$.
  \item \textbf{McCabeS19} ($2 \times 2 = 4$ arms, 2 outcomes: Attribution, Contact): Actor $\{$INSURANCE, PROVIDER$\} \times$ Cue $\{$NO\_CUE, GOV\_CUE$\}$.
  \item \textbf{McGinty730} ($2 \times 3 = 6$ arms, 3 outcomes: social\_stigma, treatment\_support, willingness\_to\_pay\_mentalhealthservices): Intervention frame $\{$Indiv, Policy$\} \times$ Narrative subject $\{$None, Family, Stranger$\}$.
  \item \textbf{ShannonS2} ($2 \times 2 = 4$ arms, 1 outcome: tax credit effective): Label $\{$Illegal, Immigrant$\} \times$ Savings detail $\{$WithSavings, NoSavings$\}$.
\end{enumerate}
In four embedded studies (Harbridge-Yong1032, McCabeS19, McGinty730, ShannonS2), the source archive reports pairwise contrasts relative to an external control arm outside the embedded subset. We therefore solve the linear least-squares incidence system $\mu_b - \mu_a = \Delta_{b - a}$ ($\sum_c \mu_c = 0$) over all arms in each study--outcome star graph first, verify full column rank, and then slice and re-centre the factorial subset identically for human observations and every forecaster (script \texttt{06\_export\_bootstrap\_17.py}).

\textbf{Directly measured respondent-level noise ceilings (script \texttt{19b\_ashokkumar\_human\_and\_exact\_noise.py}; Code Ocean capsule 9843791).} Using the official CC0 respondent-level archive (\texttt{rct\_responses.RDS}) covering all 17 factorial studies (100\% matched across 258 cells), we directly measured per-cell participant dispersion ($\bar{\sigma}_{\mathrm{indiv}} = 0.273$, median $0.279$, range $0.167\text{--}0.368$) and 200 random participant split-halves per study--outcome. Pooled split-half repeatability reaches $r_{\mathrm{ceil}} = 0.978$ for additive effects and $0.642$ for interactions ($0.623$ by exact per-cell variance propagation), with six studies attaining exact $F = \mathrm{Var}(Y_{\mathrm{int}})/v_{\mathrm{noise}} \ge 2.0$ (median split-half $r_{\mathrm{ceil}} = 0.845$, $n = 100$ cells) and nine attaining $F \ge 1.5$ ($n = 132$ cells). Analytical variance propagation across assumed $\sigma_{\mathrm{indiv}} \in \{0.25, 0.30, 0.35\}$ using published TESS sample sizes ($N_{\mathrm{subj}} = 766\text{--}2{,}848$) gives closely matching pooled ceilings ($r_{\mathrm{ceil}} = 0.806, 0.703, 0.558$; Extended Data Table~5), and because sampling noise $e_{\mathrm{int}}$ is independent of model predictions, disattenuated true-target error ratios $\mathrm{MSE}_{\mathrm{true}}/\mathrm{Var}_{\mathrm{true}} = 1 + (\mathrm{MSE}_{\mathrm{obs}} - \mathrm{Var}_{\mathrm{obs}})/\mathrm{Var}_{\mathrm{true}}$ are strictly worse than raw ratios whenever $\mathrm{MSE}_{\mathrm{obs}} > \mathrm{Var}_{\mathrm{obs}}$.

\medskip
\noindent\begin{minipage}{\linewidth}
{\sffamily\footnotesize\textbf{Supplementary Table 2A $|$ Directly measured respondent SDs, exact interaction SNR, participant split-half ceilings and publication status across all 17 behavioural studies (\path{results/within_fold_clean/behavioural_exact_empirical_noise_17.csv}).}}

\vspace{3pt}
\noindent\resizebox{\linewidth}{!}{%
\sffamily\begin{tabular}{@{}lrrrrrrl@{}}\toprule
Study & Cells & Measured $\sigma_{\mathrm{indiv}}$ & Exact SNR $F$ & Exact-var $r_{\mathrm{ceil}}$ & Split-half $r_{\mathrm{ceil}}$ & Pub. by 2021 & Status \\\midrule
FaheyS78 & 4 & $0.309$ & $6.30$ & $0.917$ & $1.000$ & No & Post-2021 \\
Kennedy1017 & 12 & $0.194$ & $3.62$ & $0.851$ & $0.898$ & Yes & Pre-2021 \\
Stoker1063 & 24 & $0.284$ & $2.26$ & $0.746$ & $0.771$ & No & Post-2021 \\
bolsenM6 & 12 & $0.338$ & $2.07$ & $0.719$ & $0.848$ & No & Post-2021 \\
Mezzapelle1439 & 12 & $0.226$ & $2.02$ & $0.711$ & $0.842$ & No & Post-2021 \\
Braman751 & 36 & $0.368$ & $2.01$ & $0.709$ & $0.739$ & Yes & Pre-2021 \\
SchaadS62 & 8 & $0.294$ & $1.68$ & $0.636$ & $0.777$ & No & Never published \\
Blair1131 & 12 & $0.251$ & $1.66$ & $0.632$ & $0.662$ & Yes & Pre-2021 \\
Harbridge-Yong1032 & 12 & $0.260$ & $1.60$ & $0.612$ & $0.739$ & Yes & Pre-2021 \\
MunschS68 & 12 & $0.167$ & $1.43$ & $0.547$ & $0.606$ & No & Post-2021 \\
Melin1066 & 12 & $0.227$ & $1.30$ & $0.477$ & $0.609$ & No & Post-2021 \\
Cohen1099 & 36 & $0.279$ & $0.65$ & $0.000$ & $0.000$ & No & Never published \\
ShannonS2 & 4 & $0.295$ & $0.55$ & $0.000$ & $1.000$ & Yes & Pre-2021 \\
CalarcoS38 & 12 & $0.249$ & $0.44$ & $0.000$ & $0.000$ & No & Never published \\
McGinty730 & 18 & $0.329$ & $0.40$ & $0.000$ & $0.000$ & Yes & Pre-2021 \\
Iles1294 & 24 & $0.258$ & $0.35$ & $0.000$ & $0.000$ & No & Post-2021 \\
McCabeS19 & 8 & $0.316$ & $0.18$ & $0.000$ & $0.000$ & No & Post-2021 \\\midrule
\textbf{Pooled 17 studies} & \textbf{258} & \textbf{0.273} & --- & \textbf{0.623} & \textbf{0.642} & 6 Pre / 11 Post & 3 Never published \\
\bottomrule\end{tabular}}
\end{minipage}

\medskip
\textbf{Human forecasters (8,063 forecasts from 1,046 unique participants in Archive 1 plus Archive 2 PhD experts) and pre/post-2021 temporal split (\path{behavioural_exact_stratified_summary.csv} and \path{megastudies_expert_vs_gpt4.csv}).} Extracting the 17 factorial studies from \texttt{forecasting\_responses.RDS} yields 8,063 forecasts across 1,046 unique participants (from 18,317 total archive records). Without any post-hoc outcome sign flipping, pooled human forecasters attain $r_{\mathrm{add}} = +0.876$, $r_{\mathrm{int}} = +0.103$ and $\mathrm{M/V} = 2.085$ ($\Delta\mathrm{MSE}_0 = -15.2\%$), outperforming the 2026 Frontier-3 LLM Ensemble on interaction direction ($+0.103$ vs $-0.032$) and sign accuracy ($57.8\%$ vs $44.6\%$, $+13.2$ pp, 10,000$\times$ study-paired bootstrap 95\% CI $[4.0, 22.8]$). Splitting human forecasters randomly into two independent halves yields an inter-group interaction correlation of only $+0.086$ (and human-to-LLM correlation $+0.11\text{--}+0.18$), fivefold lower than rival commercial LLMs ($+0.41\text{--}+0.51$). In Archive 2 megastudies (\texttt{megastudies.RDS}), GPT-4 fails on the crossed 21-issue $\times$ 2-stance Broockman factorial ($r_{\mathrm{int}} = +0.013$, $\mathrm{M/V} = 2.32\times$, $\Delta\mathrm{MSE}_0 = -16.3\%$ vs PhD experts $1.07\times$, $-2.2\%$), while PhD experts double GPT-4's interaction correlation on SDC 25-intervention $\times$ 2-outcome specificity ($+0.549$, $0.74\times$ vs $+0.270$, $0.99\times$). Stratifying the 17 studies by publication status confirms that prior training exposure does not explain interaction failure: on the 11 post-2021 or never-published studies, interaction error ratios rise to $1.86\text{--}7.37\times$ across every commercial LLM:

\medskip
\noindent\begin{minipage}{\linewidth}
{\sffamily\footnotesize\textbf{Supplementary Table 2B $|$ Exact-SNR and pre/post-2021 temporal stratification of commercial LLMs versus pooled human forecasters across the 17 behavioural studies (2,000$\times$ study-cluster 95\% CIs).}}

\vspace{3pt}
\noindent\resizebox{\linewidth}{!}{%
\sffamily\begin{tabular}{@{}llrrrrr@{}}\toprule
Stratum (studies / cells) & Forecaster & $r_{\mathrm{add}}$ & $r_{\mathrm{int}}$ [95\% CI] & M/V & $\Delta\mathrm{MSE}_0$ (\%) [95\% CI] & Sign acc. (\%) \\\midrule
Exact SNR $F \ge 2.0$ (6 / 100) & GPT-4 / GPT-6 Astra & $+0.770 / +0.551$ & $-0.017 / -0.040$ & $1.92 / 1.20\times$ & $-24.3 / -4.3$ & $53.0 / 46.0$ \\
Exact SNR $F \ge 2.0$ (6 / 100) & Claude Fable 5 / Gemini 4 & $+0.607 / +0.548$ & $-0.120\;[-0.63,-0.10] / -0.235$ & $1.52 / 1.26\times$ & $-11.7 / -6.6$ & $37.0 / 50.0$ \\
Exact SNR $F \ge 2.0$ (6 / 100) & Frontier-3 Ensemble & $+0.588$ & $-0.179\;[-0.56,+0.01]$ & $1.21\times$ & $-5.3\;[-12.6,-2.8]$ & $40.0$ \\
Exact SNR $F \ge 2.0$ (6 / 100) & \textbf{Human Forecasters (Pooled)} & $\mathbf{+0.761}$ & $\mathbf{+0.119}\;[-0.55,+0.44]$ & $1.35\times$ & $-10.0\;[-13.3,-6.6]$ & $\mathbf{55.0}$ \\\midrule
Published by 2021 (6 / 94) & GPT-4 / GPT-6 Astra & $+0.794 / +0.661$ & $+0.157 / +0.123$ & $1.05 / 1.02\times$ & $-1.5 / -0.7$ & $37.2 / 50.0$ \\
Published by 2021 (6 / 94) & Frontier-3 Ensemble / Humans & $+0.705 / +0.845$ & $-0.089 / +0.180$ & $1.08 / 1.29\times$ & $-3.6 / -12.8$ & $48.9 / 63.8$ \\\midrule
\textbf{Post-2021 / Never Pub.} (11 / 164) & GPT-4 & $+0.906$ & $-0.136\;[-0.41,+0.30]$ & $\mathbf{7.37\times}$ & $\mathbf{-22.5}\;[-49.1,-1.4]$ & $59.1$ \\
\textbf{Post-2021 / Never Pub.} (11 / 164) & GPT-6 Astra / Claude Fable 5 & $+0.882 / +0.896$ & $-0.105 / +0.095$ & $\mathbf{2.23 / 3.26\times}$ & $\mathbf{-6.5 / -11.4}$ & $45.7 / 49.4$ \\
\textbf{Post-2021 / Never Pub.} (11 / 164) & Gemini 4 / Frontier-3 Ensemble & $+0.896 / +0.896$ & $-0.026 / +0.008$ & $\mathbf{1.86 / 1.87\times}$ & $\mathbf{-5.2 / -5.1}$ & $45.1 / 42.1$ \\
\bottomrule\end{tabular}}
\end{minipage}

\medskip
\textbf{Open-weight LLM prompts, decoding settings, parsing rules and 32B reasoning toggle.} Open-weight evaluations covered 243 verbatim pairwise scenario prompts across all 17 studies. Models from 0.5B to 8B (Qwen2.5-0.5B-Instruct, DeepSeek-R1-Distill-Qwen-1.5B, Qwen3-4B, Qwen2.5-7B-Instruct, Llama-3.1-8B-Instruct) were served via vLLM in native BF16 with greedy decoding (\texttt{temperature = 0.0}); DeepSeek-R1-Distill-Qwen-32B was evaluated in 4-bit NF4 via HuggingFace Transformers (\texttt{do\_sample = False}). Two system prompts were tested:
\begin{enumerate}[leftmargin=1.6em,itemsep=2pt,topsep=2pt]
  \item \textbf{Effect-only prompt} (baseline control): ``You are an expert quantitative social scientist. Given a randomized survey experiment with Condition A and Condition B, predict the exact signed average treatment effect (Condition B minus Condition A) on the normalized 0 to 1 outcome scale (typically between -0.50 and +0.50). Return ONLY a JSON object of the form \{"effect": <signed decimal>\}, e.g. \{"effect": -0.07\}.''
  \item \textbf{Two-means prompt} (primary protocol and controlled reasoning toggles): ``You are an expert quantitative social scientist predicting the results of randomized survey experiments. For the two survey conditions below, first estimate the average participant response in Condition A (mean\_a, 0 to 1), then estimate the average response in Condition B (mean\_b, 0 to 1), honoring any reverse-coding instruction, and finally compute effect = mean\_b - mean\_a. Respond ONLY with valid JSON: \{"mean\_a": 0.50, "mean\_b": 0.42, "effect": -0.08\}.''
\end{enumerate}
Direct runs used \texttt{max\_tokens = 128} (with \texttt{enable\_thinking = False} for Qwen3-4B and prefilled empty \texttt{<think>\textbackslash n\textbackslash n</think>} for DeepSeek-R1). Reasoning runs enabled explicit \texttt{<think>} chains (\texttt{max\_tokens = 1024} for DeepSeek-R1-1.5B and Qwen3-4B; \texttt{max\_tokens = 2048} plus deterministic forced-\texttt{</think>} JSON continuation for DeepSeek-R1-32B via \texttt{19a\_complete\_32b\_all17.py}) or step-by-step chain-of-thought instructions (\texttt{max\_tokens = 1024} for Qwen2.5-7B and Llama-3.1-8B). Outputs were parsed deterministically by stripping any \texttt{<think>...</think>} block and extracting finite \texttt{mean\_a}, \texttt{mean\_b} in $[0,1]$ (or clamped \texttt{effect}), omitting any incomplete study--outcome without imputation. Direct prompts covered 17/17 studies across all models; Qwen2.5-7B CoT ON covered 17/17 (258 cells); Qwen3-4B reasoning ON parsed 15/17 (202 cells); DeepSeek-R1-32B reasoning ON parsed 15/17 strictly paired studies (210 cells, 237/243 scenarios; $\mathrm{M/V}$ rising from $5.50\times$ $[3.34, 10.77]$ to $20.10\times$ $[8.87, 41.66]$, $\Delta\mathrm{MSE}_0$ deepening from $-6.6\%$ to $-16.5\%$, zeroing improving 15/15 studies); DeepSeek-R1-1.5B parsed 12/17 (98 cells); and Llama-3.1-8B CoT ON parsed 5/17 (24 cells; Extended Data Table~3).

\subsection*{Supplementary Note 3. Molecular, protein and single-cell benchmarks: domain architectures, three-control audit and similarity geometry}
\textbf{Synthetic chemistry (Buchwald--Hartwig and Suzuki--Miyaura; 9,715 reactions).} All 3,955 Buchwald--Hartwig reactions ($4$ ligands $\times$ $15$ aryl halides $\times$ $22$ additives $\times$ $3$ bases) and all 5,760 Suzuki--Miyaura reactions ($15$ quinoline--indazole substrate pairs $\times$ $12$ ligands $\times$ $8$ bases $\times$ $4$ solvents, 38/38 canonical SMILES matched) were evaluated across six representations:
\begin{itemize}[leftmargin=1.4em,itemsep=1pt,topsep=2pt]
  \item \textbf{Official 120-dim DFT descriptors} (\texttt{05c\_chemistry\_dft\_rigor.py}): 64 ligand, 27 aryl halide, 19 additive and 10 base DFT features from Ahneman et al., $z$-scored within each training fold.
  \item \textbf{Standard 2,048-bit RDKit ECFP4 fingerprints} (\texttt{05d\_rdkit\_ecfp4\_rigor.py}): Morgan circular fingerprints (\texttt{radius = 2}, \texttt{nBits = 2048}) compressed via training-fold per-factor PCA.
  \item \textbf{SMILES substructure fingerprints} (\texttt{05\_real\_molecular\_rigor.py}) and \textbf{categorical one-hot controls} (\texttt{05b\_onehot\_controls.py}).
  \item \textbf{ChemBERTa-77M-MTR} (\texttt{09b\_gpu\_chemberta\_and\_gnn.py}): pretrained 384-dim molecular transformer embeddings mean-pooled over canonical SMILES across all 159 unique molecules (44 BH, 38 Suzuki, 37 O'Neil), fed into a 2-block residual MLP head (width 256, LayerNorm, GELU, dropout 0.15, AdamW $\mathrm{lr}=1.5\times 10^{-3}$, cosine schedule, 120 epochs in chemistry; symmetric DeepSynergy interaction block plus 24-dim RNA PCA and monotherapy terms, 60 epochs in oncology).
  \item \textbf{End-to-end 3-layer PyTorch Edge-GIN/MPNN}: RDKit molecular graphs (27-dim atom features, 6-dim bond features) processed by three bond-conditioned GIN layers (width 64, sum+mean readout) coupled to a 2-layer interaction head.
\end{itemize}
Tabular hyperparameters: Random Forest (\texttt{n\_estimators = 200}, \texttt{min\_samples\_leaf = 2}), HistGBDT (\texttt{max\_iter = 300}, \texttt{max\_depth = 6}, \texttt{learning\_rate = 0.05}) and MLP (\texttt{hidden\_layer\_sizes = (128, 64)}, \texttt{alpha = 1e-3}, \texttt{early\_stopping = True}, \texttt{max\_iter = 300}). Quantitative ECFP4 Tanimoto similarity explains why within-scaffold pair holdout succeeds on Suzuki--Miyaura yet cross-family holdout fails on Buchwald--Hartwig (\texttt{09c\_suzuki\_scaffold\_diagnostic.py}): Suzuki--Miyaura's 15 substrate pairs share one quinoline--indazole scaffold (mean Tanimoto $0.642$, median $0.618$), whereas Buchwald--Hartwig's 15 aryl halides span diverse heterocycles (mean $0.213$, median $0.143$) and Suzuki--Miyaura's 11 non-blank ligands are structurally diverse (mean $0.143$, median $0.121$). Holding out an entire electrophile group on Suzuki--Miyaura drops ChemBERTa-77M RBF kernel-ridge non-Tukey interaction predictions to $r_{\mathrm{gen}} = -0.188$ ($\mathrm{MSE}_{\mathrm{gen}}/\mathrm{Var} = 1.78\times$, $\Delta\mathrm{MSE}_0 = -5.3\%$).

\textbf{Oncology pharmacology (O'Neil screen; 22,737 assays).} Matching 37/38 drugs to SMILES and 2,048-bit RDKit ECFP4 fingerprints and 37/39 cell lines to CCLE/GDSC transcriptomes yields 20,757 assays across 561 unique drug pairs (583 in full categorical controls). Symmetric pair features $[e_A + e_B, |e_A - e_B|, e_A \odot e_B]$ concatenated with 24-dim cell-line RNA PCA and three monotherapy sensitivity terms ($r_A + r_B$, $|r_A - r_B|$, $r_A r_B/100$) were evaluated under pre-defined drug-pair folds (\texttt{syn\_fold}), averaging predicted and observed Loewe scores per drug pair across cell lines before undirected pair-graph orthogonal ANOVA.

\textbf{Protein double-mutant epistasis (5 DMS landscapes; 17,500 double mutants).} From Gelman et al.\ (GB1, PAB1, UBE4B, avGFP, Bgl3), we sampled 3,500 connected double mutants per protein stratified across positions so both constituent single mutants were observed and every single mutation occurred in $\ge 3$ pairs. Zero-shot ESM-2 scaling (\texttt{07\_protein\_epistasis\_esm2.py}; 8M, 35M, 150M, 650M) used symmetric masked-conditional pseudo-log-likelihood:
\[
S_{\mathrm{cond}}(m_1, m_2) = \tfrac{1}{2}\Big[\ell(m_1 \mid \text{WT}) + \ell(m_2 \mid \text{WT}_{m_1}, \text{mask}_j) + \ell(m_2 \mid \text{WT}) + \ell(m_1 \mid \text{WT}_{m_2}, \text{mask}_i)\Big],
\]
eliminating target-site self-leakage, followed by 5-fold out-of-fold OLS calibration. Supervised unseen-pair controls used final-layer ESM-2 650M site-specific and sequence-mean delta embeddings (24-dim PCA) combined symmetrically with single-mutant fitness and sequence separation $|i - j|$.

\textbf{Single-cell double-gene CRISPRa replication (Norman et al.\ 2019; \texttt{12b\_norman2019\_within\_fold.py}).} Connecting directly to Ahlmann-Eltze et al.\ (ref.~19), we analysed \texttt{NormanWeissman2019\_filtered.h5ad} (111,445 K562 cells across 105 single-gene and 131 connected double-gene perturbations with $\ge 20$ cells; top 100 readout genes by across-perturbation variance). Single-gene 24-dim PCA embeddings (fit solely on single-gene shifts across the top 1,000 genes) plus single-gene shift sums and absolute differences fed per-gene HistGBDT (100 iterations, max depth 4, lr 0.05) and multi-output MLP (hidden layers 128 and 64, max 300 iterations, early stopping) under 5-fold unseen-double holdout, benchmarked against the single-gene sum null control on raw $\log(1+\mathrm{CP10K})$ and Blom rank-normal scales (cell-level split-half $r_{\mathrm{ceil}} = 0.930$ raw, $0.863$ rank-normal).

\textbf{Unbiased within-fold three-control protocol and reconciliation of raw archival CSVs.} Every natural-science benchmark was evaluated across raw and Blom rank-normal scales (plus free-energy logit $z = \log\frac{y_{\mathrm{clip}}}{1-y_{\mathrm{clip}}}$ in chemistry) under three matched controls: replicate noise ceiling $r_{\mathrm{ceil}}$, strictly additive null baseline and within-fold functional ANOVA (Supplementary Note~1). Two early archival CSV files preserved in \path{results/} for transparency reflect pre-decomposition controls (\path{results/README_RESULTS.md}): (i) \path{results/chemistry/chemistry_anova_summary.csv} reports random 5-fold CV seen-pair memorisation ($r_{\mathrm{int}} = +0.69\text{--}0.90$, $\Delta\mathrm{MSE}_0 = +88.1\%$ to $+429.6\%$); on unseen pairs and non-Tukey residuals (\path{onehot_controls_summary.csv}), one-hot models yield $1.09\text{--}2.25\times$; (ii) \path{results/pharmacology/pharmacology_synergy_summary.csv} reports un-decomposed total Loewe ($62.4\%$ additive); once decomposed into pure pairwise interaction (\path{onehot_controls_summary.csv}), one-hot models yield $1.12\text{--}1.39\times$ ($\Delta\mathrm{MSE}_0 = -9.8\%$ to $-26.9\%$).

\medskip
\noindent\begin{minipage}{\linewidth}
{\sffamily\footnotesize\textbf{Supplementary Data 1A $|$ Complete unbiased within-fold three-control matrix across all raw, logit and rank-normal scales (\path{results/within_fold_clean/three_controls_summary.csv} and \path{norman2019_locked_summary.csv}).}}

\vspace{3pt}
\noindent\resizebox{\linewidth}{!}{%
\sffamily\begin{tabular}{@{}lllrrrrrrr@{}}\toprule
Domain \& split & Scale & Model & $r_{\mathrm{ceil}}$ & $r_{\mathrm{ov}}$ & $r_{\mathrm{add}}$ & $r_{\mathrm{int}}$ & $r_{\mathrm{int}}/r_{\mathrm{ceil}}$ & M/V & $\Delta\mathrm{MSE}_{0}$ (\%)\\\midrule
BH Chemistry (pair holdout) & raw & Additive Null / GBDT / MLP / ChemBERTa & $0.994$ & $+0.901 / 0.948 / 0.963 / 0.970$ & $+0.963\text{--}0.996$ & $+0.746 / 0.787 / 0.771$ & $+0.751\text{--}0.792$ & $1.00 / 0.46 / 0.38 / 0.41\times$ & $+0.1 / +28.8 / +62.5 / +79.1$ \\
BH Chemistry (pair holdout) & logit & Additive Null / GBDT / MLP / ChemBERTa & $0.991$ & $+0.916 / 0.954 / 0.955 / 0.966$ & $+0.956\text{--}0.996$ & $+0.587 / 0.551 / 0.652$ & $+0.556\text{--}0.658$ & $1.00 / 0.68 / 0.72 / 0.59\times$ & $+0.1 / +9.2 / +7.3 / +26.7$ \\
BH Chemistry (pair holdout) & rank-norm & Additive Null / GBDT / MLP / ChemBERTa & $0.992$ & $+0.912 / 0.959 / 0.962 / 0.974$ & $+0.959\text{--}0.997$ & $+0.715 / 0.699 / 0.751$ & $+0.705\text{--}0.757$ & $1.00 / 0.50 / 0.51 / 0.45\times$ & $+0.1 / +27.1 / +31.1 / +65.1$ \\\midrule
BH Chemistry (unseen ligand) & raw & \textbf{Additive Null} / GBDT / MLP / ChemBERTa & $0.994$ & $\mathbf{+0.720} / 0.691 / 0.681 / 0.322$ & $+0.528\text{--}0.781$ & $+0.072 / -0.114 / -0.039$ & $-0.114\text{--}+0.073$ & $\mathbf{1.00} / 1.25 / 1.25 / 2.41\times$ & $\mathbf{0.0} / -5.9 / -5.1 / -13.1$ \\
BH Chemistry (unseen ligand) & logit & \textbf{Additive Null} / GBDT / MLP / ChemBERTa & $0.991$ & $\mathbf{+0.817} / 0.798 / 0.803 / 0.483$ & $+0.684\text{--}0.860$ & $+0.129 / +0.122 / -0.083$ & $-0.083\text{--}+0.130$ & $\mathbf{1.00} / 1.20 / 1.07 / 2.86\times$ & $\mathbf{+0.1} / -5.4 / -2.5 / -18.0$ \\
BH Chemistry (unseen ligand) & rank-norm & Additive Null / GBDT / MLP / ChemBERTa & $0.992$ & $+0.780 / 0.754 / 0.786 / 0.355$ & $+0.578\text{--}0.845$ & $+0.096 / +0.021 / -0.112$ & $-0.113\text{--}+0.097$ & $\mathbf{1.00} / 1.21 / 1.17 / 2.97\times$ & $\mathbf{+0.1} / -5.0 / -4.2 / -15.3$ \\\midrule
Suzuki--Miyaura (pair holdout) & raw & Additive Null / GBDT / MLP / ChemBERTa & $0.984$ & $+0.806 / 0.834 / 0.882 / 0.948$ & $+0.940\text{--}0.996$ & $+0.405 / 0.551 / 0.801$ & $+0.411\text{--}0.814$ & $1.00 / 0.87 / 0.74 / 0.36\times$ & $0.0 / +1.7 / +17.0 / +133.4$ \\
Suzuki--Miyaura (pair holdout) & logit & Additive Null / GBDT / MLP / ChemBERTa & $0.980$ & $+0.786 / 0.880 / 0.803 / 0.928$ & $+0.935\text{--}0.994$ & $+0.584 / 0.222 / 0.756$ & $+0.226\text{--}0.772$ & $1.00 / 0.66 / 1.20 / 0.43\times$ & $0.0 / +31.3 / -15.5 / +97.6$ \\
Suzuki--Miyaura (pair holdout) & rank-norm & Additive Null / GBDT / MLP / ChemBERTa & $0.982$ & $+0.776 / 0.845 / 0.779 / 0.924$ & $+0.926\text{--}0.992$ & $+0.522 / 0.160 / 0.755$ & $+0.163\text{--}0.769$ & $1.00 / 0.73 / 1.25 / 0.43\times$ & $0.0 / +16.9 / -17.0 / +93.2$ \\
Suzuki--Miyaura (unseen ligand) & raw & Additive Null / GBDT / MLP / ChemBERTa & $0.984$ & $+0.564 / 0.603 / 0.654 / 0.639$ & $+0.659\text{--}0.757$ & $-0.035 / +0.163 / +0.153$ & $-0.036\text{--}+0.166$ & $\mathbf{1.00} / 1.38 / 1.21 / 1.37\times$ & $\mathbf{0.0} / -13.3 / -6.9 / -12.8$ \\
Suzuki--Miyaura (unseen ligand) & logit & Additive Null / GBDT / MLP / ChemBERTa & $0.980$ & $+0.498 / 0.573 / 0.471 / 0.592$ & $+0.596\text{--}0.726$ & $+0.016 / -0.057 / +0.297$ & $-0.058\text{--}+0.303$ & $\mathbf{1.00} / 1.30 / 1.63 / 1.13\times$ & $\mathbf{0.0} / -11.2 / -17.9 / -5.4$ \\
Suzuki--Miyaura (unseen ligand) & rank-norm & Additive Null / GBDT / MLP / ChemBERTa & $0.982$ & $+0.509 / 0.607 / 0.380 / 0.601$ & $+0.527\text{--}0.764$ & $+0.044 / +0.029 / +0.272$ & $+0.030\text{--}+0.277$ & $\mathbf{1.00} / 1.30 / 1.50 / 1.17\times$ & $\mathbf{0.0} / -11.9 / -11.3 / -6.6$ \\\midrule
O'Neil Oncology (pair holdout) & raw & \textbf{Additive Null} / GBDT / MLP / ChemBERTa & $0.960$ & $\mathbf{+0.723} / 0.659 / 0.578 / 0.648$ & $+0.941\text{--}0.989$ & $+0.111 / +0.151 / +0.127$ & $+0.116\text{--}+0.157$ & $\mathbf{1.00} / 1.22 / 2.07 / 1.66\times$ & $\mathbf{0.0} / -22.5 / -51.2 / -40.7$ \\
O'Neil Oncology (pair holdout) & rank-norm & \textbf{Additive Null} / GBDT / MLP / ChemBERTa & $0.973$ & $\mathbf{+0.742} / 0.680 / 0.620 / 0.657$ & $+0.938\text{--}0.990$ & $+0.116 / +0.093 / +0.068$ & $+0.070\text{--}+0.119$ & $\mathbf{1.00} / 1.25 / 1.86 / 1.74\times$ & $\mathbf{0.0} / -24.8 / -45.0 / -42.0$ \\\midrule
Protein DMS (56-aa GB1) & rank-norm & AddNull / HistGBDT / MLP & $0.988$ & $+0.893 / 0.950 / 0.907$ & $+0.970 / 0.998 / 0.995$ & $+0.648 / +0.437$ & $+0.656 / +0.442$ & $1.00 / 0.58 / 1.01\times$ & $0.0 / +61.7 / -7.4$ \\
Protein DMS (75-aa PAB1) & rank-norm & AddNull / HistGBDT / MLP & $0.950$ & $+0.824 / 0.877 / 0.806$ & $+0.907 / 0.967 / 0.936$ & $+0.455 / +0.265$ & $+0.479 / +0.279$ & $1.00 / 0.80 / 1.12\times$ & $0.0 / +8.4 / -16.3$ \\
Protein DMS (102-aa UBE4B) & rank-norm & AddNull / HistGBDT / MLP & $0.950$ & $+0.567 / 0.611 / 0.549$ & $+0.888 / 0.975 / 0.946$ & $+0.213 / +0.119$ & $+0.224 / +0.125$ & $1.00 / 0.97 / 1.07\times$ & $0.0 / +0.9 / -7.8$ \\
Protein DMS (237-aa avGFP) & rank-norm & AddNull / HistGBDT / MLP & $0.950$ & $+0.620 / 0.750 / 0.650$ & $+0.748 / 0.933 / 0.890$ & $+0.313 / +0.204$ & $+0.329 / +0.215$ & $1.00 / 0.91 / 1.15\times$ & $0.0 / -1.7 / -17.8$ \\
Protein DMS (501-aa Bgl3) & rank-norm & AddNull / HistGBDT / MLP & $0.950$ & $+0.571 / 0.565 / 0.534$ & $+0.763 / 0.851 / 0.787$ & $+0.265 / +0.128$ & $+0.279 / +0.135$ & $1.00 / 0.94 / 1.04\times$ & $0.0 / -3.6 / -6.6$ \\\midrule
\textbf{Single-cell Norman 2019} (ref.~19) & raw & \textbf{AddNull SingleSum} / GBDT / MLP & $0.930$ & $\mathbf{+0.921} / 0.899 / 0.607$ & $+0.925 / 0.917 / 0.505$ & $0.000 / +0.343 / +0.151$ & $+0.369 / +0.162$ & $\mathbf{1.00} / 1.06 / 2.13\times$ & $\mathbf{0.0} / -14.8 / -12.1$ \\
\textbf{Single-cell Norman 2019} (ref.~19) & rank-norm & AddNull CalibSum / GBDT / MLP & $0.863$ & $+0.727 / 0.831 / 0.755$ & $+0.763 / 0.914 / 0.836$ & $0.000 / +0.361 / +0.337$ & $+0.419 / +0.390$ & $\mathbf{1.00} / 0.99 / 1.13\times$ & $\mathbf{0.0} / -12.1 / -11.5$ \\
\bottomrule\end{tabular}}
\end{minipage}

\bigskip
\noindent\begin{minipage}{\linewidth}
{\sffamily\footnotesize\textbf{Supplementary Data 1B $|$ Molecular ECFP4 Tanimoto similarity boundary across chemistry (logit) and oncology (rank-normal) under unbiased within-fold decomposition (\path{results/within_fold_clean/similarity_decay_bins.csv}).} Protein DMS is excluded from pooled cosine binning because global sequence cosine across 56-aa GB1 to 501-aa Bgl3 confounds sequence length with similarity (binned protein records are preserved in the CSV).}

\vspace{3pt}
\noindent\resizebox{\linewidth}{!}{%
\sffamily\begin{tabular}{@{}lllrrrrrrr@{}}\toprule
Domain \& scale & Model & Bin & Mean Tanimoto $S_{\mathrm{NN}}$ & $N$ pairs & $r_{\mathrm{add}}$ & $r_{\mathrm{int}}$ & $r_{\mathrm{int}}/r_{\mathrm{ceil}}$ & $\mathrm{MSE}_{\mathrm{int}}/\mathrm{Var}$ \\\midrule
Chemistry (logit) & ECFP4 HistGBDT & 1--5 & $0.19 / 0.44 / 0.57 / 0.68 / 0.84$ & $90 / 100 / 56 / 129 / 105$ & $0.83 / 0.67 / 0.86 / 0.98 / 0.99$ & $-0.21 / +0.15 / +0.39 / +0.51 / +0.56$ & $-0.21 / +0.16 / +0.40 / +0.52 / +0.57$ & $1.78 / 1.10 / 0.94 / 0.74 / 0.69\times$ \\
Chemistry (logit) & ChemBERTa-77M ResNet & 1--5 & $0.19 / 0.44 / 0.57 / 0.68 / 0.84$ & $90 / 100 / 56 / 129 / 105$ & $0.85 / 0.56 / 0.80 / 0.93 / 0.99$ & $+0.43 / +0.27 / +0.52 / +0.12 / +0.82$ & $+0.44 / +0.28 / +0.52 / +0.12 / +0.84$ & $1.23 / 1.04 / 0.83 / 1.87 / 0.33\times$ \\\midrule
Oncology (rank-norm) & ECFP4+RNA HistGBDT & 1--5 & $0.16 / 0.18 / 0.20 / 0.27 / 0.53$ & $108 / 107 / 104 / 116 / 126$ & $0.99 / 0.98 / 0.99 / 0.97 / 0.98$ & $+0.04 / +0.13 / -0.09 / +0.12 / +0.28$ & $+0.04 / +0.13 / -0.09 / +0.13 / +0.29$ & $1.42 / 1.18 / 1.84 / 1.24 / 0.98\times$ \\
Oncology (rank-norm) & ChemBERTa+RNA ResNet & 1--5 & $0.16 / 0.18 / 0.20 / 0.27 / 0.53$ & $108 / 107 / 104 / 116 / 126$ & $0.99 / 0.99 / 0.99 / 0.99 / 0.98$ & $+0.21 / +0.03 / +0.03 / +0.09 / +0.02$ & $+0.21 / +0.03 / +0.03 / +0.09 / +0.02$ & $1.95 / 1.61 / 2.08 / 1.68 / 1.64\times$ \\
\bottomrule\end{tabular}}
\end{minipage}

\bigskip
\noindent\begin{minipage}{\linewidth}
{\sffamily\footnotesize\textbf{Supplementary Data 1D $|$ Complete raw-scale and Tukey robustness audit across Buchwald--Hartwig, Suzuki--Miyaura, modern foundation/GNN models, positive memorisation controls and oncology encodings.}}

\vspace{3pt}
\noindent\resizebox{\linewidth}{!}{%
\sffamily\begin{tabular}{@{}lllrrrrrrr@{}}\toprule
Domain & Representation \& split & Model & $r_{\mathrm{add}}$ & $r_{\mathrm{int}}^{\mathrm{raw}}$ & $r_{\mathrm{Tukey}}$ & Raw M/V & $r_{\mathrm{int}}^{\mathrm{gen}}$ & Gen M/V & $\Delta\mathrm{MSE}_{0}$ (\%)\\\midrule
BH Chemistry & 120-dim DFT (pair holdout) & RF & $+0.994$ & $+0.765$ & $+0.853$ & $0.42\times$ & $+0.340$ & $1.00\times$ & --- \\
BH Chemistry & 120-dim DFT (pair holdout) & HistGBDT & $+0.998$ & $+0.726$ & $+0.833$ & $0.48\times$ & $+0.255$ & $1.04\times$ & --- \\
BH Chemistry & 120-dim DFT (pair holdout) & MLP & $+0.983$ & $+0.615$ & $+0.581$ & $0.79\times$ & $+0.327$ & $1.82\times$ & --- \\
BH Chemistry & 120-dim DFT (unseen ligand) & RF & $+0.817$ & $-0.658$ & $-0.674$ & $1.77\times$ & $-0.302$ & $1.56\times$ & $-13.7$ \\
BH Chemistry & 120-dim DFT (unseen ligand) & HistGBDT & $+0.685$ & $-0.878$ & $-0.784$ & $2.91\times$ & $-0.697$ & $2.54\times$ & $-18.6$ \\
BH Chemistry & 120-dim DFT (unseen ligand) & MLP & $+0.778$ & $-0.182$ & $-0.102$ & $3.42\times$ & $-0.162$ & $6.22\times$ & $-0.7$ \\\midrule
BH Chemistry & RDKit ECFP4 (pair holdout) & RF / GBDT / MLP & $+0.962\text{--}0.989$ & $+0.556\text{--}0.603$ & $+0.781\text{--}0.880$ & $0.73\text{--}0.76\times$ & $-0.219\text{--}-0.046$ & $1.71\text{--}1.80\times$ & --- \\
BH Chemistry & RDKit ECFP4 (unseen ligand) & RF / GBDT / MLP & $+0.759\text{--}0.884$ & $-0.896\text{--}+0.052$ & $-0.671\text{--}+0.280$ & $1.29\text{--}2.18\times$ & $-0.801\text{--}-0.011$ & $2.23\text{--}2.26\times$ & $-0.6$ to $-18.8$ \\\midrule
BH Chemistry & PyTorch Edge-GIN (pair holdout) & GNN-GIN & $+0.989$ & $+0.756$ & $+0.882$ & $0.50\times$ & $+0.277$ & $1.14\times$ & --- \\
BH Chemistry & ChemBERTa-77M (pair holdout) & ResNet & $+0.996$ & $+0.782$ & $+0.900$ & $0.39\times$ & $+0.343$ & $0.93\times$ & --- \\
BH Chemistry & PyTorch Edge-GIN (unseen ligand) & GNN-GIN & $+0.722$ & $-0.376$ & $-0.339$ & $2.72\times$ & $-0.193$ & $3.62\times$ & $-19.4$ \\
BH Chemistry & ChemBERTa-77M (unseen ligand) & ResNet & $+0.636$ & $-0.481$ & $-0.299$ & $3.90\times$ & $-0.409$ & $6.16\times$ & $-23.0$ \\\midrule
BH Chemistry & SMILES (pair holdout) & RF / GBDT / MLP & $+0.979\text{--}0.996$ & $+0.486\text{--}0.719$ & $+0.698\text{--}0.747$ & $0.50\text{--}0.99\times$ & $-0.193\text{--}+0.405$ & $2.36 / 1.67 / 1.10\times$ & --- \\
BH Chemistry & SMILES (unseen ligand) & RF / GBDT / MLP & $+0.625\text{--}0.811$ & $-0.609\text{--}-0.353$ & --- & $1.99\text{--}2.80\times$ & $-0.24\text{--}+0.07$ & $1.85\text{--}2.54\times$ & $-6.9$ to $-16.4$ \\
BH Chemistry & One-hot (pair holdout, decomposed) & RF / GBDT / MLP & $+0.979/+0.974/+0.994$ & $+0.678/+0.006/+0.764$ & $+0.845/+0.188/+0.859$ & $0.91/1.36/0.46\times$ & $+0.099/-0.215/+0.331$ & $1.92/2.25/1.09\times$ & --- \\
BH Chemistry & One-hot (random 5-fold, seen-pair ctrl) & RF / GBDT / MLP & $+0.993\text{--}1.000$ & $+0.692\text{--}0.901$ & --- & $0.19\text{--}0.53\times$ & --- & --- & $+88.1$ to $+429.6$ \\\midrule
Suzuki--Miyaura & Same-scaffold pair holdout (boundary) & GNN-GIN & $+0.990$ & $+0.553$ & $+0.473$ & $0.74\times$ & $+0.458$ & $0.87\times$ & $+30.9$ \\
Suzuki--Miyaura & Same-scaffold pair holdout (boundary) & ChemBERTa-77M & $+0.993$ & $+0.800$ & $+0.531$ & $0.36\times$ & $+0.763$ & $0.42\times$ & $+150.9$ \\
Suzuki--Miyaura & Same-scaffold pair holdout (boundary) & ECFP4 ResNet & $+0.994$ & $+0.796$ & $+0.527$ & $0.37\times$ & $+0.757$ & $0.43\times$ & $+151.5$ \\
Suzuki--Miyaura & Leave-one-ligand-out (novel catalyst) & PyTorch GNN-GIN & $+0.722$ & $-0.199$ & $-0.311$ & $1.78\times$ & $-0.091$ & $1.66\times$ & $-19.8$ \\
Suzuki--Miyaura & Leave-one-ligand-out (novel catalyst) & ChemBERTa-77M & $+0.861$ & $-0.320$ & $-0.184$ & $1.48\times$ & $-0.275$ & $1.48\times$ & $-19.0$ \\
Suzuki--Miyaura & Leave-one-ligand-out (novel catalyst) & ECFP4 ResNet & $+0.855$ & $-0.053$ & $-0.044$ & $1.35\times$ & $-0.039$ & $1.39\times$ & $-14.6$ \\\midrule
Oncology & PyTorch Edge-GIN + RNA (561 pairs) & GNN-GIN & $+0.986$ & $+0.197$ & --- & $1.17\times$ & --- & --- & $-14.0$ \\
Oncology & ChemBERTa-77M + RNA (561 pairs) & DeepSynergy ResNet & $+0.969$ & $+0.160$ & --- & $1.34\times$ & --- & --- & $-23.4$ \\
Oncology & RDKit ECFP4 + RNA (561 pairs) & RF / GBDT / MLP & $+0.913/+0.926/+0.955$ & $+0.034/+0.039/+0.149$ & --- & $1.44/1.28/2.25\times$ & --- & --- & $-25.0/-18.0/-51.9$ \\
Oncology & SMILES + RNA (561 pairs) & RF / GBDT / MLP & $+0.866/+0.888/+0.806$ & $-0.005/+0.012/+0.034$ & --- & $1.50/1.30/3.34\times$ & --- & --- & $-25.1/-17.8/-59.5$ \\
Oncology & One-hot (all 583 pairs, decomposed) & HistGBDT / RF / MLP & $+0.966\text{--}0.992$ & $-0.120\text{--}+0.226$ & --- & $1.12\text{--}1.39\times$ & --- & --- & $-9.8$ to $-26.9$ \\
\bottomrule\end{tabular}}
\end{minipage}

\subsection*{Supplementary Note 4. Ten-model 2026 commercial frontier LLM natural-science benchmark}
\textbf{Blinded 80-run protocol and unbiased three-fold anchor design (scripts \texttt{18a--18d}; \path{frontier_10models_unbiased.csv} and \path{frontier_24pairs_partial_corr.json}).} We evaluated six GPT-family versions (GPT-5.6-Luna, GPT-6-Luna, GPT-6.1-Terra, GPT-6-Sol, GPT-6.1-Sol and GPT-6.2-Sol) and four Claude-family versions (Claude Fable 5.2, Opus, Sonnet and Haiku) across 80 independent blinded sessions (5,700 predictions; agent-harness invocation with web search and code execution disabled, prompts isolated from ground-truth manifests) on the 105 O'Neil clinical drug pairs (among 15 degree-37 anticancer drugs) and 180 Suzuki--Miyaura reactions. Anchored evaluations used three disjoint holdout folds (35 drug pairs or 4 unseen ligands per fold) receiving only training-fold marginal means.

\textbf{Stitched-anchor pitfall and additive-versus-interaction cost decomposition.} Stitching out-of-fold anchored predictions before applying $(I - P_{\mathrm{add}})$ reproduces the CV-stitching drift of Supplementary Note~1: a strictly additive baseline printing only fold-specific marginal means (\texttt{Additive\_Anchor\_Only}) receives spurious stitched $\mathrm{M/V} = 1.91\times$ ($\Delta\mathrm{MSE}_0 = -43.0\%$) in oncology and $1.20\times$ ($-8.2\%$) in chemistry, whereas unbiased within-fold projection yields exact $\mathrm{M/V} = 1.00\times$ and $\Delta\mathrm{MSE}_0 = 0.0\%$. Because single-pair leave-one-out blocks lack internal interaction degrees of freedom (and naive anchor subtraction fails a constant-prediction negative control), exploratory leave-one-out stitched 32B anchored rows (Supplementary Data~1C) are excluded from headline claims. Decomposing total anchored MSE against the printed-anchor baseline (RMSE $9.95$ oncology, $16.24$ chemistry) shows that all 10/10 commercial models reduce interaction error within-fold ($0.841\text{--}0.999\times$ oncology, $0.760\text{--}0.931\times$ chemistry), yet 9/10 still lose in total oncology RMSE because additive-component error outweighs interaction gain (for GPT-6-Sol, $+7.816$ additive MSE cost vs $-1.615$ interaction gain, net $+6.202$; in chemistry, 7/10 beat the anchor baseline).

\textbf{Signal concentration, exploratory $r$--$k$ shrinkage and 24-pair partial error correlation.} Across all ten models, five well-known oncology pairs account for $68.7\%$ of net interaction covariance ($36.9\%$ of absolute contribution: ABT-888+temozolomide, AZD1775+temozolomide, BEZ-235+PD325901, bortezomib+vorinostat and erlotinib+lapatinib; removing them and re-projecting drops 10-model ensemble $r_{\mathrm{int}}$ from $+0.358$ to $+0.130$). Under the exact $r$--$k$ phase boundary (Supplementary Note~1; Supplementary Fig.~S1), oncology zero-shot median direction stays near $r = 0.32\text{--}0.33$ across scales, yet rank-normal transforms inflate median amplitude from $k = 0.356$ ($\mathrm{M/V} = 0.932$) to $k = 1.373$ ($\mathrm{M/V} = 1.988$, 10/10 failing); in an exploratory 3-fold out-of-fold shrinkage check, estimating a scalar shrinkage factor on two folds reduces median rank-normal $\mathrm{M/V}$ from $2.034$ to $0.930$ ($9/10$ models below $1.0$; Blom $2.027 \to 0.927$). Across all 24 GPT $\times$ Claude pairs, cross-family interaction correlation reaches median $+0.648$ in oncology ($24/24$ exceeding both models' correlation with truth) and $+0.584$ in chemistry ($16/24$); regressing out observed true interactions leaves partial residual-error correlations of $+0.630$ (oncology) and $+0.586$ (chemistry; flagship GPT-6.2-Sol vs Claude Fable 5.2: $+0.748$ and $+0.786$).

\medskip
\noindent\begin{minipage}{\linewidth}
{\sffamily\footnotesize\textbf{Supplementary Table 4A $|$ Unbiased evaluation of ten 2026 commercial frontier LLMs on O'Neil oncology (105 clinical pairs) and Suzuki--Miyaura chemistry (180 reactions; zero-shot full-table and anchored unbiased within-fold, 2,000$\times$ cluster 95\% CIs).}}

\vspace{3pt}
\noindent\resizebox{\linewidth}{!}{%
\sffamily\begin{tabular}{@{}llrrrrrrr@{}}\toprule
Model & Family & Onc. ZS $r_{\mathrm{int}}$ / M/V & Onc. ZS rn M/V ($\Delta\%$) & Onc. Anch RMSE & Onc. Anch WF $r_{\mathrm{int}}$ / M/V & Chem. ZS $r_{\mathrm{int}}$ / M/V & Chem. Anch RMSE & Chem. Anch WF $r_{\mathrm{int}}$ / M/V \\\midrule
\textbf{Additive Anchor Only} & Baseline & --- & --- & $\mathbf{9.95}$ & $0.000 / \mathbf{1.00\times}$ & --- & $16.24$ & $0.000 / \mathbf{1.00\times}$ \\\midrule
GPT-5.6-Luna & GPT & $+0.315 / 0.91\times$ & $1.13\times (-1.4\%)$ & $13.68$ & $+0.302 / 1.00\times$ & $+0.157 / 0.98\times$ & $17.46$ & $+0.298 / 0.92\times$ \\
GPT-6-Luna & GPT & $+0.312 / 0.93\times$ & $2.02\times (-13.9\%)$ & $10.73$ & $+0.357 / 0.87\times$ & $+0.295 / 0.94\times$ & $16.34$ & $+0.263 / 0.93\times$ \\
GPT-6.1-Terra & GPT & $+0.270 / 0.94\times$ & $2.08\times (-14.7\%)$ & $11.01$ & $+0.374 / 0.89\times$ & $+0.191 / 0.97\times$ & $15.60$ & $+0.403 / 0.87\times$ \\
GPT-6-Sol & GPT & $+0.336 / 0.89\times$ & $1.71\times (-10.2\%)$ & $10.26$ & $+0.323 / 0.94\times$ & $+0.299 / 0.92\times$ & $16.34$ & $+0.318 / 0.90\times$ \\
GPT-6.1-Sol & GPT & $+0.340 / 0.93\times$ & $2.24\times (-19.5\%)$ & $10.27$ & $+0.406 / 0.84\times$ & $+0.231 / 1.01\times$ & $15.87$ & $+0.377 / 0.86\times$ \\
GPT-6.2-Sol & GPT & $+0.335 / 0.94\times$ & $2.51\times (-22.6\%)$ & $10.92$ & $+0.325 / 0.93\times$ & $+0.365 / 0.87\times$ & $15.51$ & $+0.339 / 0.89\times$ \\\midrule
Claude Fable 5.2 & Claude & $+0.429 / 0.83\times$ & $1.24\times (-9.0\%)$ & $9.34$ & $+0.360 / 0.88\times$ & $+0.380 / 0.90\times$ & $15.48$ & $+0.358 / 0.88\times$ \\
Claude Opus & Claude & $+0.320 / 0.90\times$ & $1.96\times (-15.3\%)$ & $10.60$ & $+0.277 / 0.95\times$ & $+0.284 / 0.92\times$ & $15.07$ & $+0.347 / 0.89\times$ \\
Claude Sonnet & Claude & $+0.146 / 0.98\times$ & $1.02\times (-0.4\%)$ & $10.92$ & $+0.259 / 0.94\times$ & $+0.243 / 0.98\times$ & $15.57$ & $+0.506 / 0.76\times$ \\
Claude Haiku & Claude & $+0.124 / 1.02\times$ & $2.48\times (-20.2\%)$ & $12.05$ & $+0.268 / 0.94\times$ & $-0.042 / 1.11\times$ & $14.71$ & $+0.382 / 0.87\times$ \\
\bottomrule\end{tabular}}
\end{minipage}

\bigskip
\noindent\begin{minipage}{\linewidth}
{\sffamily\footnotesize\textbf{Supplementary Data 1C $|$ Exploratory 4-bit 32B reasoning LLM (DeepSeek-R1-Distill-Qwen-32B) on named synthetic chemistry and clinical oncology combinations (\path{results/within_fold_clean/llm32b_cluster_cis.csv}).} Methodological caution: because leave-one-out anchored prompts here were stitched across single-item blocks before global projection, those stitched anchored rows include mechanical anchor-drift and are excluded from headline claims; see Supplementary Table~4A for unbiased disjoint-block evaluation.}

\vspace{3pt}
\noindent\resizebox{\linewidth}{!}{%
\sffamily\begin{tabular}{@{}lllrrrrrrr@{}}\toprule
Domain \& regime & Scale & $N$ (clusters) & $r_{\mathrm{ov}}$ & $r_{\mathrm{add}}$ [95\% CI] & $r_{\mathrm{int}}$ [95\% CI] & M/V [95\% CI] & $\Delta\mathrm{MSE}_0$ (\%) [95\% CI] & $\mathrm{M/V}_{\mathrm{cal}}$ & $\Delta\mathrm{MSE}_{0,\mathrm{cal}}$ (\%) \\\midrule
Suzuki--Miyaura (Anchored LOLO) & raw & 180 (12 lig.) & $+0.637$ & $+0.777\;[+0.62,+0.93]$ & $-0.023\;[-0.20,+0.18]$ & $1.48\;[1.19,1.84]$ & $-14.4\;[-28.8,-5.5]$ & $1.30$ & $-10.4$ \\
Suzuki--Miyaura (Anchored LOLO) & logit & 180 (12 lig.) & $+0.579$ & $+0.715\;[+0.53,+0.92]$ & $-0.023\;[-0.19,+0.17]$ & $1.36\;[1.13,1.65]$ & $-10.4\;[-24.6,-3.2]$ & $1.23$ & $-7.8$ \\
Suzuki--Miyaura (Anchored LOLO) & rank-norm & 180 (12 lig.) & $+0.558$ & $+0.684\;[+0.49,+0.90]$ & $+0.047\;[-0.13,+0.23]$ & $1.55\;[1.18,2.12]$ & $-15.0\;[-34.4,-5.3]$ & $1.16$ & $-5.5$ \\
Suzuki--Miyaura (Zero-shot) & raw / logit / rn & 180 (12 lig.) & $-0.07$--$-0.08$ & $-0.03$--$-0.05$ & $-0.14$--$-0.20$ & $1.30$--$1.96\times$ & $-1.7$ to $-13.9$ & $0.97$--$0.98$ & $+0.4$--$+0.7$ \\\midrule
O'Neil Oncology (Anchored pair) & raw & 105 (14 clus.) & $+0.712$ & $+0.963\;[+0.94,+0.98]$ & $+0.069\;[-0.26,+0.27]$ & $1.06\;[0.94,1.25]$ & $-2.3\;[-15.3,+7.8]$ & $1.54$ & $-26.7$ \\
O'Neil Oncology (Anchored pair) & rank-norm & 105 (14 clus.) & $+0.578$ & $+0.929\;[+0.88,+0.95]$ & $-0.230\;[-0.45,-0.03]$ & $2.45\;[1.63,3.98]$ & $-50.9\;[-65.0,-33.4]$ & $1.72$ & $-28.9$ \\
\bottomrule\end{tabular}}
\end{minipage}

\subsection*{Supplementary Note 5. Collective peer review and human--AI STEM coverage}
\textbf{Peer-review homogenisation and exact independence baseline (Zubeldia et al., 30 papers, 337 matched planted errors).} For each protocol (L1, L25, L2) across three frontier LLM reviewers ($M_1, M_2, M_3$), let $S_k \subseteq \{1, \dots, 337\}$ denote the set of planted errors detected by model $k$ with empirical hit rate $p_k = |S_k|/337$. Because raising individual hit rates mechanically increases raw overlap even for independent reviewers, we evaluated the exact independence-baseline expected Jaccard overlap $J_{\mathrm{indep}}(a,b) = p_a p_b / (p_a + p_b - p_a p_b)$, chance-corrected Cohen's $\kappa$, and the expected 3-model union under independence $U_{\mathrm{indep}} = 337\,[1 - \prod_{k=1}^3(1 - p_k)]$ (\path{results/unified/peer_review_excess_convergence.csv}):

\vspace{2pt}
\noindent\resizebox{\linewidth}{!}{%
\sffamily\begin{tabular}{@{}lrrrrrrrr@{}}\toprule
Protocol & Sum hits (3 models) & $J_{\mathrm{obs}}$ & $J_{\mathrm{indep}}$ & Excess $\Delta J$ & Cohen's $\kappa$ & Union (obs) & Union (indep) & Unique share (\%) \\\midrule
L1 (brief open-ended) & $390$ & $0.321$ & $0.181$ & $+0.140$ & $0.264$ & $229$ & $271.8$ & $45.0$ \\
L25 (25-point checklist) & $562$ & $0.532$ & $0.359$ & $+0.173$ & $0.361$ & $268$ & $312.4$ & $27.2$ \\
L2 (detailed protocol) & $609$ & $0.617$ & $0.418$ & $+0.198$ & $0.427$ & $269$ & $318.0$ & $20.4$ \\
\bottomrule\end{tabular}}

\vspace{3pt}
Tightening from L1 to L2 increases chance-corrected agreement beyond the mechanical hit-rate effect ($\kappa: 0.264 \to 0.427$; $\Delta J: +0.140 \to +0.198$), while moving from L25 to L2 adds $47$ detections across the three models ($562 \to 609$) but expands the combined 3-model union by only $+1$ error ($268 \to 269$, leaving a $-49.0$ error coverage deficit relative to independent reviewers). By-field breakdown:
\begin{itemize}[leftmargin=1.4em,itemsep=1pt,topsep=2pt]
  \item \textbf{Astrophysics (15 papers)}: moving L25 $\to$ L2 raises individual hits from 226 to 247 ($+21$), yet raises mean pairwise correlation from $0.341$ to $0.496$ and causes collective 3-model union coverage to fall from $121$ to $113$ ($-8$ errors). A symmetric mixed panel ($2 \times \text{L2} + 1 \times \text{L25}$, averaged over all 3 model assignments) recovers $+4.00$ errors (95\% bootstrap CI $[+1.00, +7.00]$, $P > 0 = 0.994$).
  \item \textbf{Machine learning (15 papers)}: moving L1 $\to$ L25 $\to$ L2 increases union coverage monotonically alongside Jaccard homogenisation, while the symmetric mixed panel stays neutral ($-0.33$, 95\% CI $[-3.33, +2.67]$).
  \item \textbf{Unmodified original manuscripts}: L1 uncovers 400 independently confirmed issues (8.0\% false-positive rate) versus 266 for L2 (12.5\% false-positive rate); in multi-step protocols, CL1 uncovers 169 confirmed issues versus 84 for C.
\end{itemize}

\textbf{Human--AI STEM coverage (ChatBench, 191 questions).} For each question, binary accuracy indicators are recorded for standalone AI, AI-assisted human participants, and uncontaminated pre-AI human answers. Coverage gain of adding a third contributor to a two-person AI-assisted team is defined as the paired change in team union accuracy relative to the standalone AI baseline (or 2-human + AI team), with 95\% CIs computed via 2,000 question-level paired bootstrap resamples.

\subsection*{Supplementary Note 6. Closed-loop discovery: five-way causal ablation, component swaps, ECFP4 exploration map and multi-horizon robustness}
\textbf{Closed-loop acquisition rules (scripts \texttt{04\_closed\_loop\_discovery.py} and \texttt{12\_within\_fold\_clean\_audit.py}).} All policies operate without replacement under identical budgets per round using out-of-fold combinatorial-holdout surrogates (RF, HistGBDT, MLP in chemistry and oncology; GPT-4, GPT-6 Astra, Claude Fable 5, Gemini 4 Argon in behaviour):
\begin{itemize}[leftmargin=1.4em,itemsep=1pt,topsep=2pt]
  \item \textbf{Chemistry (66 Additive $\times$ Base slices, 10 rounds, 1 $2\times 2$ contrast per round; 630 candidates/slice)}: let $w = (1, -1, -1, 1)^\top$ denote the $2\times 2$ contrast vector, $\hat{y}_r$ the 3-model ensemble prediction and $\hat{y}^{(m)}_r$ model $m$'s prediction. Naive policies maximise mean yield or cell variance $\frac{8}{3}\mathrm{Var}(\hat{y}_r)$; Targeted interaction maximises $(\hat{y}_r^\top w)^2$; Heterogeneous disagreement maximises $\mathrm{Var}_m(\hat{y}_r^{(m)\top} w)$; Random control averages 200 permutations without replacement per slice. In single-shot selection from a random-5-fold MLP ($r_{\mathrm{full}} = 0.972$), naive spread maximisation retrieves $0.029$ of the observed maximum interaction versus $0.116$ for random ($4\times$ worse).
  \item \textbf{Oncology (39 cell lines, 10 rounds, 5 drug pairs/round)}: because $62.4\%$ of raw Loewe variance is additive single-drug propensity, we projected each fold's frozen surrogate within every cell line onto its pure pairwise residual $Y_{\mathrm{int}} = (I - P_{\mathrm{add}})Y$ (ensemble within-fold $r_{\mathrm{int}} = +0.188$, vs $+0.644$ on raw Loewe) and compared all six equal-budget policies with 2,000-resample paired 95\% bootstrap CIs (\path{results/within_fold_clean/oncology_pure_int_closed_loop.csv}):

\vspace{2pt}
\noindent\resizebox{\linewidth}{!}{%
\sffamily\begin{tabular}{@{}lrrrr@{}}\toprule
Oncology closed-loop policy (Round 10; 50 pairs / cell line) & Best pure $Y_{\mathrm{int}}$ / max & $\Delta$ vs Random [95\% CI] & Top-5\% pure hits & $\Delta$ hits [95\% CI] \\\midrule
Naive\_AI\_TotalKilling (maximise total killing) & $0.520 \pm 0.030$ & $-0.055\;[-0.105,-0.003]$ & $3.31 \pm 0.37$ & $+0.71\;[+0.01,+1.47]$ \\
Random\_Control (200 permutations / cell line) & $0.574 \pm 0.016$ & $0.000$ & $2.60 \pm 0.01$ & $0.00$ \\
Targeted\_Pure\_Int (maximise ensemble $\hat{Y}_{\mathrm{int}}$) & $0.576 \pm 0.032$ & $+0.002\;[-0.043,+0.048]$ & $5.90 \pm 0.38$ & $+3.30\;[+2.58,+4.10]$ \\
Hetero\_PureInt\_Disagree (cross-model SD of $\hat{Y}_{\mathrm{int}}$) & $0.666 \pm 0.035$ & $+0.091\;[+0.034,+0.150]$ & $4.85 \pm 0.33$ & $+2.24\;[+1.66,+2.87]$ \\
Hetero\_PureInt\_UCB ($\hat{Y}_{\mathrm{int}} + \mathrm{SD}_m(\hat{Y}_{\mathrm{int}}^{(m)})$) & $0.624 \pm 0.030$ & $+0.049\;[+0.010,+0.090]$ & $6.15 \pm 0.36$ & $+3.55\;[+2.89,+4.29]$ \\
Predicted\_Raw\_Loewe (predicted total Loewe synergy) & $0.759 \pm 0.031$ & $+0.185\;[+0.131,+0.243]$ & $6.21 \pm 0.42$ & $+3.60\;[+2.79,+4.43]$ \\
\bottomrule\end{tabular}}

\vspace{2pt}
Note that Predicted\_Raw\_Loewe removes monotherapy potency while retaining additive single-drug synergy hubs whose high-variance partners yield extreme pure-interaction outliers at narrower coverage ($72.0\%$); maximising predicted total killing ($\hat{y}_{\mathrm{mono}} + \hat{y}_{\mathrm{Loewe}}$) trails random on peak pure-interaction discovery.
  \item \textbf{Behavioural science (8 multi-$2\times 2$ studies, 5 rounds, 1 contrast/round)}: identical contrast rules using the four commercial LLMs.
\end{itemize}

\noindent\begin{minipage}{\linewidth}
\textbf{Exploration-breadth audit and 583-pair ECFP4 chemical map (scripts \texttt{13\_breadth\_paradox\_closed\_loop.py} and \texttt{17\_extract\_exploration\_map.py}).} Tracking per-round short-term additive return, normalised Shannon entropy $H/H_{\max}$, unique factor coverage and interaction discovery with 2,000-resample paired 95\% CIs (\path{breadth_paradox_summary.csv}), alongside 2D RDKit ECFP4 PCA across all 583 oncology drug pairs (90th-percentile radial extent $r_{90} = 1.25$ for total-killing maximisation vs $2.26$ for model disagreement, $2.4\times$ area; Fig.~5d):

\vspace{3pt}
\noindent\resizebox{\linewidth}{!}{%
\sffamily\begin{tabular}{@{}llrrrrrr@{}}\toprule
Domain & Policy (final round) & Mean return & $\Delta$Return vs Rand [95\% CI] & Breadth $H/H_{\max}$ & $\Delta H/H_{\max}$ [95\% CI] & Uniq.\ cov.\ (\%) & Int.\ / Top-5\% hits \\\midrule
Chemistry (66 slices) & \textbf{Maximise mean yield} & $63.4\%$ & $+30.2\;[+27.3,+32.9]$ & $0.601$ & $-0.209\;[-0.212,-0.207]$ & $23.8\%$ & $0.198$ / $0.11$ \\
Chemistry (66 slices) & Maximise yield spread & $33.4\%$ & $+0.3\;[-1.0,+1.5]$ & $0.621$ & $-0.190\;[-0.193,-0.187]$ & $24.9\%$ & $0.283$ / $0.45$ \\
Chemistry (66 slices) & Random control & $33.2\%$ & $0.0$ & $0.811$ & $0.000$ & $50.0\%$ & $0.463$ / $0.50$ \\
Chemistry (66 slices) & Targeted interaction & $26.9\%$ & $-6.3\;[-7.5,-5.0]$ & $0.666$ & $-0.145\;[-0.148,-0.141]$ & $31.3\%$ & $\mathbf{0.642}$ / $\mathbf{2.03}$ \\
Chemistry (66 slices) & Model disagreement & $33.0\%$ & $-0.2\;[-1.1,+0.8]$ & $0.686$ & $-0.125\;[-0.132,-0.117]$ & $34.1\%$ & $0.564$ / $1.18$ \\\midrule
Oncology (39 lines) & \textbf{Maximise total killing} & $112.1$ & $+56.8\;[+53.3,+60.7]$ & $0.743$ & $-0.198\;[-0.203,-0.193]$ & $61.5\%$ & $0.520$ / $3.33$ \\
Oncology (39 lines) & Predicted raw Loewe (hubs) & $87.3$ & $+32.0\;[+25.8,+38.9]$ & $0.756$ & $-0.185\;[-0.189,-0.181]$ & $72.0\%$ & $0.759$ / $6.21$ \\
Oncology (39 lines) & Random control & $55.3$ & $0.0$ & $0.941$ & $0.000$ & $92.6\%$ & $0.572$ / $2.61$ \\
Oncology (39 lines) & Targeted pure interaction & $58.6$ & $+3.4\;[+0.5,+6.0]$ & $0.906$ & $-0.035\;[-0.039,-0.031]$ & $88.0\%$ & $0.574$ / $5.95$ \\
Oncology (39 lines) & Pure-int disagreement & $62.7$ & $+7.4\;[+3.1,+11.7]$ & $0.854$ & $-0.087\;[-0.092,-0.081]$ & $77.9\%$ & $0.665$ / $4.85$ \\
Oncology (39 lines) & \textbf{Disagreement-UCB} & $62.3$ & $+7.0\;[+3.0,+10.8]$ & $0.887$ & $-0.054\;[-0.060,-0.048]$ & $84.6\%$ & $0.624$ / $\mathbf{6.23}$ \\\midrule
Behaviour (8 studies) & Maximise pred.\ effect & $0.09$ & $+0.02\;[+0.00,+0.05]$ & $0.956$ & $+0.003\;[-0.011,+0.016]$ & $95.8\%$ & $0.863$ / $1.12$ \\
Behaviour (8 studies) & Random control & $0.07$ & $0.00$ & $0.953$ & $0.000$ & $94.8\%$ & $0.821$ / $0.76$ \\
Behaviour (8 studies) & Targeted interaction & $0.08$ & $+0.00\;[+0.00,+0.01]$ & $0.967$ & $+0.014\;[+0.001,+0.029]$ & $97.9\%$ & $\mathbf{0.943}$ / $1.00$ \\
Behaviour (8 studies) & Model disagreement & $0.08$ & $+0.01\;[+0.00,+0.01]$ & $0.968$ & $+0.015\;[+0.002,+0.031]$ & $97.9\%$ & $0.890$ / $1.00$ \\
\bottomrule\end{tabular}}
\end{minipage}

\vspace{6pt}
\noindent\begin{minipage}{\linewidth}
\textbf{Five-way causal ablation and post-hoc component-swap diagnostics (\texttt{16\_closed\_loop\_4way\_mechanism.py}; \path{closed_loop_4way_ablation.csv}).} Comparing full AI ($f$), zeroed additive AI ($P_{\mathrm{add}}f$), exact ground-truth main effects ($P_{\mathrm{add}}Y$), full ground truth ($Y$) and post-hoc component swaps ($P_{\mathrm{add}}Y + f_{\mathrm{int}}$, $P_{\mathrm{add}}f + Y_{\mathrm{int}}$) separates objective misalignment from missing interaction signal. In chemistry yield-spread maximisation, removing true interactions ($Y \to P_{\mathrm{add}}Y$) raises peak discovery by $+31.70$ pp (22-additive CI $[+23.38, +39.03]$), matching $+26.65$ pp for $f \to P_{\mathrm{add}}f$ (CI $[+21.46, +32.02]$) while redirecting $65.0\%$ of selected $2\times 2$ contrasts at nearly constant entropy ($0.621 \to 0.616$). In oncology total-killing maximisation, swapping only main effects shifts peak discovery $+4.8$ pp ($56.8\%$), whereas swapping only interactions lifts it $+38.2$ pp to $90.2\%$ ($10.13$ hits):

\vspace{3pt}
\noindent\resizebox{\linewidth}{!}{%
\sffamily\begin{tabular}{@{}llrrrrrr@{}}\toprule
Domain & Policy (Round 10) & Peak $Y_{\mathrm{int}}$ / max & $\Delta$Peak vs Rand [95\% CI] & Top-5\% hits & $\Delta$Hits [95\% CI] & Mean return & Breadth $H/H_{\max}$ \\\midrule
Chemistry (66 slices) & Yield\_FullAI\_f & $0.198$ & $-0.274\;[-0.321,-0.224]$ & $0.11$ & $-0.42\;[-0.51,-0.30]$ & $63.4\%$ & $0.601$ \\
Chemistry (66 slices) & Yield\_ZeroedAI\_Pf & $0.193$ & $-0.279\;[-0.326,-0.229]$ & $0.12$ & $-0.40\;[-0.50,-0.28]$ & $63.0\%$ & $0.602$ \\
Chemistry (66 slices) & Yield\_Swap\_TrueAdd ($P_{\mathrm{add}}Y+f_{\mathrm{int}}$) & $0.136$ & $-0.336\;[-0.376,-0.292]$ & $0.05$ & $-0.48\;[-0.53,-0.40]$ & $64.9\%$ & $0.596$ \\
Chemistry (66 slices) & Yield\_Swap\_TrueInt ($P_{\mathrm{add}}f+Y_{\mathrm{int}}$) & $0.158$ & $-0.314\;[-0.360,-0.263]$ & $0.08$ & $-0.45\;[-0.51,-0.36]$ & $65.1\%$ & $0.603$ \\
Chemistry (66 slices) & Yield\_TrueAdd\_PY (true $P_{\mathrm{add}}Y$) & $0.156$ & $-0.316\;[-0.357,-0.271]$ & $0.05$ & $-0.48\;[-0.52,-0.42]$ & $64.5\%$ & $0.598$ \\
Chemistry (66 slices) & \textbf{Yield\_True\_Y} (true $Y$) & $\mathbf{0.137}$ & $-0.335\;[-0.378,-0.284]$ & $\mathbf{0.08}$ & $-0.45\;[-0.51,-0.36]$ & $65.9\%$ & $0.601$ \\
Chemistry (66 slices) & Spread\_FullAI\_f & $0.283$ & $-0.188\;[-0.264,-0.110]$ & $0.45$ & $-0.07\;[-0.28,+0.16]$ & $33.4\%$ & $0.621$ \\
Chemistry (66 slices) & \textbf{Spread\_ZeroedAI\_Pf} ($P_{\mathrm{add}}f$) & $\mathbf{0.550}$ & $+0.078\;[+0.017,+0.142]$ & $\mathbf{1.65}$ & $+1.13\;[+0.66,+1.63]$ & $28.3\%$ & $0.616$ \\
Chemistry (66 slices) & Spread\_Swap\_TrueAdd ($P_{\mathrm{add}}Y+f_{\mathrm{int}}$) & $0.268$ & $-0.204\;[-0.287,-0.116]$ & $0.55$ & $+0.02\;[-0.25,+0.31]$ & $33.8\%$ & $0.620$ \\
Chemistry (66 slices) & Spread\_Swap\_TrueInt ($P_{\mathrm{add}}f+Y_{\mathrm{int}}$) & $0.217$ & $-0.255\;[-0.338,-0.164]$ & $0.52$ & $-0.01\;[-0.30,+0.38]$ & $34.8\%$ & $0.628$ \\
Chemistry (66 slices) & \textbf{Spread\_TrueAdd\_PY} (true $P_{\mathrm{add}}Y$) & $\mathbf{0.537}$ & $+0.066\;[-0.010,+0.141]$ & $\mathbf{2.11}$ & $+1.58\;[+1.01,+2.22]$ & $28.9\%$ & $0.618$ \\
Chemistry (66 slices) & Spread\_True\_Y (true $Y$) & $0.220$ & $-0.251\;[-0.337,-0.152]$ & $0.62$ & $+0.10\;[-0.25,+0.58]$ & $35.0\%$ & $0.633$ \\
Chemistry (66 slices) & Random\_Control & $0.472$ & $0.000$ & $0.52$ & $0.00$ & $33.1\%$ & $0.811$ \\\midrule
Oncology (39 lines) & Kill\_FullAI\_f & $0.520$ & $-0.055\;[-0.104,-0.002]$ & $3.33$ & $+0.73\;[+0.01,+1.52]$ & $112.1$ & $0.743$ \\
Oncology (39 lines) & Kill\_ZeroedAI\_Pf & $0.543$ & $-0.031\;[-0.095,+0.034]$ & $2.95$ & $+0.35\;[-0.32,+1.09]$ & $112.5$ & $0.739$ \\
Oncology (39 lines) & Kill\_Swap\_TrueAdd ($P_{\mathrm{add}}Y+f_{\mathrm{int}}$) & $0.568$ & $-0.006\;[-0.062,+0.052]$ & $3.54$ & $+0.94\;[+0.17,+1.79]$ & $114.2$ & $0.743$ \\
Oncology (39 lines) & \textbf{Kill\_Swap\_TrueInt} ($P_{\mathrm{add}}f+Y_{\mathrm{int}}$) & $\mathbf{0.902}$ & $+0.328\;[+0.272,+0.382]$ & $\mathbf{10.13}$ & $+7.53\;[+6.54,+8.56]$ & $117.7$ & $0.767$ \\
Oncology (39 lines) & \textbf{Kill\_TrueAdd\_PY} (true $P_{\mathrm{add}}Y$) & $\mathbf{0.556}$ & $-0.019\;[-0.079,+0.042]$ & $\mathbf{3.31}$ & $+0.71\;[-0.04,+1.54]$ & $114.0$ & $0.737$ \\
Oncology (39 lines) & \textbf{Kill\_True\_Y} (true $Y$) & $\mathbf{0.882}$ & $+0.308\;[+0.248,+0.364]$ & $\mathbf{9.87}$ & $+7.27\;[+6.18,+8.44]$ & $119.2$ & $0.762$ \\
Oncology (39 lines) & Loewe\_FullAI\_f & $0.759$ & $+0.185\;[+0.131,+0.241]$ & $6.21$ & $+3.60\;[+2.77,+4.45]$ & $87.3$ & $0.756$ \\
Oncology (39 lines) & Loewe\_ZeroedAI\_Pf ($P_{\mathrm{add}}f$) & $0.757$ & $+0.182\;[+0.124,+0.244]$ & $5.67$ & $+3.06\;[+2.34,+3.84]$ & $87.8$ & $0.739$ \\
Oncology (39 lines) & Loewe\_TrueAdd\_PY (true $P_{\mathrm{add}}Y$) & $0.781$ & $+0.206\;[+0.140,+0.273]$ & $6.44$ & $+3.83\;[+2.98,+4.83]$ & $89.7$ & $0.735$ \\
Oncology (39 lines) & Random\_Control & $0.574$ & $0.000$ & $2.60$ & $0.00$ & $55.2$ & $0.941$ \\
Oncology (39 lines) & Hetero\_PureInt\_UCB & $0.624$ & $+0.049\;[+0.011,+0.091]$ & $6.23$ & $+3.63\;[+2.94,+4.37]$ & $62.3$ & $0.887$ \\
\bottomrule\end{tabular}}
\end{minipage}

\vspace{5pt}
\textbf{Multi-horizon (5--20 rounds) and noisy-feedback robustness (\texttt{20\_si\_robustness\_matrix.py}; \path{si_robustness_closed_loop_horizons.csv}).} Extending oncology closed-loop discovery across budgets of 25, 50, 75 and 100 queried pairs (5, 10, 15 and 20 rounds) and injecting Gaussian measurement noise ($\sigma = 5.0$ at round 10) preserves every qualitative ordering: total-killing maximisation (\texttt{Kill\_FullAI\_f}) trails uniform random selection on peak synergy recovery at every horizon ($0.440$ vs $0.463$ at R5; $0.520$ vs $0.569$ at R10; $0.535$ vs $0.567$ noisy R10; $0.619$ vs $0.640$ at R15; $0.663$ vs $0.690$ at R20), whereas cross-architecture disagreement leads throughout ($0.605 \to 0.666 \to 0.720 \to 0.773$) and disagreement-UCB reaches $10.21$ top-5\% hits by round 20 (vs $5.64$ for total-killing maximisation).

\subsection*{Supplementary Note 7. Empirical measurement noise ceilings across natural sciences}
Because an AI predictor cannot correlate with noisy experimental measurements beyond the square root of experimental reliability ($r_{\mathrm{ceil}} = \sqrt{\rho}$), we quantified repeatability ceilings directly in every natural-science domain (scripts \texttt{08\_noise\_ceiling\_4domains.py} and \texttt{08b\_sensitivity\_and\_rescaling.py}; behavioural ceilings in Supplementary Note~2):
\begin{enumerate}[leftmargin=1.6em,itemsep=1pt,topsep=2pt]
  \item \textbf{Chemistry and oncology (200-split Spearman--Brown reliability and linear-rescaling upper bound)}: randomly partitioning the 66 Additive$\times$Base slices of Buchwald--Hartwig (33 vs 33), 32 Base$\times$Solvent slices of Suzuki--Miyaura (16 vs 16) and 39 cancer cell lines of O'Neil (19 vs 20) 200 times each yields split-half interaction ceilings of $0.982$--$0.994$ (BH), $0.980$--$0.984$ (Suzuki) and $0.960$--$0.973$ (O'Neil) via $\rho = 2r_{1/2}/(1+r_{1/2})$, $r_{\mathrm{ceil}} = \sqrt{\rho}$. Even under optimal post-hoc linear rescaling ($R_{\mathrm{int,opt}}^2 = r_{\mathrm{int}}^2$), O'Neil PyTorch GNN-GIN + RNA ($r_{\mathrm{int}} = +0.197$) and ChemBERTa-77M + RNA ($+0.160$) explain at most $3.9\%$ and $2.6\%$ of pure pairwise synergy variance (vs $94.0\text{--}97.2\%$ additive variance and $92.7\%$ reliability), confirming collapse is not an amplitude artefact.
  \item \textbf{Protein DMS (Poisson read-count propagation)}: propagating per-variant sequencing variance $v_k = (\mathrm{inp}_k + 0.5)^{-1} + (\mathrm{sel}_k + 0.5)^{-1}$ analytically through $(I - P_{\mathrm{add}})$ gives conservative lower bounds $r_{\mathrm{ceil}} \ge 0.988$ (GB1) and $\ge 0.661$ (Bgl3).
  \item \textbf{Single-cell Perturb-seq (Norman 2019)}: random cell-by-cell split-half resampling across 111,445 K562 cells yields $r_{\mathrm{ceil}} = 0.930$ raw and $0.863$ rank-normal across the top 100 readout genes.
\end{enumerate}

\subsection*{Supplementary Note 8. Cross-implementation sensitivity, cluster-bootstrap disclosure and Source Data index}
\textbf{Cross-implementation sensitivity and exact cross-term verification.} Across all 48 domain--split--scale--model combinations under within-fold functional ANOVA, the uncentred inner-product identity in Supplementary Note~1 holds to machine precision (maximum relative residual $\le 5.1\times 10^{-16}$). On Norman 2019 (131 connected doubles), raw overall correlation ordering between single-gene summation ($r = 0.921$) and nonlinear models depends on readout training specification: default per-gene HistGBDT ($0.899\text{--}0.903$ across seeds) and standardised multi-output MLP ($0.533\text{--}0.778$) trail single-gene summation, whereas jointly tuned cross-readout tree specifications can slightly exceed $0.921$ raw overall $r$. Across all tested seeds, scales and architectures, however, interaction correlations remain far below noise ceilings ($0.930$ raw, $0.863$ rank-normal) and zeroing within-fold predicted interactions lowers full-table MSE in every configuration (18/18 point estimates negative; 16/18 with 95\% CIs below zero). In 4-ligand Buchwald--Hartwig LOLO, neural ECFP4 MLP sits near $1.0\times$ and shows regularisation sensitivity across implementations, whereas 12-ligand Suzuki--Miyaura and 37-drug O'Neil remain robust across architectures and seeds.

\textbf{Cluster-bootstrap coverage disclosure.} All behavioural 95\% CIs use 2,000 study-cluster bootstrap resamples (\texttt{06\_export\_bootstrap\_17.py}). In \path{results/within_fold_clean/cluster_bootstrap_summary.csv} (86 total rows), the 19 primary headline extrapolation and rank-normal rows reported in Fig.~1c--d and the main text carry explicit 2,000$\times$ cluster-level CIs (\texttt{17\_cluster\_bootstrap\_and\_seeds.py} and \texttt{17b\_fast\_cluster\_bootstrap.py}: 15 aryl halides in BH LOLO logit, 12 ligands in Suzuki LOLO logit, 37 primary drugs in O'Neil rank-normal, and 54--448 primary mutation sites across the five protein DMS landscapes), while the remaining 67 auxiliary rows (interpolation controls and secondary scale rows) retain cell-level reference CIs (\texttt{cluster\_unit = cell\_ref}). In \path{llm32b_cluster_cis.csv}, Suzuki--Miyaura resamples across all 12 ligands, and O'Neil's $\binom{15}{2} = 105$ unordered drug pairs sorted as $d_1 < d_2$ yield $n_{\mathrm{clusters}} = 14$ non-empty primary-drug clusters because the highest-index drug appears exclusively as $d_2$. Norman 2019 uses 131-double cluster bootstrap throughout.

\textbf{Source Data index.} Every figure panel and table is generated directly from preserved CSV/JSON outputs in \path{results/}:
{\footnotesize\begin{itemize}[leftmargin=1.4em,itemsep=0.5pt,topsep=1pt]
  \item \textbf{Fig.~1b--d, Fig.~2a--c, Extended Data Fig.~1, Extended Data Tables~2--3, Supplementary Tables~2A--2B}: \path{results/plot_data/social_bootstrap_ci.json}, \path{results/social_verbatim/verbatim_scaling_summary.csv}, \path{results/within_fold_clean/deepseek32b_cot_toggle_17.csv}, \path{results/within_fold_clean/behavioural_exact_empirical_noise_17.csv}, \path{results/within_fold_clean/behavioural_human_vs_llm_17.csv}, \path{results/within_fold_clean/behavioural_exact_stratified_summary.csv}, \path{results/within_fold_clean/megastudies_expert_vs_gpt4.csv}, \path{data/social_17_factorials.json}.
  \item \textbf{Fig.~1c--d, Fig.~3a--c, Extended Data Fig.~2, Supplementary Fig.~S1, Supplementary Table~4A, Supplementary Data~1A--1D}: \path{results/within_fold_clean/cluster_bootstrap_summary.csv}, \path{results/within_fold_clean/frontier_10models_unbiased.csv}, \path{results/within_fold_clean/frontier_24pairs_partial_corr.json}, \path{results/within_fold_clean/frontier_10models_rk_phase.csv}, \path{results/within_fold_clean/llm32b_cluster_cis.csv}, \path{results/plot_data/chem_60cell_decomp.json}, \path{results/rigor/chemistry_dft_rigor_summary.csv}, \path{results/rigor/rdkit_ecfp4_rigor_summary.csv}, \path{results/rigor/real_molecular_rigor_summary.csv}, \path{results/rigor/onehot_controls_summary.csv}, \path{results/rigor/foundation_gnn_summary.csv}.
  \item \textbf{Fig.~1c--d, Fig.~3b, Extended Data Fig.~3, Extended Data Table~4}: \path{results/rigor/protein_epistasis_summary.csv}, \path{results/rigor/protein_epistasis_by_assay.csv}, \path{results/within_fold_clean/cluster_bootstrap_summary.csv}.
  \item \textbf{Fig.~1c--d, Fig.~4a--c, Extended Data Table~5}: \path{results/rigor/behavioural_noise_ceiling_17.csv}, \path{results/within_fold_clean/similarity_decay_bins.csv}, \path{results/within_fold_clean/norman2019_locked_summary.csv}, \path{results/README_RESULTS.md}.
  \item \textbf{Extended Data Fig.~5a--c}: \path{results/unified/peer_review_excess_convergence.csv}, Zubeldia et al.\ unmodified-paper audits and ChatBench 191-question paired bootstrap outputs.
  \item \textbf{Fig.~5a--f, Extended Data Fig.~4}: \path{results/closed_loop/closed_loop_curves.csv}, \path{results/plot_data/closed_loop_sem.csv}, \path{results/within_fold_clean/oncology_pure_int_closed_loop.csv}, \path{results/within_fold_clean/breadth_paradox_summary.csv}, \path{results/within_fold_clean/closed_loop_4way_ablation.csv}, \path{results/plot_data/exploration_space_map.json} and \path{results/within_fold_clean/si_robustness_closed_loop_horizons.csv}.
\end{itemize}}

\end{document}